%% file: main.tex
\documentclass{article}
\ifdefined\pdfminorversion\pdfminorversion=7\relax\fi
\PassOptionsToPackage{table}{xcolor}
\usepackage{iclr2027_conference,times}
\usepackage{amsmath,graphicx,booktabs,multirow,xcolor,adjustbox,pifont,placeins}
\usepackage{titlesec}
\titlespacing*{\section}{0pt}{1.0ex}{0.6ex}
\titlespacing*{\subsection}{0pt}{1.0ex}{0.5ex}
\usepackage{caption}
\usepackage{hyperref}
\usepackage{url}
\AtBeginDocument{\let\cite\citep} 

\iclrfinalcopy

\newcommand{\keywords}[1]{\par\noindent{\small\textsc{Keywords}\quad #1}\par}

\newif\ifshowchanges
\showchangestrue

\definecolor{PolyURed}{HTML}{A02337}
\definecolor{ARBest}{HTML}{FFEFA3}
\definecolor{MTPBest}{HTML}{DCEFF7}
\newcommand{\arbest}[1]{\colorbox{ARBest}{\strut\textbf{#1}}}
\newcommand{\mtpbest}[1]{\colorbox{MTPBest}{\strut\textbf{#1}}}
\newcommand{\cmark}{\textcolor{green!60!black}{\ding{51}}}
\newcommand{\xmark}{\textcolor{red!85!black}{\ding{55}}}

\title{LAM++: Enhanced LocateAnything via\\
High-Resolution Post-Training and\\
Geometry-Aware Speculative Decoding}
\author{%
  Xinyu Wei\quad Shihao Wang\quad Zhiyuan Qi\quad Xuyang Liu\quad Lei Zhang%
  \thanks{Corresponding author (\href{mailto:cslzhang@comp.polyu.edu.hk}{cslzhang@comp.polyu.edu.hk}).} \\
  The Hong Kong Polytechnic University
}

\hypersetup{
  colorlinks=true,
  citecolor=blue,
  linkcolor=black,
  urlcolor=blue,
  pdftitle={LAM++: Enhanced LocateAnything via High-Resolution Post-Training and Geometry-Aware Speculative Decoding},
  pdfauthor={Xinyu Wei, Shihao Wang, Zhiyuan Qi, Xuyang Liu, Lei Zhang}
}

\begin{document}
\maketitle

\begin{abstract}
Recent vision-language models, such as the LocateAnything Model (LAM), have enabled universal localization through generative parallel box decoding; yet they still have gaps compared to strong dedicated vision models, such as SAM3, on dense scenes and small targets.
We present \textbf{LAM++}, an enhanced LAM with higher accuracy and faster speed via post-training and speculative decoding.
We first construct a high-quality corpus of over 30M localization examples.
A supervised finetuning recipe that integrates high-resolution visual processing with single-query training is developed to substantially improve localization accuracy across all domains, and a sequence-level GRPO strategy is used to further strengthen performance.
We then introduce a geometry-aware speculative decoding ({GeoSpec}) framework that reuses LAM's native parallel decoder for drafting and employs the autoregressive (AR) policy for verification.
Unlike exact token-level verification of speculative decoding, GeoSpec exploits the geometric structure of localization outputs, accepting spatially equivalent coordinate proposals under a relaxed criterion and invoking AR correction only when necessary. GeoSpec achieves a decoding speedup of up to $3.46\times$ over greedy AR with comparable localization accuracy and even surpasses AR on several localization benchmarks.
Across a diverse suite of localization benchmarks that span different task formulations and visual domains, LAM++ outperforms SAM3 and remains competitive with larger and closed-source VLMs.
The models, data, code, and training recipes are available at {\hypersetup{urlcolor=PolyURed}\href{https://github.com/PolyU-VCLab/LAMpp}{https://github.com/PolyU-VCLab/LAMpp}}.

\end{abstract}


\begin{figure}[tbp]
    \centering
    \includegraphics[width=0.999\linewidth]{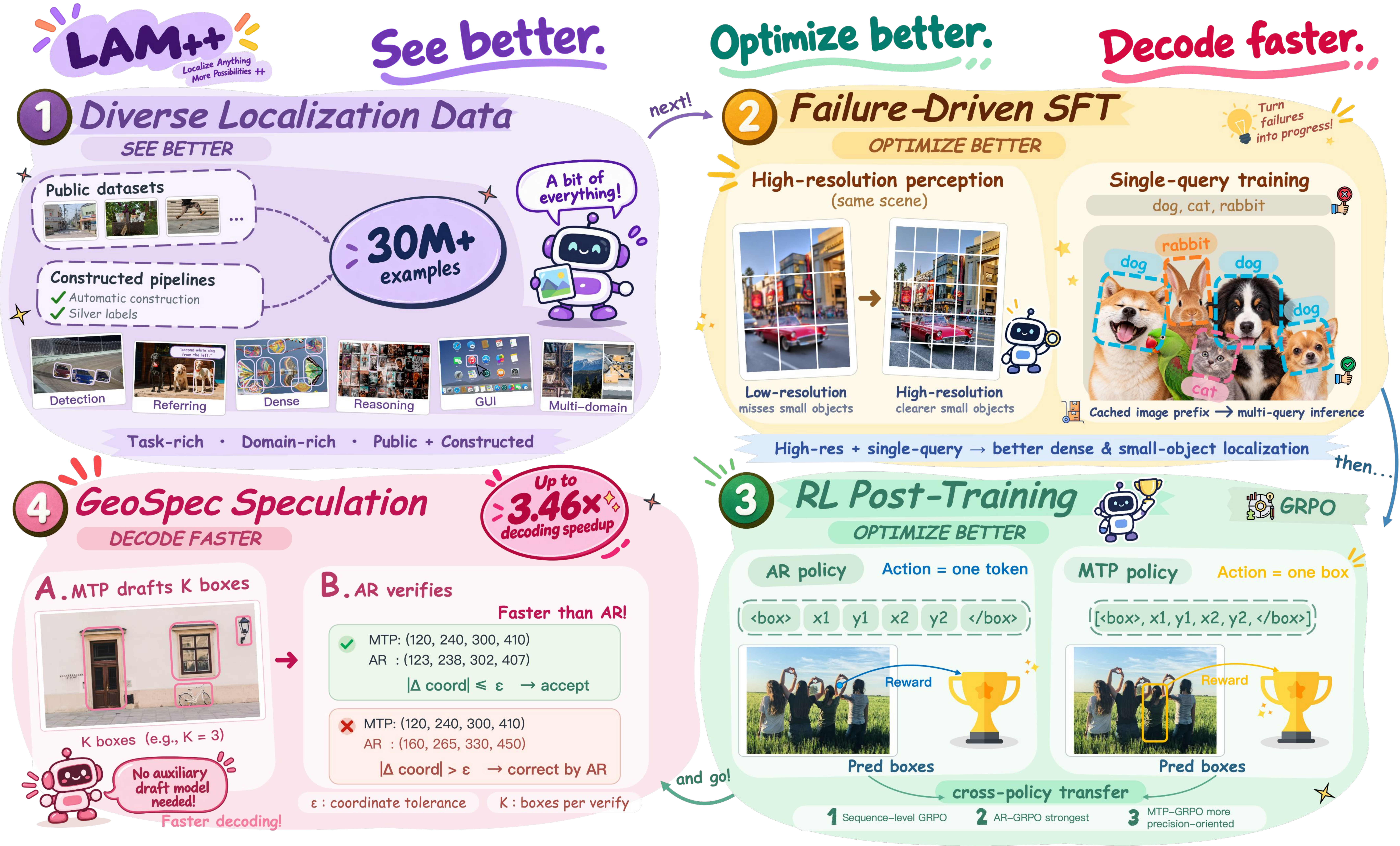}
    \caption{
\textbf{Overview of LAM++.}
LAM++ improves both localization accuracy and decoding efficiency through four complementary components.
\textbf{(1) Diverse localization data.}
We build a high-quality corpus of over 30M localization samples, covering detection, referring, dense localization, reasoning, GUI grounding, and diverse visual domains.
\textbf{(2) Failure-driven SFT.}
High-resolution visual processing preserves fine-grained evidence for small targets, while single-query training improves instance localization and reduces cross-concept interference.
\textbf{(3) RL post-training.}
We systematically study GRPO for both token-wise AR and box-wise MTP policies, and adopt sequence-level AR-GRPO to improve localization quality.
\textbf{(4) GeoSpec.}
We reuse LAM's MTP policy to draft candidate boxes and the AR policy to verify them with a geometry-aware acceptance criterion.
Together, these components enable LAM++ to \emph{see better, optimize better, and decode faster}.
}
    \label{fig:pipeline}
\end{figure}

\section{Introduction}

Object detection \citep{girshick2014rcnn,cheng2024yoloworld,redmon2016yolo,lin2017focalloss,lin2017fpn,liu2016ssd} has long been a fundamental task in computer vision, aiming to identify object instances and predict their bounding boxes.
Conventional dedicated detection systems typically rely on specialized vision architectures~\citep{grounding-dino,sam3,falcon-perception}, whereas recent vision-language models (VLMs) have formulated detection as a generative prediction problem, representing bounding-box coordinates as tokens and producing them with a language-model decoder~\citep{pix2seq,qwen3vl,rexomni}.
This formulation offers a unified interface for detecting instances that match free-form queries of varying granularity and compositional complexity, while allowing detection results to support subsequent multimodal reasoning~\citep{visualcot,vlmr3}.
The continued rapid progress of frontier multimodal models, including GPT-5.6~\citep{gpt56}, Gemini-3.7~\citep{gemini37}, and Qwen-3.8-max~\citep{qwen38max} further highlights the potential of language-conditioned generative object detection.

However, existing VLM-based generative detection and grounding methods still face a pronounced accuracy--efficiency trade-off.
Autoregressive coordinate generation incurs substantial decoding latency, especially as the number of targets grows, while compact generative models often suffer from unstable localization in dense scenes~\citep{rexomni}.
Scaling to substantially larger frontier VLMs can improve localization quality, but introduces considerably higher parameter counts and inference costs.
The recently developed LocateAnything Model (LAM)~\citep{lam} takes an important step toward efficient generative detection by introducing \emph{Parallel Box Decoding} (PBD).
Instead of autoregressively emitting every coordinate token, LAM treats each bounding box as a structured generation unit and predicts its coordinates in parallel through a multi-token prediction (MTP) policy~\citep{gloeckle2024better}.
This substantially alleviates the sequential decoding bottleneck and enables a flexible trade-off between accurate autoregressive (AR) decoding and faster parallel decoding.
However, improving decoding efficiency alone cannot resolve the remaining detection errors.
Through a controlled analysis of LAM, we find that its largest performance deficits are concentrated on \emph{dense scenes} and \emph{small objects}.
This observation motivates us to revisit LAM from the perspective of post-training: \emph{can a generative detector match, or even surpass, strong dedicated vision models such as SAM3~\citep{sam3} while retaining decoding efficiency?}

To achieve the above mentioned goal, we first strengthen LAM through \emph{failure-driven supervised post-training} (SFT).
We carefully construct a high-quality corpus containing over 30M examples, which span object detection, referring expression comprehension, dense localization, reasoning, and GUI grounding across diverse visual domains.
We increase the effective visual resolution to preserve fine-grained evidence for small objects, and reformulate training into a \emph{single-query} setting that reduces cross-concept interference and encourages the detection of all matching instances.
For images associated with multiple queries, the image-prefix tokens can be cached and reused, thereby amortizing the additional cost of issuing separate queries.
We further investigate whether reinforcement learning (RL) can improve detection performance beyond SFT.
LAM can support two distinct generation policies: token-wise AR decoding and box-wise MTP decoding.
By systematically investigating GRPO for both policies, we show that simple sequence-level GRPO provides the most reliable improvement and %
we adopt AR-GRPO as the final RL post-training strategy.%

The AR policy achieves stronger detection performance, while MTP decoding remains substantially faster in practice.
LAM's original hybrid decoding partially balances the two, but its reliance on MTP introduces noticeable performance degradation.
We therefore present \textbf{GeoSpec}, a geometry-aware speculative decoding framework for generative object grounding.
For bounding-box prediction, coordinate tokens are discrete, while the geometry they represent is continuous.
Different coordinate-token sequences may correspond to nearly identical bounding boxes.
GeoSpec exploits this property by reusing LAM's native MTP policy as the drafter and the stronger AR policy as the verifier.
Rather than requiring exact token agreement, GeoSpec accepts coordinate proposals that are geometrically close to the AR predictions and invokes AR correction only when necessary.
GeoSpec {achieves a \textbf{decoding speedup of up to $\mathbf{3.46\times}$} over greedy AR while being \textbf{close to AR mode in accuracy on 10 of 11 benchmarks}.}
Our main contributions are summarized as follows:
\begin{itemize}
    \item We identify dense-scene and small-object detection as key bottlenecks of generative detectors and develop a failure-driven post-training recipe built on a high-quality corpus of over 30M examples, with high-resolution visual processing and single-query supervision.
     \item We introduce a geometry-aware speculative decoding framework {GeoSpec} that uses LAM's MTP policy for drafting bounding boxes and AR policy for verification, {accelerating decoding while maintaining accuracy comparable to greedy AR.}
    \item We systematically study reinforcement learning for both AR and MTP detection policies, showing the effectiveness of sequence-level GRPO and uncovering bidirectional cross-policy transfer between distinct decoding policies that share the same model parameters.
\end{itemize}

The overview of our proposed method, namely \textbf{LAM++}, is illustrated in Fig. \ref{fig:pipeline}. LAM++ demonstrates strong detection capabilities and faster decoding than LAM. Across a diverse evaluation suite that covers multiple visual domains, LAM++ {outperforms SAM3 on most short-phrase detection benchmarks while being competitive with} substantially larger or closed-source VLMs~\citep{qwen38_27b, gpt56, gemini37}.

\section{Related Work}

\textbf{Open-Vocabulary and Generative Object Detection}.
Open-vocabulary object detection extends conventional detection by allowing target concepts to be specified through natural language.
GLIP~\citep{GLIP} reformulates detection as phrase grounding, while Grounding DINO~\citep{grounding-dino} combines DETR-style~\citep{DETR} detection with vision-language fusion to support open-set object detection.
Related advances in promptable segmentation, represented by the SAM series~\citep{sam,sam2,sam3}, and language-conditioned perception, represented by Falcon Perception~\citep{falcon-perception,falcon-perception-HD}, provide additional context for detecting and delineating object instances.
In parallel, generative detection formulates object prediction as sequence generation.
Pix2Seq~\citep{pix2seq} represents object categories and bounding-box coordinates as discrete tokens, while multimodal language models such as Kosmos-2~\citep{kosmos2}, Shikra~\citep{shikra}, and the Qwen-VL family~\citep{qwen3vl} incorporate visual grounding into language-model generation.
Rex-Omni~\citep{rexomni} uses dedicated quantized coordinate tokens and combines large-scale supervised fine-tuning with GRPO for language-conditioned object detection.
The LocateAnything Model (LAM)~\citep{lam} further improves decoding efficiency through \emph{Parallel Box Decoding} (PBD), supporting both autoregressive (AR) and multi-token prediction (MTP)~\citep{gloeckle2024better} decoding within the same model.
In this work, we employ failure-driven supervised post-training and reinforcement learning to improve detection performance, particularly in dense scenes and for small objects.

\textbf{Efficient Decoding and Speculative Generation}.
Parallel prediction and speculative decoding provide two major routes for accelerating autoregressive generation.
Blockwise Parallel Decoding~\citep{blockwise} and MTP methods~\citep{gloeckle2024better} generate several future tokens simultaneously, while Medusa~\citep{cai2024medusa} uses additional decoding heads to propose multiple candidates.
LAM~\citep{lam} adapts this idea to localization by predicting box-coordinate tokens in parallel.
Another direction distills autoregressive policies into faster draft or multi-token predictors.
On-policy distillation~\citep{agarwal2024policy} reduces train--test mismatch by supervising students on their own generated states, and work extends this idea to standalone MTP~\citep{kirchenbauer2026multi} and speculative draft models~\citep{lei2026draft}.
However, matching the semantic reliability of AR decoding remains difficult for structured localization outputs.
Speculative decoding instead retains the AR model during inference.
Classical speculative decoding~\citep{pmlr-v202-leviathan23a,chen2023accelerating} uses a lightweight drafter followed by target-model verification, while EAGLE~\citep{li2024eagle} and DFlash~\citep{dflash} improve proposals through block-level drafting.
These methods define acceptance in discrete token space.
In this work, we exploit a property of localization: different coordinate tokens may still represent nearly identical geometry, enabling speculative acceleration without an additional draft model while retaining efficient decoding.

\section{Method}
\label{sec:method}

LAM++ improves LAM~\citep{lam} in localization accuracy and decoding efficiency through four components.
We first build a large-scale localization corpus for challenging regimes (Sec.~\ref{sec:data}), introduce failure-driven SFT with high-resolution processing and single-query training (Sec.~\ref{sec:sft}), further improve localization with post-training (Sec.~\ref{sec:rl}), and finally introduce GeoSpec for geometry-aware speculative decoding with MTP drafting and AR verification (Sec.~\ref{sec:geospec}).

\subsection{Diverse Localization Data}
\label{sec:data}

\begin{figure}[tbp]
    \centering
    \includegraphics[width=\linewidth]{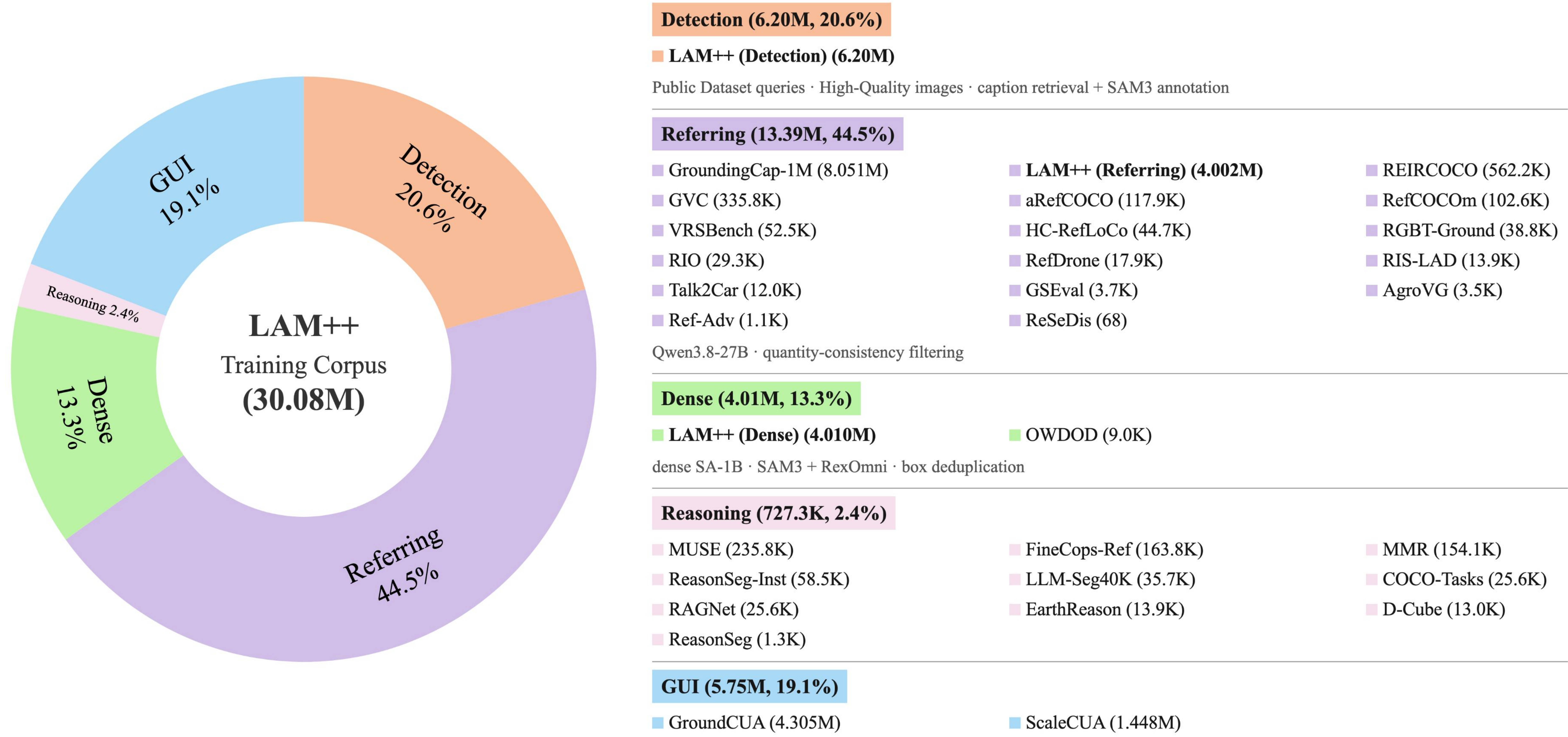}
    \caption{
    \textbf{Composition of LAM++ training corpus.}
    Constructed data sources are shown in bold.
    }
    \label{fig:dataset}
\end{figure}

Large-scale localization supervision is central to recent generative localizers like LAM and RexOmni~\citep{rexomni}, yet existing training mixtures remain dominated by generic detection and grounding data, providing limited coverage of challenging cases such as dense scenes, small targets, complex referring expressions, and reasoning-intensive queries.
We therefore construct a failure-oriented localization corpus that explicitly strengthens supervision for these regimes.
As summarized in Fig.~\ref{fig:dataset}, the resulting corpus contains \textbf{30.08M} examples spanning general detection, referring grounding, dense localization, reasoning grounding, and GUI grounding.
All data are converted into a unified single-query localization format; details are provided in Appendix Sec.~\ref{subsection:Detail of data construction}, and a train--test contamination audit in Appendix Sec.~\ref{subsubsection:contamination}.

\begin{figure}[tbp]
    \centering
    \includegraphics[width=\linewidth]{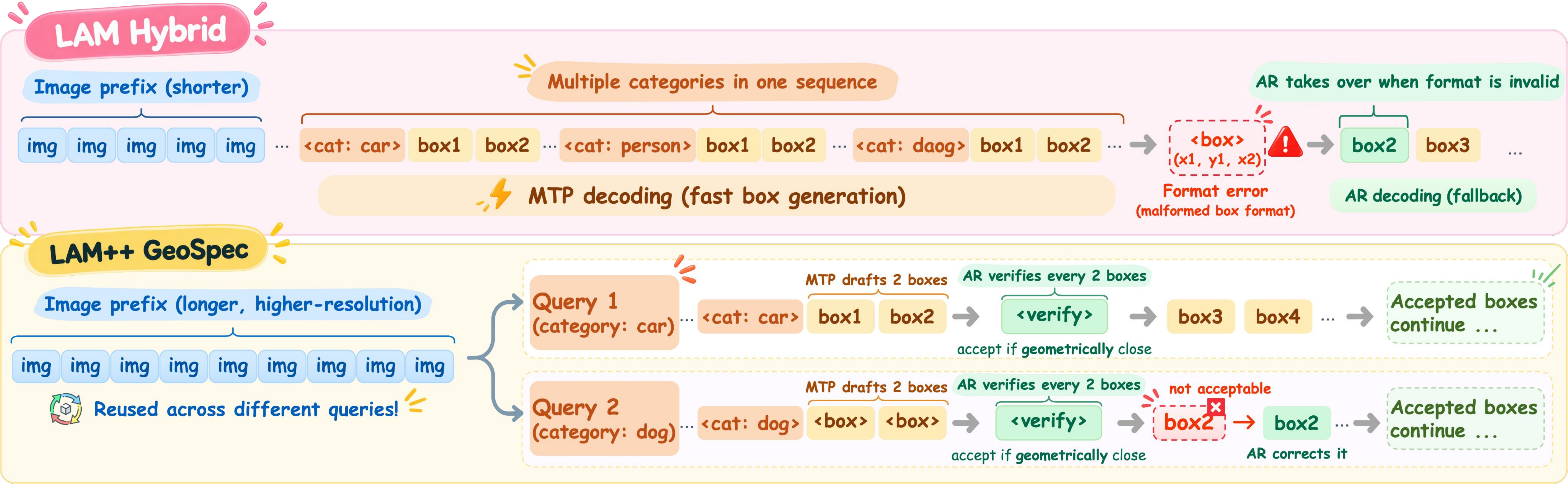}
    \caption{
    LAM Hybrid uses a shorter visual prefix and packs multiple categories into a single sequence, relying on fast MTP decoding and invoking AR only when malformed outputs occur.
    LAM++ instead combines high-resolution visual processing with single-query decoding, while computing the image prefix only once and reusing its KV states across queries.
    GeoSpec further turns the native MTP policy into a speculative drafter: MTP proposes multiple boxes, while AR periodically verifies their coordinates and accepts geometrically consistent drafts or corrects rejected ones.
    }
    \label{fig:method}
\end{figure}

\textbf{General Detection.}
Public detection datasets provide accurate supervision but contain a finite set of image--category combinations, making it hard to continuously scale localization data while controlling target density and object size.
We therefore construct a scalable \textbf{silver-label pool}.
We first collect category vocabularies from LVIS~\citep{lvis}, SACo-Gold~\citep{sam3}, COCO~\citep{mscoco}, Objects365~\citep{object365}, and OpenImages~\citep{openimages}.
Candidate images are obtained from LLaVA-OV-85M~\citep{llava-ov-85m}, Unsplash~\citep{unsplash}, and SA-1B~\citep{sam}, while visually grounded captions are generated with Qwen3.5-35B-A3B~\citep{qwen35}.
We retrieve images by matching the query vocabulary against captions using lexical and regular-expression rules, and apply SAM3~\citep{sam3} to each retrieved image--query pair for silver box annotation.
This produces \textbf{100M} candidate examples, from which we sample \textbf{6.2M} while preserving broad vocabulary coverage and diverse box-count distributions.

\textbf{Referring Grounding.}
We curate \textbf{9.39M} examples from 16 public referring-grounding datasets spanning natural, embodied, aerial, and remote-sensing domains (Appendix Sec.~\ref{subsection:Detail of data construction}), and construct another \textbf{4M} examples from LLaVA-OV-85M, Unsplash, and SA-1B.
Qwen3.5-35B-A3B generates fine-grained queries involving attributes, spatial relations, and quantities, while Qwen3.8-27B~\citep{qwen38_27b} predicts boxes.
For queries with explicit cardinality, we retain only samples whose stated count matches the predicted count.
The resulting subset contains \textbf{13.39M} examples.

\textbf{Dense Localization.}
Dense scenes are difficult for generative localizers, yet conventional detection corpora contain few queries with many matching instances.
We therefore construct dense localization supervision by combining 8,969 public OWDOD~\citep{owod} examples with \textbf{4.01M} examples from the top-$8\%$ SA-1B~\citep{sam} images ranked by ground-truth mask count.
Qwen3.5-35B-A3B generates short category queries for repeated, distinguishable objects while excluding ambiguous textures and uncountable regions, and SAM3 and RexOmni~\citep{rexomni} independently localize each image--query pair.
We merge their pseudo-labels through cross-model geometric matching, with the filtering and deduplication rules selected by grid search.
The resulting subset contains \textbf{4.01M} examples.
Additional details are provided in Appendix Sec.~\ref{subsection:Detail of data construction}.

\textbf{Reasoning Grounding.}
We collect \textbf{727K} examples from ten reasoning-oriented datasets covering queries about object function, attributes, spatial context, affordances, and implicit user intent (Appendix Sec.~\ref{subsection:Detail of data construction}).
For segmentation-based sources, we convert each target to its bounding box while preserving the original target granularity and discard examples without valid target regions.

\textbf{GUI Grounding.}
For GUI grounding, we retain the large-scale supervision used by LAM~\citep{lam}.
The resulting subset contains \textbf{5.75M} examples from GroundCUA~\cite{groundcua} (4.3M) and ScaleCUA~\cite{scalecua} (1.45M).
We convert multi-turn interaction records and multi-element annotations into single-query localization samples using their native element labels.

\subsection{Failure-Driven Supervised Fine-Tuning}
\label{sec:sft}

The corpus broadens localization supervision, but scale alone does not address the two dominant categories of failure cases of LAM:
insufficient visual granularity for small objects and incomplete instance enumeration in dense scenes.
Therefore, we adapt and improve the SFT formulation to address these failures, as illustrated in Fig.~\ref{fig:method}.

\textbf{High-Resolution Visual Processing.}
We resize the shorter side of each image to 1024 pixels and use MoonViT's~\citep{kimiteam2025kimivltechnicalreport} native-resolution processing scheme, preserving substantially finer spatial evidence for small and crowded targets without modifying the localization output representation.

\textbf{Single-query Training.}
LAM supports multiple localization concepts within a single request.
We instead decompose each training example into a single query to reduce cross-concept interference.
At inference time, multiple queries do not require repeated image encoding: because image tokens precede the query tokens, their \textbf{prefix KV states can be cached and reused} across queries.
As a result, the additional cost of single-query inference is limited to query-conditioned decoding itself.

\subsection{RL Post-Training}
\label{sec:rl}
We further optimize localization quality with GRPO.
LAM exposes two shared-parameter decoding policies:
token-wise autoregressive (AR) decoding and box-wise multi-token prediction (MTP) decoding.
We systematically study GRPO under both policies.
The final LAM++ model adopts AR-GRPO, while MTP-GRPO is used to analyze optimization behavior and cross-policy transfer.

\textbf{Localization Reward.}
Directly using thresholded evaluation metrics such as recall or F1 as sequence-level rewards provides little learning signal when imperfect boxes fall below the matching threshold, even if their geometry is already close to the ground truth.
Inspired by Perception-R1~\citep{preception-r1}, we therefore introduce a dense localization reward based on matched box IoU:
\begin{equation}
R_{\mathrm{IoU}}
=
\frac{
\sum_{(p,g)\in\mathcal{M}}
\mathrm{IoU}(p,g)
}{
\max(|P|,|G|,1)
},
\end{equation}
where $P$ and $G$ denote predicted and ground-truth box sets, and $\mathcal{M}$ their one-to-one matching.
Unlike threshold metrics, this term provides continuous credit as boxes approach their targets, while the denominator penalizes missed and over-generated instances.
However, IoU alone does not fully capture the set-level detection objective.
We combine it with F1 at multiple IoU thresholds:
\begin{equation}
R
=
w_{\mathrm{IoU}}R_{\mathrm{IoU}}
+
w_{\mathrm{F1}}
\frac{1}{|\mathcal{T}|}
\sum_{\tau\in\mathcal{T}}
F_1@\tau .
\end{equation}
The IoU term encourages geometrically accurate localization, whereas F1 explicitly accounts for both missed and spurious detections.
We use
$w_{\mathrm{IoU}}=0.5$,
$w_{\mathrm{F1}}=1.0$, and
$\mathcal{T}=\{0.5,0.75\}$.
For each prompt, GRPO samples multiple localization responses from the current policy, parses them into box sets, and computes the reward for each complete response.
AR-GRPO uses standard autoregressive rollouts under the current policy.
Further analyses of reward and credit-assignment variants, as well as the MTP-GRPO formulation, are provided in Appendix Secs.~\ref{subsection:More AR GRPO analysis} and~\ref{subsection:MTP GRPO analysis}.

\subsection{GeoSpec: Geometry-Aware Speculative Decoding}
\label{sec:geospec}

After SFT and RL post-training, AR mode provides better localization quality, while MTP remains substantially faster.
We introduce \textbf{GeoSpec}, which reuses LAM's native MTP policy for drafting and the stronger AR policy for verification, {speeding up decoding while maintaining accuracy comparable to greedy AR} (see Sec.~\ref{sec:main-results}).

\textbf{MTP Drafting.}
As illustrated in Fig.~\ref{fig:method}, GeoSpec uses MTP policy to draft up to $K$ consecutive boxes, draft length $K$ controls how many boxes are generated before AR verification: larger $K$ reduces verification frequency, but may waste computation when inaccurate drafts require correction.

\textbf{AR Verification.}
The AR policy then verifies the MTP drafts.
Conventional speculative decoding requires exact token agreement between draft and target policies, which is unnecessarily strict for localization because discrete coordinate tokens represent continuous geometry.
We therefore introduce a coordinate-tolerance hyperparameter $\epsilon$, specifying the maximum allowable deviation between the MTP draft and AR prediction in normalized coordinate space.
Given an MTP draft
$\tilde{b}=(\tilde{x}_1,\tilde{y}_1,\tilde{x}_2,\tilde{y}_2)$
and its AR prediction
$b^{\mathrm{AR}}=(x_1^{\mathrm{AR}},y_1^{\mathrm{AR}},x_2^{\mathrm{AR}},y_2^{\mathrm{AR}})$,
GeoSpec accepts $\tilde{b}$ when

\begin{equation}
\max_{j\in\{x_1,y_1,x_2,y_2\}}
\left|
\tilde{b}_j-b^{\mathrm{AR}}_j
\right|
\leq \epsilon,
\end{equation}

while structural tokens require exact agreement with the AR verifier.
GeoSpec commits the longest accepted draft prefix. At the first mismatch,
AR completes the current box and discards the remaining draft suffix.
Larger $\epsilon$ increases draft acceptance, while smaller $\epsilon$ more closely follows AR.

\section{Experiments}
\label{sec:experiments}

\subsection{Training and Evaluation Details}
\label{sec:training-eval}

Within each task, we reserve 10\% of the data for GRPO, prioritizing dense scenes and small targets, and use the remainder for SFT.
We fine-tune LAM on the resulting 27M-example mixture for $\sim$45K steps using 128 PPUs (16 nodes $\times$ 8 devices), BF16 precision, a global batch size of 128, a peak learning rate of $2\times10^{-5}$, 3\% warm-up, and cosine decay.
Starting from this checkpoint, we perform one epoch of AR-GRPO on 3M image--query pairs ($\sim$25K steps) using the reward in Sec.~\ref{sec:rl}, with eight rollouts per prompt, a global batch size of 128 prompts, and a learning rate of $2\times10^{-6}$, using the same high-resolution input. For all open-source datasets in Fig.~\ref{fig:dataset}, only the training split is used.

We evaluate detection on LVIS~\citep{lvis}, COCO~\citep{mscoco}, SACo-Gold~\citep{sam3}; referring grounding on HumanRef~\citep{humanref}, RefCOCOg~\citep{refcocog}, RefBench-PRO~\citep{RefBench-PRO}; dense localization on Dense200~\citep{rexomni}; reasoning grounding on ReasonSeg~\citep{lisa}; and GUI grounding on ScreenSpot-Pro~\citep{Screenspot-pro}.
VisDrone~\citep{visdrone} and Talk2Car~\citep{talk2car} further evaluate aerial and autonomous-driving generalization.
We compare against strong open- and closed-source baselines, including general-purpose VLMs Qwen-3.8-27B~\citep{qwen38_27b}, Gemini-3.7-Flash~\citep{gemini37}, and GPT-5.6~\citep{gpt56}, the dedicated localization model SAM3~\citep{sam3}, the VLM-based localization model RexOmni~\citep{rexomni}, and the original LAM~\citep{lam} under both AR and Hybrid decoding.
All benchmarks use positive queries and a unified box-based mF1; for ScreenSpot-Pro, we replace its official point-in-box metric with box-based mF1.
Unless otherwise stated, numbers quoted in the text correspond to each model's default inference setting. For LAM++, we use GeoSpec with a single query and high-resolution input (S~/~High). Evaluation protocols are detailed in Appendix Sec.~\ref{subsubsection:protocol}.

\subsection{Main Results}
\label{sec:main-results}

\begin{figure}[tbp]
    \centering
    \includegraphics[width=\linewidth]{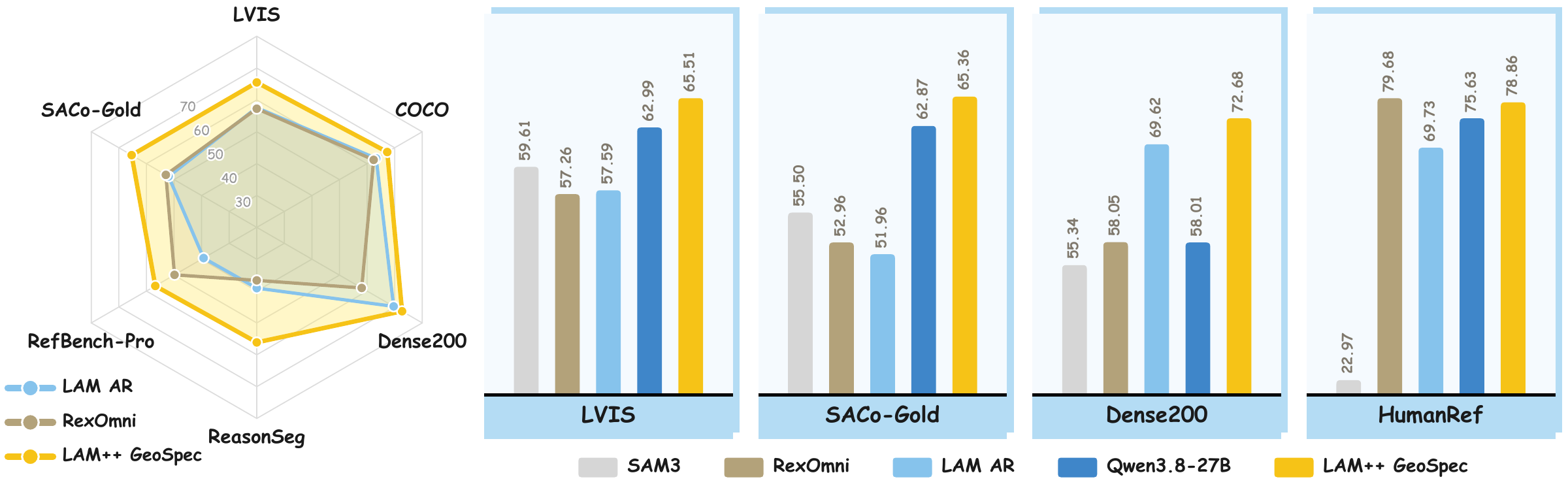}
    \caption{
    \textbf{Comparison with strong localization baselines.}
    \textbf{Left:} {LAM++ GeoSpec outperforms} comparable-scale VLMs~\citep{lam,rexomni} across diverse benchmarks.
    \textbf{Right:} On representative benchmarks, LAM++ further surpasses the dedicated localization model SAM3~\citep{sam3} and the substantially larger model Qwen-3.8-27B~\citep{qwen38_27b}.
    All VLMs use high-resolution inputs, with single-query inference for Qwen-3.8-27B and LAM++ and multi-query inference for LAM and RexOmni. SAM3 uses a benchmark-specific confidence threshold.}
    \label{fig:bench-performance}
\end{figure}

\begin{figure}[tbp]
    \centering
    \includegraphics[width=\linewidth]{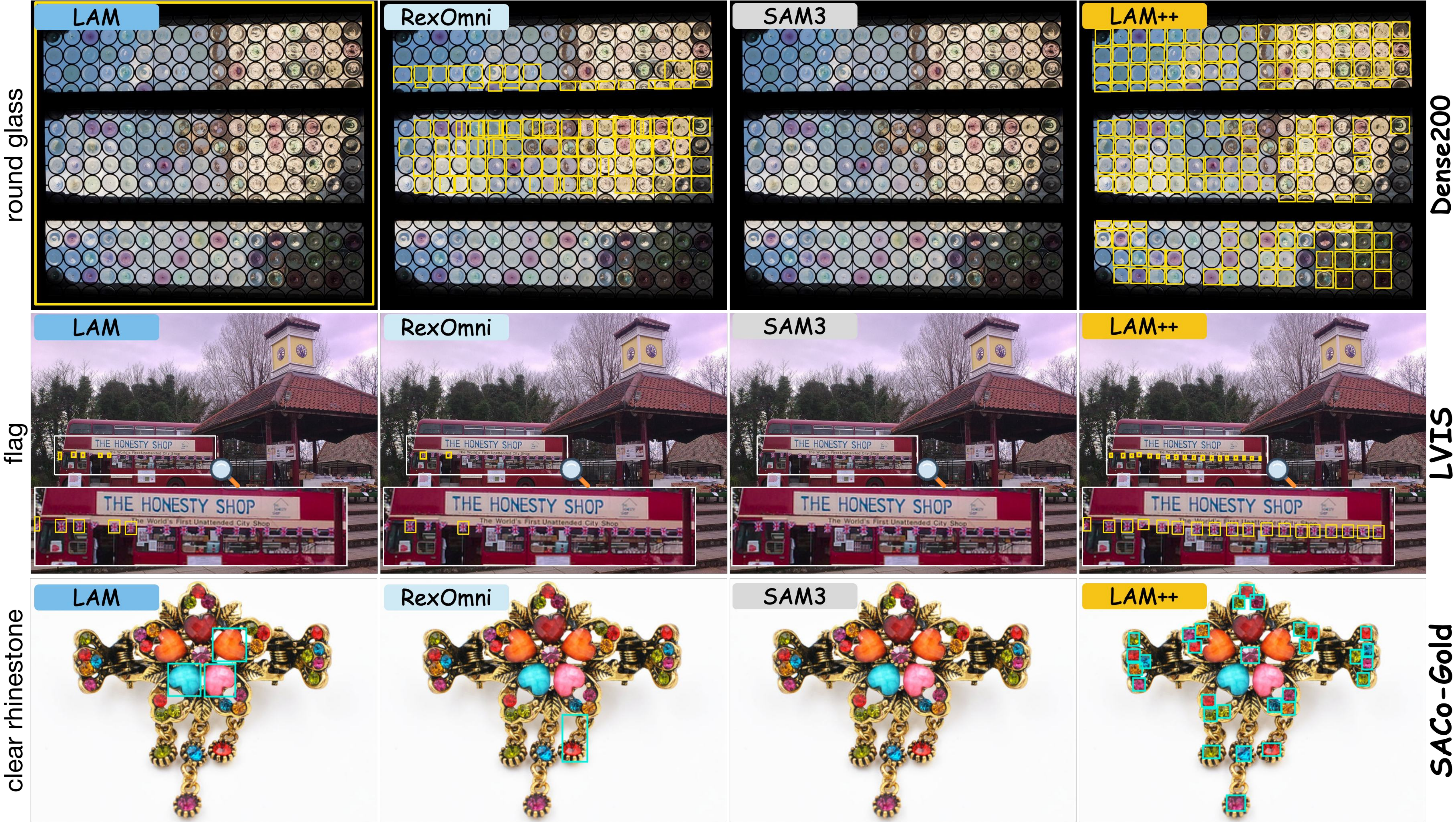}
    \caption{LAM++ localizes small and dense instances while maintaining precise box placement.
}
    \label{fig:vis-main-paper}
\end{figure}

\input{tabs/mainpaper-bench-results}

Tab.~\ref{tab:main-results} reports complete results across all evaluated tasks, domains, and baselines, while Fig.~\ref{fig:bench-performance} provides a compact comparison on representative benchmarks.
LAM++ outperforms comparable-scale VLMs, including LAM~\citep{lam} and RexOmni~\citep{rexomni}, \textbf{on most benchmarks}.
The advantage is particularly pronounced in dense localization: on Dense200, LAM++ achieves relative improvements of \textbf{{18.5\%}} over LAM AR under its default setting and \textbf{{31.3\%}} over SAM3~\citep{sam3}.
Overall, despite retaining a general-purpose VLM architecture, LAM++ outperforms the dedicated localization model SAM3 on four of the five short-phrase detection benchmarks within SAM3's design scope (all except VisDrone); the remaining six benchmarks involve long referring, reasoning, or GUI queries beyond SAM3's design scope and are reported for reference.
Notably, we use \textit{no training cases or instance annotations from the COCO or LVIS training sets}, making both evaluations \textbf{zero-shot}, as in SAM3.

{With the same post-GRPO checkpoint and S~/~High inputs, the mean box mF1 across the 11 equally weighted benchmarks is 57.51 for GeoSpec and 57.72 for greedy AR} (Tab.~\ref{tab:main-results}).
{GeoSpec slightly surpasses AR on HumanRef ($+0.10$), ReasonSeg ($+0.36$), and ScreenSpot-Pro ($+0.44$). Dense200 is the only benchmark where the gap exceeds 0.5 mF1 points (72.68 vs.\ 74.34).}

The qualitative comparison in Fig.~\ref{fig:vis-main-paper} further reveals where these gains arise.
LAM and RexOmni frequently under-enumerate repeated objects in crowded scenes, either missing many instances or merging nearby targets into coarse boxes, while SAM3 can also fail to recover a large fraction of instances in these challenging examples.
In contrast, LAM++ produces substantially more complete instance-wise predictions and separates densely packed small objects into individual boxes, directly addressing the persistent low-recall behavior that dominates these challenging dense cases.

LAM++ also performs favorably against substantially larger and closed-source frontier VLMs.
It outperforms Qwen-3.8-27B~\citep{qwen38_27b} on most benchmarks while remaining competitive on the rest, and shows similarly strong results against GPT-5.6~\citep{gpt56} and Gemini-3.7-Flash~\citep{gemini37}.
Overall, LAM++ delivers strong localization performance across detection, dense scenes, referring and reasoning grounding, cross-domain settings, and GUI interaction.
Detailed quantitative results and additional qualitative examples are provided in Appendix Sec.~\ref{subsectioin:More Experiments Results}.

\subsection{Training Recipe Ablations}
\label{sec:ablation}
\begin{figure}[tbp]
    \centering
    \includegraphics[width=\linewidth]{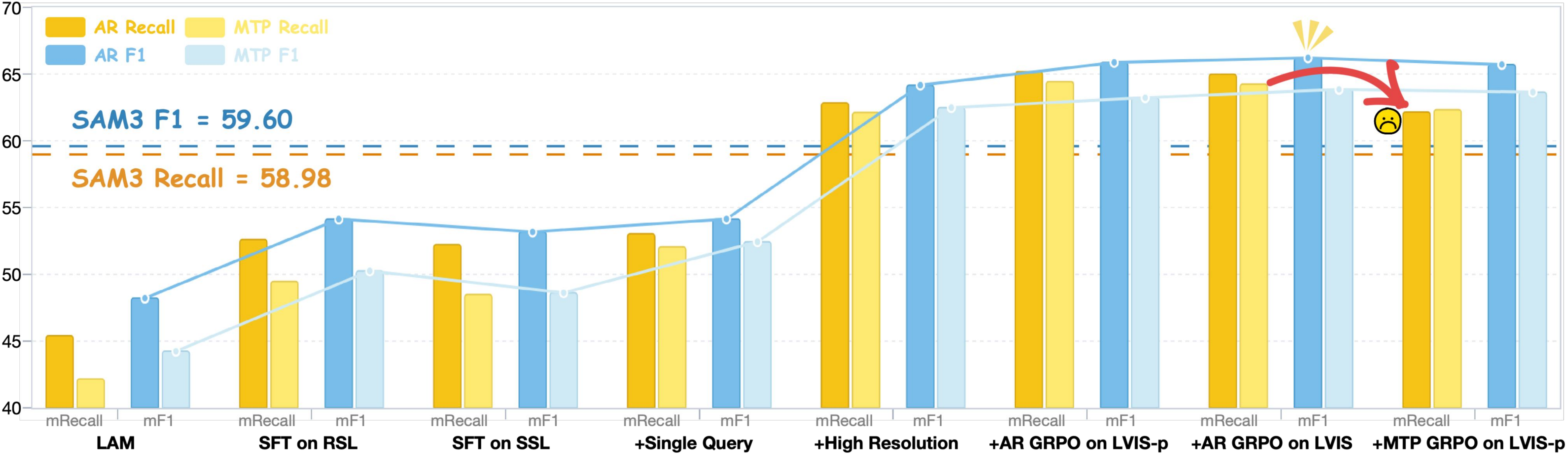}
    \caption{
\textbf{Training-recipe ablations of LAM++ on LVIS.}
Starting from LAM, we progressively study failure-driven silver-label selection, single-query SFT, high-resolution visual processing, and GRPO post-training.
\textbf{Randomly-sampled Silver Labels (RSL)} are sampled randomly from the silver-label pool, whereas \textbf{Selected Silver Labels (SSL)} preferentially retain dense and small-target cases.
\textbf{LVIS-p} is a failure-focused RL subset containing about 40\% of the full LVIS training data.
AR and MTP report the two decoding policies of the same checkpoint at each training stage.
}
    \label{fig:ablation-on-lvis}
\end{figure}

Since full-scale controlled retraining on our 30M-example corpus is prohibitively expensive, we study the main training choices on LVIS~\citep{lvis} for its sufficient scale, dense scenes, and small targets.
As summarized in Fig.~\ref{fig:ablation-on-lvis}, SSL yields larger gains than RSL on the targeted dense and small-object failure modes.
Single-query SFT further improves both AR and MTP and narrows their performance gap.
High-resolution visual processing yields the largest SFT gain and pushes the model beyond SAM3.
AR-GRPO further improves both decoding policies through cross-policy transfer; notably, a failure-focused subset using only 40\% of the LVIS training data achieves gains comparable to full-data GRPO.
In contrast, direct MTP-GRPO shifts the model toward higher precision but lower recall.
We therefore adopt high-resolution single-query SFT followed by AR-GRPO as the final training recipe.
Detailed settings and analyses are provided in Appendix Sec.~\ref{subsection:training_ablation_details}.

\begin{figure}[tbp]
    \centering
    \includegraphics[width=\linewidth]{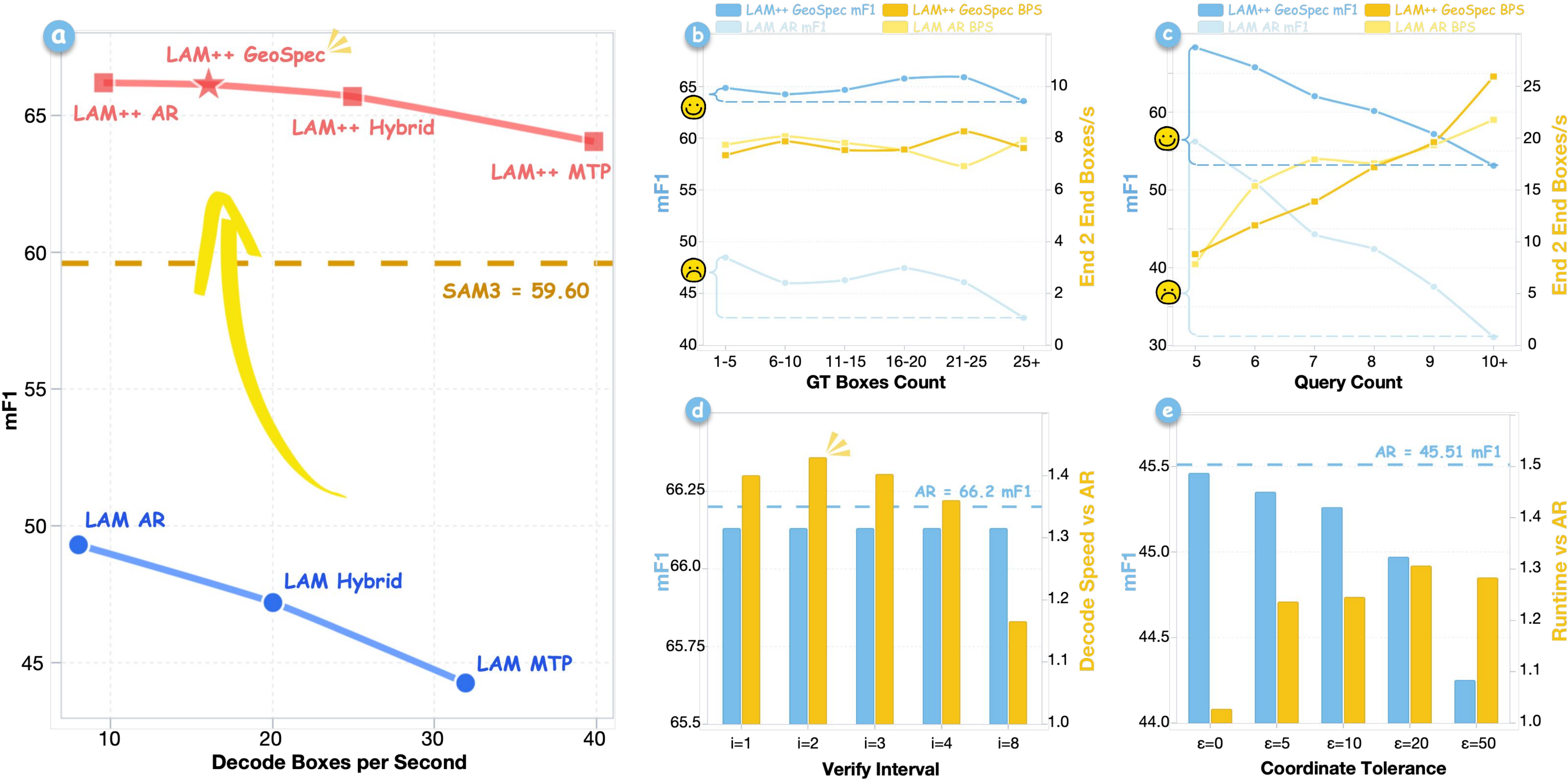}
    \caption{
    \textbf{Accuracy--efficiency analysis of GeoSpec on LVIS.}
    All panels use the {AR-GRPO checkpoint from the LVIS ablation} in Fig.~\ref{fig:ablation-on-lvis}; GeoSpec changes only the inference procedure without additional training.
    \textbf{(a)} GeoSpec matches AR accuracy while substantially increasing decoding throughput.
    \textbf{(b,c)} Accuracy and end-to-end throughput as scene density and query count increase.
    \textbf{(d)} Ablation on the draft length $K$, with $K=2$ providing the best efficiency.
    \textbf{(e)} Ablation on the coordinate tolerance $\epsilon$, showing the accuracy--efficiency trade-off of geometry-aware verification.
    }
    \label{fig:tradeoff}
\end{figure}

\subsection{Accuracy--Efficiency Analysis}
\label{sec:efficiency}

All experiments in Fig.~\ref{fig:tradeoff} use the {AR-GRPO checkpoint from the LVIS ablation} in Sec.~\ref{sec:ablation}; GeoSpec requires no additional training and only changes inference.
As shown in Fig.~\ref{fig:tradeoff}(a), GeoSpec matches AR localization accuracy while increasing decoding throughput by approximately $68\%$, recovering much of MTP's parallel-decoding efficiency.
Figs.~\ref{fig:tradeoff}(b,c) show that, as scene density or query count increases, LAM++ remains substantially more robust than LAM.
We select $K=2$ based on Fig.~\ref{fig:tradeoff}(d) and $\epsilon=7$ based on the trade-off in Fig.~\ref{fig:tradeoff}(e) and the finer sweep in Tab.~\ref{tab:geospec_epsilon_detailed}.
In multi-query settings, reusable image-prefix KV states amortize the cost of separate single-query decoding, keeping end-to-end throughput competitive even at high query counts.
Detailed settings and analyses are provided in Appendix Sec.~\ref{subsection:efficiency_details}.

{For the full-scale model, we measure mean latency per positive query under S~/~High on PPU-ZW810E devices, sharing the image encoding across queries for each image. Across the 11 benchmarks, speedups over greedy AR range from $1.03\times$ to $3.46\times$ for decoding and from $1.03\times$ to $1.68\times$ end to end.}
{Mean decoding time ranges from 365.2 to 223.1\,ms on LVIS and from 364.2 to 105.2\,ms on Talk2Car, where the decoding speedup is largest.}

\section{Conclusion}

We presented \textbf{LAM++}, a stronger and more efficient generative model for universal localization.
Starting from LAM, we addressed dense-scene and small-object failures through failure-driven data construction, high-resolution single-query SFT, and AR-GRPO, and observed bidirectional transfer between the shared AR and MTP policies.
To recover decoding efficiency {while retaining close accuracy to the AR mode}, we introduced \textbf{GeoSpec}, a geometry-aware speculative decoding framework that uses native MTP predictions as drafts and relaxes verification according to spatial equivalence.
GeoSpec {delivers a decoding speedup of up to $3.46\times$ and even surpasses greedy AR in mF1 on HumanRef, ReasonSeg, and ScreenSpot-Pro.}
Across diverse tasks and domains, LAM++ {improves over the original LAM  on many benchmarks and even outperforms SAM3 and substantially larger VLMs}.
LAM++ provides a practical foundation for developing accurate, efficient, and general-purpose visual localization models.

\textbf{Limitations}.
Due to the substantial computational cost of full-scale post-training, controlled training ablations were conducted on LVIS rather than repeatedly retraining all variants on the complete 30M-example corpus.
GeoSpec was evaluated with a fixed geometry-aware acceptance rule, while more adaptive verification strategies and hardware-specific optimizations are left for future work.

\clearpage
\pdfbookmark[1]{References}{paper-references}
\begingroup
\raggedright

\input{main.bbl}
\endgroup

\clearpage
\appendix
\pdfbookmark[1]{Appendix}{paper-appendix}

\begin{center}
    {\Large\bfseries Appendix}
\end{center}
\vspace{1mm}

\setcounter{subsection}{0}
\setcounter{subsubsection}{0}
\setcounter{figure}{0}
\setcounter{table}{0}

\renewcommand{\thesubsection}{\Alph{subsection}}
\renewcommand{\thesubsubsection}{\thesubsection.\arabic{subsubsection}}

\renewcommand{\thefigure}{A\arabic{figure}}
\renewcommand{\thetable}{A\arabic{table}}

In this Appendix, we provide the following materials:
\begin{enumerate}
    \item Sec.~\ref{subsection:Detail of data construction}: detailed description of the localization data construction pipeline;

    \item Sec.~\ref{subsection:More AR GRPO analysis}: additional analysis of AR-GRPO, including structured action masking and fine-grained credit assignment;

    \item Sec.~\ref{subsection:MTP GRPO analysis}: formulation and analysis of GRPO for the MTP policy;

    \item Sec.~\ref{subsectioin:More Experiments Results}: additional quantitative and qualitative evaluation results across detection, referring grounding, dense localization, reasoning, and cross-domain benchmarks;

    \item Sec.~\ref{subsection:full results on LVIS}: detailed LVIS performance breakdown across dense, small-object, long-tail, and normal subsets;

    \item Sec.~\ref{subsection:training_ablation_details}: detailed settings and analyses of the training-recipe ablations;

    \item Sec.~\ref{subsection:geospec_details}: additional GeoSpec analysis, including coordinate tolerance, target-size sensitivity, verification behavior, box ordering, and draft rejection;

    \item Sec.~\ref{subsection:efficiency_details}: detailed accuracy--efficiency analysis of GeoSpec and multi-query inference;

    \item Sec.~\ref{subsection:additional_analyses}: train--test contamination audit, pseudo-label quality, evaluation protocols and attribution of gains, detailed RL ablations, box-order analysis of GeoSpec, and end-to-end inference cost.
\end{enumerate}

\vspace{2mm}

\subsection{Detail of data construction}
\label{subsection:Detail of data construction}
\textbf{Dense localization.}
We combine 8,969 public OWDOD~\citep{owod} examples with \textbf{4.01M} constructed examples from the top-$8\%$ SA-1B~\citep{sam} images ranked by ground-truth mask count.
For each image, Qwen3.5-35B-A3B generates short category queries targeting repeated, individually distinguishable objects while excluding ambiguous textures and uncountable regions.
SAM3~\citep{sam3} and RexOmni~\citep{rexomni} then independently localize each image--query pair.

\begin{figure*}[htbp]
    \centering
    \includegraphics[width=\textwidth]{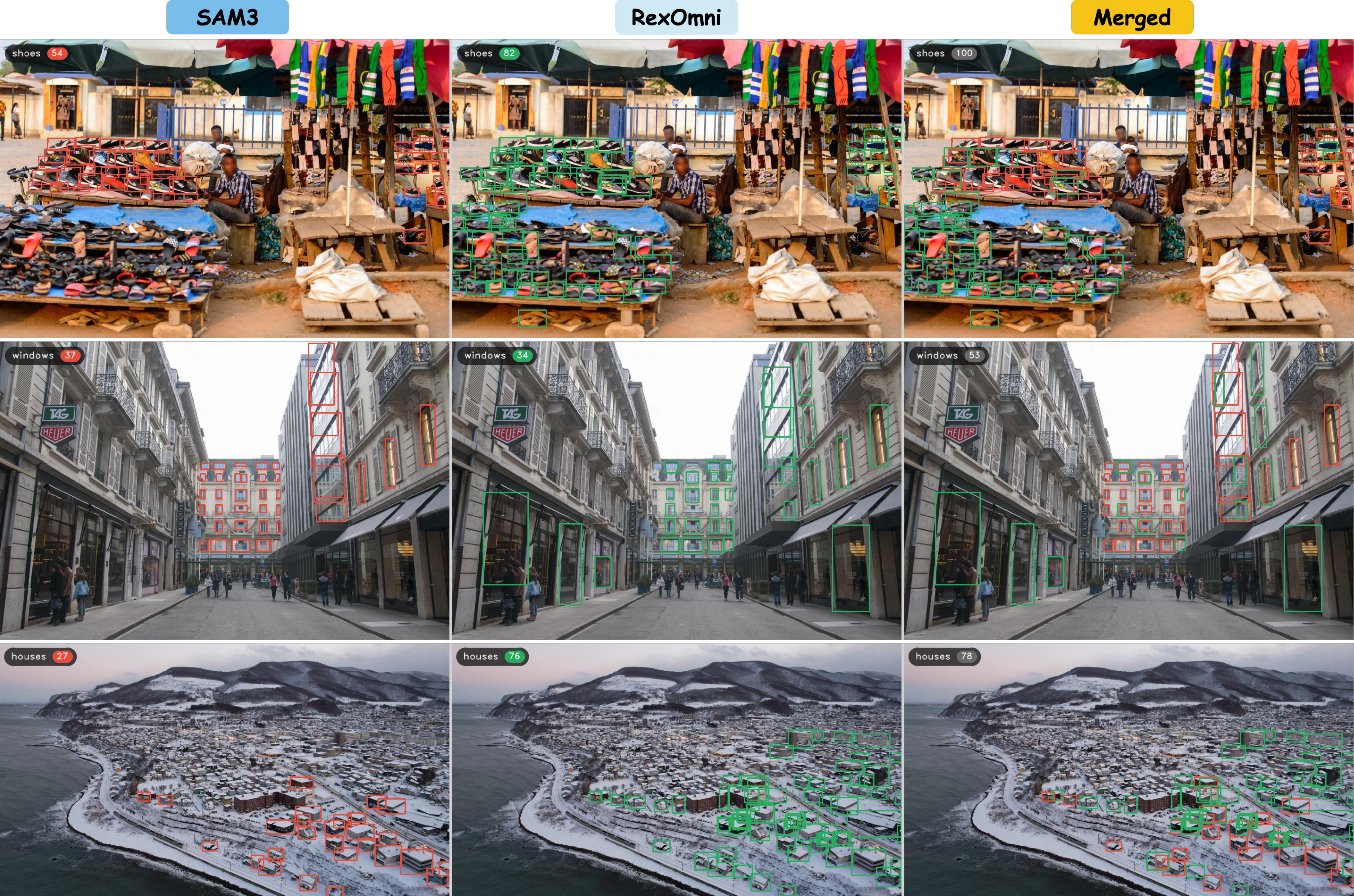}
    \caption{
    \textbf{Cross-model pseudo-label merging for dense localization.}
    SAM3~\citep{sam3} and RexOmni~\citep{rexomni} provide complementary predictions in densely populated scenes.
    We geometrically align their predictions and remove redundant boxes while preserving complementary instances, producing substantially more complete dense annotations.
    Red and green boxes in the merged results denote predictions originating from SAM3 and RexOmni, respectively.
    }
    \label{fig:dense-merge}
\end{figure*}

As illustrated in Fig.~\ref{fig:dense-merge}, the two models provide complementary predictions, motivating cross-model pseudo-label merging.
We first discard RexOmni outputs containing more than 100 boxes for a query, which are typically unreliable.
The remaining SAM3 and RexOmni boxes are aligned by one-to-one Hungarian matching that maximizes total IoU.
A matched pair is considered duplicate if its IoU exceeds $0.5$, or if the intersection covers at least $90\%$ of the smaller box and $60\%$ of the larger box.
Requiring substantial coverage of the larger box prevents near-containment alone from collapsing distinct instances: for example, a small background object may lie almost entirely inside the bounding box of a larger foreground object of the same category, yet should remain a separate instance.
For duplicate pairs, we retain the tighter box.
The thresholds and filtering rules are selected through a small grid search; Sec.~\ref{subsubsection:pseudo_label_quality} reports label quality across the grid.
The resulting dense-localization subset contains \textbf{4.01M} examples and over \textbf{100M} annotated boxes.

\textbf{Referring grounding.}
Our referring-grounding corpus contains \textbf{9.39M} curated examples from 16 public datasets:
aRefCOCO~\citep{arefcoco},
GroundingCap-1M~\citep{LLMDet},
GSEval~\citep{hu2025groundingsuitemeasuringcomplexmultigranular},
GVC~\citep{LLaVA-Grounding},
HC-RefLoCo~\citep{hcrefloco},
Ref-Adv~\citep{Ref-adv},
RefCOCOm~\citep{refcocom},
REIRCOCO~\citep{REIRCOCO},
ReSeDis~\citep{ReSeDis},
RGBT-GroundBench~\citep{RGBT-GroundBench},
RIO~\citep{qu2023rio},
Talk2Car~\citep{talk2car},
AgroVG~\citep{AgroVG},
RefDrone~\citep{RefDrone},
RIS-LAD~\citep{RIS-LAD},
and VRSBench~\citep{Vrsbench}.
Together, these datasets cover natural, embodied, aerial, and remote-sensing imagery and provide substantial variation in object attributes, spatial relationships, target granularity, and scene composition.

We additionally construct approximately \textbf{4M} referring examples from LLaVA-OV-85M, Unsplash, and SA-1B.
Given an image, Qwen3.5-35B-A3B~\citep{qwen35} generates fine-grained referring expressions emphasizing discriminative attributes, spatial relations, and object quantities, and Qwen3.8-27B~\citep{qwen38_27b} predicts the corresponding bounding boxes.
For expressions containing explicit cardinality constraints, we retain a sample only when the stated object count agrees with the number of predicted boxes, which removes a substantial class of inconsistent pseudo-labels.
After combining public and constructed data, the referring-grounding subset contains \textbf{13.39M} examples.

\textbf{Reasoning grounding.}
Our reasoning-grounding subset contains \textbf{727K} unique examples from ten datasets:
ReasonSeg,
ReasonSeg-Inst~\citep{lisa},
MUSE~\citep{muse},
MMR~\citep{Mmr},
LLM-Seg40K~\citep{Llm-seg},
COCO-Tasks~\citep{cocotasks},
RAGNet~\citep{Ragnet},
D-Cube~\citep{D^3},
EarthReason~\citep{Segearth-r1},
and FineCops-Ref~\citep{FineCops-Ref}.
These datasets extend localization beyond explicit object names to queries involving object functions, attributes, relations, spatial context, affordances, and implicit user intent.
For segmentation-based datasets, each annotated target is converted into its tight bounding box without splitting disconnected components.
Examples without valid target regions are removed.

\subsection{More AR GRPO Analysis}
\label{subsection:More AR GRPO analysis}

We further investigate several variants of Group Relative Policy Optimization (GRPO)~\citep{GRPO} for AR policy.
All variants use the localization reward $R$ defined in Sec.~\ref{sec:rl}, and each is evaluated against a matched sequence-level GRPO control under the same data and optimization settings.

\textbf{Sequence-level GRPO.}
For each input prompt $x$, consisting of an image and a localization query, the rollout policy $\pi_{\mathrm{old}}$ samples a group of $G$ responses
$\{y_i\}_{i=1}^{G}$.
Here, $i$ indexes a response within the group, and
$y_i=(y_{i,1},\ldots,y_{i,T_i})$ contains $T_i$ generated tokens.
Each response receives a scalar localization reward $R_i=R(y_i)$.
Following standard GRPO~\citep{GRPO}, we define
\begin{equation}
\bar{R}
=
\frac{1}{G}\sum_{i=1}^{G}R_i,
\qquad
A_i
=
\frac{R_i-\bar{R}}
{\sigma_R+\eta},
\end{equation}
where $\bar{R}$ and $\sigma_R$ are respectively the mean and standard deviation of the $G$ rewards for the same prompt, $A_i$ is the group-relative advantage of response $i$, and $\eta$ is a small constant for numerical stability.
Thus, $A_i>0$ indicates that response $i$ performs better than the group average, while $A_i<0$ indicates the opposite.

The same sequence-level advantage $A_i$ is assigned to all generated tokens in response $y_i$.
For token position $t$, we define the policy ratio
\begin{equation}
r_{i,t}(\theta)
=
\frac{
\pi_{\theta}(y_{i,t}\mid x,y_{i,<t})
}{
\pi_{\mathrm{old}}(y_{i,t}\mid x,y_{i,<t})
},
\end{equation}
where $y_{i,t}$ is the sampled token at position $t$,
$y_{i,<t}$ denotes its preceding tokens,
$\pi_{\theta}$ is the policy being optimized with parameters $\theta$,
and $\pi_{\mathrm{old}}$ is the rollout policy that generated the response.
Following the clipped GRPO objective, the token contribution is
\begin{equation}
\ell_{i,t}
=
\min\!\left(
r_{i,t}(\theta)A_i,\,
\operatorname{clip}\!\left(
r_{i,t}(\theta),1-\delta,1+\delta
\right)A_i
\right),
\end{equation}
where $\delta$ is the clipping range and
$\operatorname{clip}(z,l,u)$ restricts $z$ to $[l,u]$.
Our default sequence-level objective is
\begin{equation}
\mathcal{L}_{\mathrm{seq}}
=
-\frac{1}{G}
\sum_{i=1}^{G}
\frac{1}{T_i}
\sum_{t=1}^{T_i}
\ell_{i,t},
\end{equation}
where $\mathcal{L}_{\mathrm{seq}}$ is the training loss.
We use no additional KL penalty.

\textbf{Structured action masking.}
Inspired by the structured treatment of autoregressive perception actions in Falcon Perception-HD~\citep{falcon-perception-HD}, we explicitly compress LAM's sampled action space according to its box-generation format.
At the first action of each box, the policy chooses only between
$\langle\mathrm{box}\rangle$ and $\langle\mathrm{EOS}\rangle$.
Each of the following four coordinate actions is restricted to
$\mathcal{C}=\{\langle0\rangle,\ldots,\langle1000\rangle\}$.
The closing $\langle/\mathrm{box}\rangle$ token is inserted deterministically and is excluded from the sampled action space.
For sampled state $s_t$, the valid action set is therefore
\begin{equation}
\mathcal{V}(s_t)
=
\begin{cases}
\{\langle\mathrm{box}\rangle,\langle\mathrm{EOS}\rangle\},
& t\ \text{is a box-start position},\\
\mathcal{C},
& t\ \text{is a coordinate position}.
\end{cases}
\end{equation}
We renormalize the original full-vocabulary policy over this set:
\begin{equation}
\pi_{\theta}^{\mathrm{mask}}(a\mid s_t)
=
\frac{
\pi_{\theta}(a\mid s_t)\,
\mathbf{1}[a\in\mathcal{V}(s_t)]
}{
\sum_{v\in\mathcal{V}(s_t)}
\pi_{\theta}(v\mid s_t)
}.
\end{equation}
Here, $a$ is a candidate token,
$\pi_{\theta}(a\mid s_t)$ is its original full-vocabulary probability,
$\pi_{\theta}^{\mathrm{mask}}(a\mid s_t)$ is the renormalized probability,
$\mathbf{1}[\cdot]$ is the indicator function,
and $v$ indexes the valid actions in $\mathcal{V}(s_t)$.
Although this compressed action space eliminates structurally invalid sampled actions, it does not improve performance relative to its matched sequence-level GRPO control under standard decoding.

\textbf{Fine-grained credit assignment.}
Standard GRPO assigns the same sequence-level advantage $A_i$ to every token, even when only part of a predicted box is responsible for a localization error.
Perceval~\citep{Min_2026_CVPR} addresses a related credit-assignment problem using token-level process supervision.
Inspired by this idea, we construct a GT-privileged counterfactual verifier for localization.

We first match predicted and ground-truth boxes.
For each matched predicted box, we replace one coordinate at a time with its corresponding ground-truth coordinate while keeping the matching fixed.
A coordinate is marked as harmful if this replacement allows the matched pair to satisfy additional predefined IoU thresholds.
For an unmatched predicted box, its box-start action is marked as harmful.
Let $m_{i,t}\in\{0,1\}$ denote this error indicator for token $t$ in response $i$.
We define
\begin{equation}
A_{i,t}^{\mathrm{perc}}
=
A_i
-
\lambda m_{i,t}|A_i|,
\qquad
\lambda=0.1,
\end{equation}
where $A_{i,t}^{\mathrm{perc}}$ is the token-specific advantage,
$A_i$ is the original sequence-level advantage,
$m_{i,t}$ indicates whether the action is identified as harmful,
and $\lambda$ controls the strength of the local correction.

We evaluate two credit granularities.
The \emph{token-level} variant modifies only the identified coordinate or box-start action.
The \emph{box-level} variant broadcasts the correction to the five semantic actions of the corresponding box, namely its box-start token and four coordinate tokens.
Both variants use the same counterfactual verifier.
Neither provides a consistent improvement over sequence-level GRPO across our fixed validation sets, and box-level credit does not outperform token-level credit.

Overall, neither structured action masking nor finer token- or box-level credit assignment provides a stable advantage over clean sequence-level GRPO.
We therefore adopt the simpler sequence-level AR-GRPO formulation in LAM++.
Detailed numbers are reported in Sec.~\ref{subsubsection:rl_details}.

\subsection{MTP GRPO Analysis}
\label{subsection:MTP GRPO analysis}

We further investigate whether GRPO~\citep{GRPO} can directly optimize LAM's MTP policy.
Multi-token prediction~\citep{gloeckle2024better} predicts multiple tokens in parallel, and LAM~\citep{lam} adapts this mechanism to box generation with six parallel prediction positions.
Native LAM MTP inference, however, applies format handling and post-processing to raw model predictions before they are used by subsequent decoding steps.
Directly optimizing this processed trajectory would make the sampled raw actions differ from the actions represented in the executed trajectory.
We therefore define an explicit \emph{raw MTP policy} that preserves action--trajectory consistency during GRPO.

\textbf{Raw MTP policy.}
The category prefix
$\langle\mathrm{ref}\rangle query \langle/\mathrm{ref}\rangle$
is provided deterministically and excluded from the policy loss.
At MTP step $b$, the model produces six full-vocabulary categorical distributions in parallel.
For response $i$, we denote the sampled block by
\begin{equation}
\mathbf{a}_{i,b}
=
(a_{i,b,0},a_{i,b,1},\ldots,a_{i,b,5}),
\end{equation}
where $i$ indexes a sampled response,
$b$ indexes the MTP decoding step,
$j\in\{0,\ldots,5\}$ indexes one of the six parallel positions,
and $a_{i,b,j}$ is the token sampled at position $j$.
We use $h_{i,b}$ to denote the committed raw history before block $b$.

Termination is controlled only by position $0$.
If $a_{i,b,0}=\langle\mathrm{EOS}\rangle$, only this EOS action is committed and generation terminates.
Otherwise, all six sampled positions are committed.
We denote the committed action positions by
\begin{equation}
\mathcal{I}_{i,b}
=
\begin{cases}
\{0\},
& a_{i,b,0}=\langle\mathrm{EOS}\rangle,\\
\{0,1,\ldots,5\},
& \text{otherwise},
\end{cases}
\end{equation}
where $\mathcal{I}_{i,b}$ is therefore either the single termination action or all six positions of a non-terminal block.
EOS tokens sampled at positions $1$--$5$ do not terminate generation.

No grammar constraint or corrective post-processing is applied to the raw training trajectory.
Invalid markup, non-coordinate tokens, malformed coordinates, and other raw predictions are committed exactly as sampled and are scored as part of the resulting sequence.
This ensures that policy optimization is performed on the actions actually sampled from the raw MTP distribution.

\textbf{Exact policy replay.}
For each sampled action, we preserve its block boundary, committed history, parallel position, and rollout log-probability.
During replay, the same raw history and sampled token are used without applying the native MTP post-processing.
For position $j$ of block $b$, the policy ratio is
\begin{equation}
r_{i,b,j}(\theta)
=
\frac{
\pi_{\theta}(a_{i,b,j}\mid h_{i,b},j)
}{
\pi_{\mathrm{old}}(a_{i,b,j}\mid h_{i,b},j)
},
\end{equation}
where $\pi_{\mathrm{old}}$ is the rollout policy,
$\pi_{\theta}$ is the policy being optimized,
$h_{i,b}$ is the committed raw history before block $b$,
and $j$ identifies the parallel prediction position.
The numerator and denominator therefore evaluate the same sampled token under the same raw MTP state.

Using the sequence-level group-relative advantage $A_i$ defined in Sec.~\ref{subsection:More AR GRPO analysis}, each sampled MTP action contributes
\begin{equation}
\ell_{i,b,j}
=
\min\!\left(
r_{i,b,j}(\theta)A_i,\,
\operatorname{clip}\!\left(
r_{i,b,j}(\theta),1-\delta,1+\delta
\right)A_i
\right),
\end{equation}
where $\delta$ is the same clipping range used in AR-GRPO and
$\ell_{i,b,j}$ is the clipped objective for that sampled MTP action.

Let
\begin{equation}
N_i
=
\sum_{b=1}^{B_i}
|\mathcal{I}_{i,b}|
\end{equation}
be the total number of sampled MTP actions in response $i$, where
$B_i$ is its number of generated MTP blocks and
$|\mathcal{I}_{i,b}|$ is the number of committed actions in block $b$.
The MTP objective is
\begin{equation}
\mathcal{L}_{\mathrm{MTP}}
=
-\frac{1}{G}
\sum_{i=1}^{G}
\frac{1}{N_i}
\sum_{b=1}^{B_i}
\sum_{j\in\mathcal{I}_{i,b}}
\ell_{i,b,j},
\end{equation}
where $G$ is the number of sampled responses per prompt and
$\mathcal{L}_{\mathrm{MTP}}$ is the resulting raw-MTP GRPO loss.
Thus, AR-GRPO and MTP-GRPO use the same sequence-level reward and group-relative objective, while differing in how their policy actions and trajectories are constructed.

\textbf{Optimization behavior.}
MTP-GRPO is considerably more expensive to train in our implementation because on-policy optimization requires block-wise rollout and replay together with the corresponding KV-history management.
For matched-scale, one-epoch runs, MTP-GRPO takes approximately $2.7\times$ the wall-clock training time of AR-GRPO.

Despite optimizing only the raw MTP policy, MTP-GRPO also changes the AR policy through their shared model parameters, providing the reverse direction of the cross-policy transfer observed with AR-GRPO.
Relative to high-resolution SFT, MTP-GRPO on LVIS-p lowers overall mRecall from 62.84 to 62.15 under AR decoding and raises it slightly from 62.11 to 62.33 under native MTP decoding (Tab.~\ref{tab:lvis_full_ablation}).
On the same LVIS-p training subset, AR-GRPO achieves higher overall mRecall under both decoding policies (65.18 and 64.43, respectively).
We therefore use AR-GRPO in the final training recipe and retain MTP as the efficient drafting policy for GeoSpec.

\subsection{More Evaluation Results}
\label{subsectioin:More Experiments Results}

\subsubsection{Detection}

\begin{figure}[htbp]
    \centering
    \includegraphics[width=\linewidth]{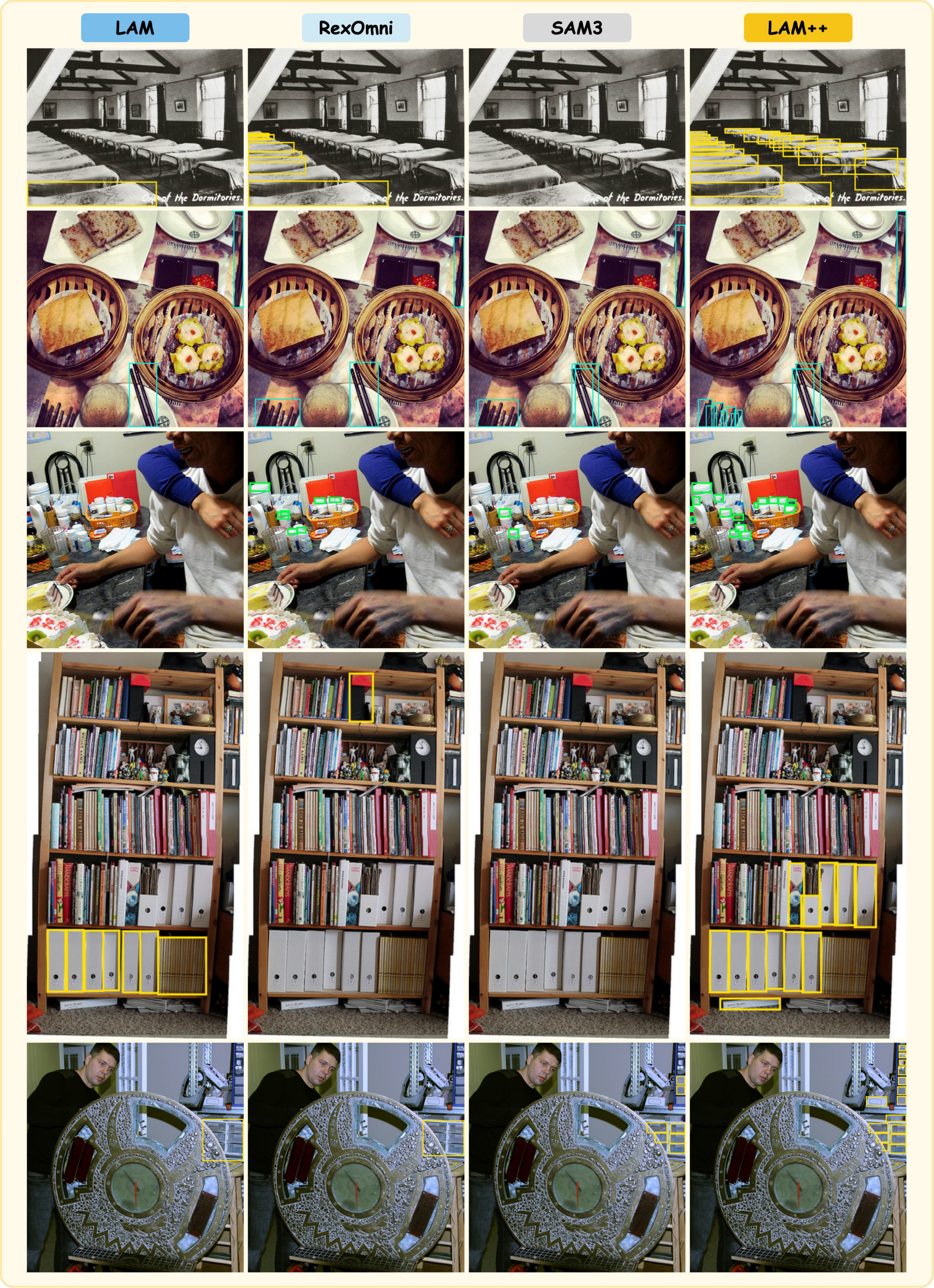}
    \caption{
    \textbf{Qualitative results on LVIS.}
    LAM++ provides more complete instance coverage and more precise box localization than the original LAM on representative detection examples.
    }
    \label{fig:vis-lvis}
\end{figure}

\begin{figure}[htbp]
    \centering
    \includegraphics[width=\linewidth]{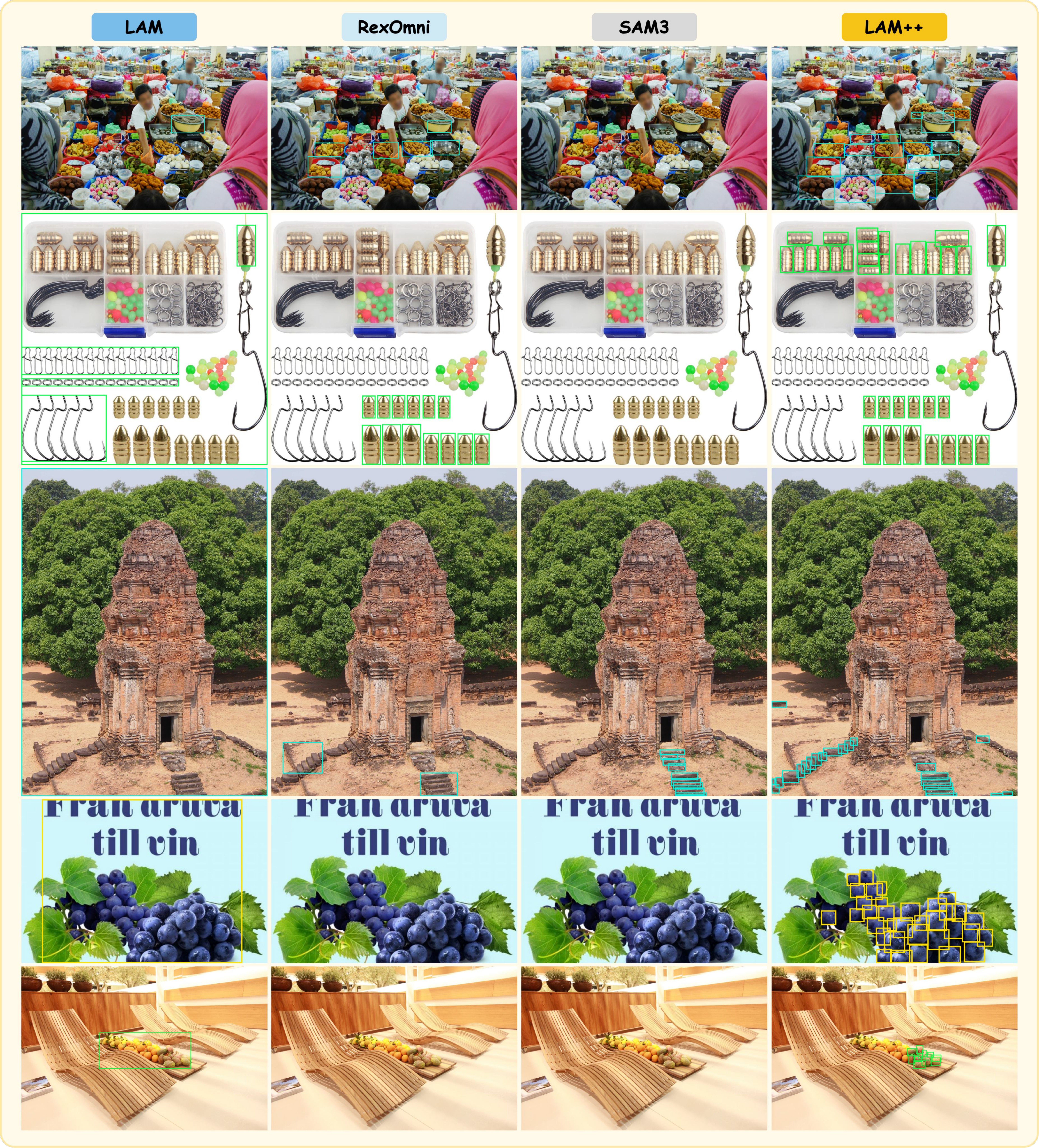}
    \caption{
    \textbf{Qualitative results on SACo-Gold.}
    LAM++ more reliably localizes individual targets with accurate boxes, particularly in challenging scenes with multiple instances.
    }
    \label{fig:vis-saco}
\end{figure}

We provide detailed detection results on SACo-Gold~\citep{sam3}, COCO~\citep{mscoco}, and LVIS~\citep{lvis} in
Tabs.~\ref{tab:saco_detailed}, \ref{tab:coco_detailed}, and
\ref{tab:lvis_detailed}, respectively.
Across all three benchmarks, LAM++ substantially improves over the original LAM and remains consistently strong across a wide range of IoU thresholds.
LAM++ {AR} achieves the best overall mF1 on all three benchmarks, {with GeoSpec within 0.40 mF1 points of AR on each.}
Importantly, the gains persist under stricter IoU thresholds, indicating that the improvement comes not only from better instance coverage but also from more accurate box geometry.
The qualitative comparisons in Figs.~\ref{fig:vis-lvis} and~\ref{fig:vis-saco} are consistent with this trend, showing fewer missed instances and more precise localization on representative examples.
Together, these results demonstrate that LAM++ improves both detection completeness and fine-grained geometric accuracy across diverse detection settings.

\input{tabs/detection_saco_gold}
\input{tabs/detection_coco}
\input{tabs/detection_lvis}

\FloatBarrier
\subsubsection{Referring Grounding and Cross-Domain Generalization}

\input{tabs/refcocog_detailed}
\input{tabs/visdrone_detailed}

We report detailed referring-grounding results on RefCOCOg~\citep{refcocog} together with cross-domain evaluation on VisDrone~\citep{visdrone}, in Tabs.~\ref{tab:refcocog_detailed} and \ref{tab:visdrone_detailed}.
On both benchmarks, LAM++ consistently improves over the original LAM under both AR and Hybrid decoding, showing that the gains transfer beyond generic detection to fine-grained referring expressions and distinct visual domains.

On VisDrone, GeoSpec approaches the dedicated SAM3~\citep{sam3} while outperforming the evaluated VLM baselines.
Tab.~\ref{tab:main-results} shows the same trend on HumanRef, RefBench-PRO, and Talk2Car, where LAM++ improves over {LAM AR under its default setting by 9.39, 17.51, and 11.73 mF1 points, respectively}.
Together, these results indicate that LAM++ improves not only instance coverage but also precise geometric grounding across diverse referring formulations and visual domains.

\FloatBarrier
\subsubsection{Dense Scene}

\begin{figure}[htbp]
    \centering
    \includegraphics[width=\linewidth]{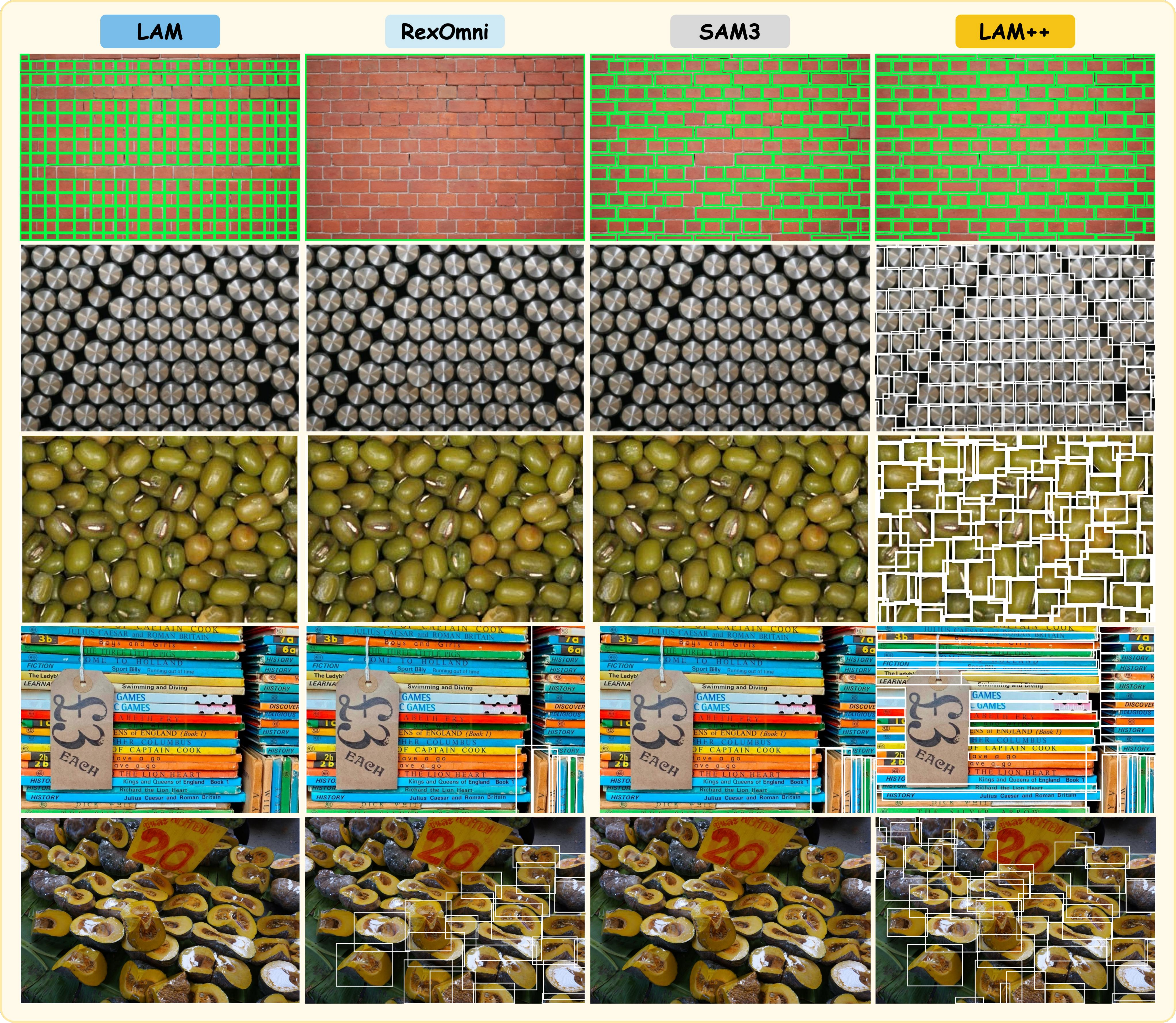}
    \caption{
Visualization results on Dense200.
    }
    \label{fig:vis-dense200}
\end{figure}

We further evaluate dense localization on Dense200~\citep{rexomni}, which contains challenging scenes with many small and repeated instances.
Detailed results are reported in Tab.~\ref{tab:dense200_detailed}.
LAM++ {AR} achieves the strongest overall performance, reaching \textbf{{74.34 mF1}} and \textbf{{72.28 mRecall}}, substantially outperforming the original LAM, RexOmni, SAM3, and substantially larger VLMs.
Compared with LAM Hybrid, LAM++ {GeoSpec} improves mF1 from 61.70 to {72.68} and mRecall from 59.03 to {70.77}, demonstrating a large reduction in missed instances under crowded conditions.

The advantage remains pronounced under stricter localization criteria.
At IoU $0.9$, LAM++ GeoSpec achieves {55.91} F1, compared with 39.50 for SAM3, 28.95 for RexOmni, and 42.42 for Qwen-3.8-27B.
This indicates that the gain does not come merely from predicting more boxes: LAM++ also preserves accurate box geometry for densely packed objects.
Together with the qualitative examples in Fig.~\ref{fig:vis-main-paper}, these results show that LAM++ substantially alleviates the under-localization behavior of previous generative localizers, which often miss repeated instances or merge multiple nearby objects into coarse predictions.
\input{tabs/dense200_detailed}

\FloatBarrier
\subsubsection{Reasoning}

\input{tabs/reasonseg_detailed}

We further evaluate reasoning-intensive grounding on ReasonSeg~\citep{lisa}, with detailed results reported in Tab.~\ref{tab:reasonseg_detailed}.
LAM++ substantially improves over the original LAM and RexOmni, demonstrating that the proposed post-training recipe also transfers to queries requiring semantic reasoning beyond explicit object references.
{GeoSpec scores 56.12 mF1 on ReasonSeg, slightly above greedy AR (55.76).}

\FloatBarrier
\subsection{Performance Details on LVIS}
\label{subsection:full results on LVIS}

To better understand where each post-training component improves localization, we provide the complete LVIS breakdown in Tab.~\ref{tab:lvis_full_ablation}.
We partition LVIS queries into four diagnostic subsets: \emph{dense}, containing at least eight ground-truth boxes; \emph{small}, whose mean target-box area is below $0.5\%$ of the image area; \emph{long-tail}, corresponding to LVIS categories marked as rare; and \emph{normal}, containing none of the above properties.
The statistics of these subsets are summarized in Tab.~\ref{tab:lvis_split_statistics}.
The failure subsets are not mutually exclusive, since a query may simultaneously contain dense, small, and long-tail targets.
Notably, small-target cases account for $32.6\%$ of the validation queries but only $13.04\%$ of the training queries, making the validation set substantially more challenging.

\textbf{Failure analysis of LAM.}
The detailed results confirm that LAM's performance gap is highly concentrated in dense scenes and small targets.
Under AR decoding, LAM trails SAM3 by only $0.59$ mF1 on long-tail cases, but the gap increases to $7.87$ on normal cases, $16.77$ on small-target cases, and $23.51$ on dense cases.
The degradation is even larger under MTP decoding, particularly for dense scenes, where the original LAM achieves only $12.61$ mF1.
These results motivate our failure-driven post-training strategy rather than uniformly scaling supervision across all LVIS cases.

\textbf{Effect of supervised post-training.}
Both randomly sampled silver labels (RSL) and failure-focused silver labels (SSL) substantially improve the original LAM.
Compared with RSL, SSL further improves AR performance on dense cases from $27.14$ to $28.82$ mF1 and on small targets from $29.97$ to $30.57$ mF1, confirming that targeted data selection improves the intended failure modes.
However, this specialization slightly reduces performance on normal cases and therefore lowers the overall mF1 from $54.13$ to $53.17$.
This behavior is consistent with the composition of LVIS: normal queries still dominate both training and validation, while aggressive dense-scene supervision encourages longer predictions and can increase over-generation on ordinary scenes.

Reformulating SSL training into the single-query setting consistently improves both decoding policies, increasing overall mF1 to $54.14$ for AR and $52.43$ for MTP.
The largest SFT improvement then comes from high-resolution visual processing.
It raises overall AR mF1 from $54.14$ to $64.16$, with especially large gains on dense cases ($29.80\rightarrow43.16$) and small targets ($31.19\rightarrow47.13$).
At this stage, the AR policy already surpasses the SAM3 reference on every LVIS subset, suggesting that insufficient visual granularity is a major source of the original localization gap.

\textbf{Effect of reinforcement learning.}
AR-GRPO further improves the high-resolution SFT model, reaching $66.21$ overall mF1 when trained on full LVIS.
Importantly, the failure-focused LVIS-p subset uses only about $40\%$ of the training data yet reaches a comparable $65.87$ mF1, while slightly improving the dense and small subsets to $45.59$ and $49.57$, respectively.
This supports the use of targeted difficult examples for RL rather than simply increasing rollout volume.
AR-GRPO also improves MTP decoding without directly optimizing the MTP policy, increasing its overall mF1 from $62.48$ after SFT to $63.85$, proving clear cross-policy transfer through the shared parameters.

Direct MTP-GRPO exhibits the reverse transfer as well: optimizing MTP raises AR mF1 from $64.16$ after SFT to $65.71$.
However, the resulting policy is noticeably more conservative.
For example, dense-case AR recall drops from $42.01$ with AR-GRPO on LVIS-p to $36.09$ with MTP-GRPO, and overall recall decreases from $65.18$ to $62.15$.
Thus, although MTP-GRPO confirms bidirectional transfer between the two decoding policies, it does not resolve the coverage errors that dominate dense localization.
We consequently use AR-GRPO as the final RL post-training strategy.

\input{tabs/ablation-on-lvis}
\input{tabs/lvis_split_statistics}

\FloatBarrier
\subsection{Detailed Training Recipe Ablations}
\label{subsection:training_ablation_details}

We conduct controlled training ablations on LVIS~\citep{lvis}, which provides high-quality annotations and substantial variation in target size, scene density, and category frequency.
The following experiments analyze the individual training choices summarized in Fig.~\ref{fig:ablation-on-lvis}.

\textbf{Failure-driven data selection.}
We partition LVIS cases into four subsets:
\emph{dense}, with more than eight ground-truth boxes per query;
\emph{small}, with mean target-box area below $0.5\%$ of the image area;
\emph{long-tail}, containing queries marked as rare; and
\emph{normal}, covering the remaining cases.
As shown in Tab.~\ref{tab:lvis_full_ablation}, LAM is relatively competitive with SAM3~\citep{sam3} on normal and long-tail cases but exhibits much larger gaps on dense scenes and small targets.

From the silver-label pool constructed in Sec.~\ref{sec:data}, we build two controlled 450K training sets:
\textbf{Random Sample Silver Labels (RSL)}, sampled uniformly from the pool, and
\textbf{Selected Silver Labels (SSL)}, biased toward dense and small-target examples.
Both substantially improve LAM, while SSL produces larger gains on the targeted dense and small subsets.
However, because normal cases dominate the LVIS validation set, this specialization slightly reduces the overall metric relative to RSL.
This suggests a coverage--precision trade-off: stronger dense supervision encourages more exhaustive predictions but can also increase over-generation on ordinary scenes.

\textbf{Single-query SFT.}
Using the same SSL data, we replace LAM's multi-query training format with the single-query formulation introduced in Sec.~\ref{sec:sft}.
This consistently improves both AR and MTP decoding across LVIS subsets and also narrows the AR--MTP performance gap.
The result supports our hypothesis that separating localization concepts reduces cross-concept interference and encourages more complete localization of each query.

\textbf{High-resolution SFT.}
We next apply the high-resolution visual processing described in Sec.~\ref{sec:sft}, resizing the shorter image side to 1024 pixels under MoonViT's~\citep{kimiteam2025kimivltechnicalreport} native-resolution scheme.
This produces the largest gain among the SFT ablations.
Improvements are especially pronounced on dense scenes and small targets, indicating that insufficient visual granularity is a major bottleneck for localization.
The resulting SFT model also surpasses SAM3~\citep{sam3} on the overall LVIS metric.

\textbf{Failure-focused RL.}
Starting from the high-resolution single-query SFT checkpoint, we apply the localization reward and AR-GRPO formulation from Sec.~\ref{sec:rl}.
To test whether RL benefits more from difficult examples than from additional data volume, we construct \textbf{LVIS-p}, a failure-focused subset containing dense, small-target, and long-tail cases together with a small fraction of normal examples.
Although LVIS-p contains only about 40\% of the full LVIS training data, AR-GRPO on LVIS-p achieves gains comparable to training on the full set.
This suggests that failure-focused sampling provides a more efficient source of RL supervision than uniform scaling.

\textbf{Cross-policy transfer.}
AR-GRPO improves not only AR decoding but also MTP decoding, even though the MTP policy receives no direct RL loss.
We attribute this behavior to the shared model parameters underlying the two decoding policies.
Conversely, direct MTP-GRPO also changes AR performance, demonstrating bidirectional cross-policy transfer.
However, MTP-GRPO shifts both policies toward a more conservative operating point: precision increases while recall decreases, particularly on dense scenes.
Since missed instances are the dominant failure mode in dense localization, we adopt \textbf{AR-GRPO} as the final RL post-training strategy.
Additional details of the MTP rollout formulation and optimization behavior are provided in Appendix Sec.~\ref{subsection:MTP GRPO analysis}.

\newpage
\subsection{Additional GeoSpec Analysis}
\label{subsection:geospec_details}

We provide additional analysis of GeoSpec, including a detailed coordinate-tolerance sweep, its dependence on target size, and several decoding details concerning box ordering, termination, and draft rejection.

\textbf{Detailed coordinate-tolerance ablation.}
To isolate the effect of coordinate tolerance from the verification interval, we fix $K=1$ and evaluate different values of $\epsilon$ on the dense LVIS subset, containing 6,037 image--query cases and 118,355 ground-truth boxes.
The AR verifier uses greedy decoding, and coordinate acceptance follows exactly the criterion defined in Sec.~\ref{sec:geospec}; structural tokens require exact agreement.

\input{tabs/geospec_epsilon_detailed}

Tab.~\ref{tab:geospec_epsilon_detailed} shows a smooth trade-off between verification tolerance and localization quality.
When $\epsilon=0$, coordinate tokens must exactly agree with the AR verifier, corresponding to the strict speculative-verification baseline.
This setting nearly preserves AR accuracy, achieving 45.46 mF1 compared with 45.51 for AR, but only 37.94\% of drafted boxes are fully accepted.
Relaxing the tolerance substantially improves draft acceptance: the full-box acceptance rate increases to 74.06\% at $\epsilon=3$ and 76.58\% at $\epsilon=7$, while mF1 decreases by only 0.11 and 0.20 points, respectively.
Beyond this range, acceptance improves only gradually, whereas localization quality continues to decrease.
We therefore use $\epsilon=7$ as a moderate operating point that captures most of the available acceptance gain without overly relaxing geometric verification.

\textbf{Sensitivity to target size.}
A fixed coordinate tolerance has different geometric effects for targets of different sizes.
For a small box, the same absolute coordinate displacement represents a larger fraction of its spatial extent than for a large box.
We therefore partition ground-truth boxes according to their area relative to the full image and report the resulting localization quality in Tab.~\ref{tab:geospec_epsilon_size}.

\input{tabs/geospec_epsilon_size}

For this diagnostic, predicted and ground-truth boxes are matched one-to-one within each image--query case by maximizing total IoU, and unmatched ground-truth boxes receive IoU zero.
The reported GT-box micro mIoU therefore reflects both localization quality and missed instances.
The effect of increasing $\epsilon$ is concentrated on smaller targets: boxes occupying $0.01\%$--$0.2\%$ of the image degrade progressively as the tolerance becomes large, whereas boxes occupying at least $1\%$ remain comparatively stable.
This behavior is consistent with a fixed coordinate deviation constituting a larger relative perturbation for small boxes, and provides another reason to avoid overly relaxed verification.

\textbf{Sequential verification protocol.}
The final GeoSpec configuration uses $K=2$ and $\epsilon=7$.
In each decoding cycle, MTP drafts up to $K$ consecutive boxes, stopping draft construction early if it proposes EOS.
The resulting draft sequence is passed through the AR verifier in a single causal teacher-forcing forward pass.
Thus, target verification is parallel in computation, but draft acceptance remains sequential in logic.
Tokens are checked from left to right, and GeoSpec commits only the longest prefix that satisfies the verification criterion.
At the first mismatch, AR completes the current box and the next MTP drafting cycle starts from the corrected context.

\textbf{Different MTP and AR box orderings.}
GeoSpec verifies the serialized box sequence directly and does not perform set-level matching or reordering between the MTP and AR predictions.
For example, suppose the AR policy prefers the order $(A,B,C)$ while MTP drafts $(B,A,C)$.
The initial structural token may agree, but the coordinates of the first box will typically fail verification.
GeoSpec then retains only the accepted prefix, lets AR complete its preferred box $A$, and restarts MTP drafting from the resulting context.

We deliberately avoid post-hoc Hungarian matching between the $K$ drafted boxes and hypothetical AR boxes.
AR predictions for later draft positions are conditioned on the preceding draft tokens; once an earlier token is rejected and replaced by AR, this causal context changes.
Consequently, later verification results computed under the rejected prefix cannot be safely reused.
Ordering disagreement therefore mainly reduces the accepted draft length and decoding efficiency.
For $\epsilon>0$, two sufficiently close coordinate sequences may still satisfy the geometric acceptance criterion; this is the intended approximation introduced by GeoSpec.

\textbf{Applying GeoSpec to models without a native MTP policy.}
GeoSpec requires a drafter, and LAM provides one at no additional cost because it is trained with an MTP loss, which is why GeoSpec needs neither extra training nor architectural changes here.
For an autoregressive localization model without such a head, retraining the target model is unnecessary: a lightweight draft module can be attached on top of the frozen backbone, as in Medusa~\citep{cai2024medusa}, EAGLE~\citep{li2024eagle}, and DFlash~\citep{dflash}, which train only the draft module.
The localization-specific part of GeoSpec is independent of where the drafts come from: the acceptance rule replaces exact token agreement with a geometric tolerance on coordinate tokens while keeping structural tokens exact, and commits the longest valid prefix.
It therefore applies to any model that emits boxes as coordinate-token sequences, since it exploits a property of the output space rather than of LAM's architecture.
Two conditions carry over to any drafter: it must share the coordinate tokenization of the target model, so that the tolerance is defined in the same normalized space, and it should share the box-ordering convention, since ordering disagreement shortens the accepted prefix.
Sec.~\ref{subsubsection:box_order} quantifies the effect of ordering mismatch.

\textbf{Early MTP termination.}
An EOS proposed by MTP is treated as a draft token rather than an unconditional termination signal.
Unlike coordinate tokens, EOS requires exact agreement with the AR verifier.
If MTP proposes EOS while AR predicts another $\langle\mathrm{box}\rangle$, the draft EOS is rejected and AR generates the next box.
If both policies predict EOS, it is accepted and generation terminates.
Conversely, if MTP proposes another box while AR predicts EOS, the box-start token is rejected and AR terminates.
Thus, an early MTP EOS cannot by itself truncate a GeoSpec output; disagreement only incurs additional fallback computation.

\textbf{Draft rejection and suffix invalidation.}
GeoSpec does not treat a drafted box as an atomic accept-or-reject unit.
If the first mismatch occurs inside a box, the matching token prefix of that box is retained and AR generates only its remaining tokens.
However, all subsequent draft tokens are discarded.

More formally, let $L$ denote the length of the consecutively accepted prefix across a draft of $K$ boxes.
Since each non-terminal box contains $B=6$ tokens,
\begin{equation}
q
=
\left\lfloor\frac{L}{B}\right\rfloor,
\qquad
r
=
L\bmod B,
\qquad
B=6,
\end{equation}
where $q$ is the number of completely accepted boxes and $r$ is the number of accepted tokens in the next box.
GeoSpec commits the $q$ complete boxes and the $r$-token prefix, after which AR completes the current box.
All remaining drafted boxes are discarded.
In particular, if rejection occurs inside the first drafted box, all later $K-1$ boxes are discarded.

This suffix invalidation follows directly from causal conditioning.
After a rejected draft token is replaced by an AR token, every subsequent AR distribution must be conditioned on the corrected prefix rather than the rejected draft prefix.
Previously computed verification results for later tokens are therefore no longer valid.
The same effect explains the verification-interval trade-off observed in Fig.~\ref{fig:tradeoff}(d): larger $K$ amortizes AR verification when early drafts are accepted, but wastes more speculative computation when an early mismatch invalidates a longer suffix.

\subsection{Detailed Accuracy--Efficiency Analysis}
\label{subsection:efficiency_details}

All experiments in Fig.~\ref{fig:tradeoff} are conducted on the LVIS validation set or its subsets using the {AR-GRPO checkpoint from the LVIS ablation} in Sec.~\ref{sec:ablation}.
GeoSpec requires no additional training: it directly uses the checkpoint's MTP policy for drafting and AR policy for verification.
Thus, these experiments isolate decoding-time effects under fixed model weights.

\textbf{Overall accuracy--efficiency trade-off.}
As shown in Fig.~\ref{fig:tradeoff}(a), GeoSpec preserves the localization accuracy of pure AR decoding while increasing decoding throughput by approximately $68\%$.
It also substantially improves over the original LAM~\citep{lam} while recovering much of the parallel-decoding efficiency of MTP.
This shows that geometry-aware speculative verification can retain AR-level localization quality without paying the full cost of sequential decoding.

\textbf{Verify interval and coordinate tolerance.}
We evaluate the two GeoSpec hyperparameters under settings chosen to expose their respective effects.
The verify interval $K$ controls the global verification schedule, so we evaluate it on the full LVIS validation set.
As shown in Fig.~\ref{fig:tradeoff}(d), increasing $K$ reduces verification frequency but increases wasted computation when inaccurate drafts require correction, with $K=2$ providing the best overall efficiency.

The coordinate tolerance $\epsilon$ determines whether MTP-drafted coordinates are accepted by the AR verifier.
We evaluate it on the dense LVIS subset, where longer multi-box sequences make changes in draft acceptance and correction behavior more pronounced.
As shown in Fig.~\ref{fig:tradeoff}(e), increasing $\epsilon$ raises draft acceptance, but the efficiency gain quickly saturates while localization accuracy gradually decreases.
We therefore use $K=2$ and $\epsilon=7$.

\textbf{Scaling with scene density and query count.}
For both scaling analyses, we select the 5,000 LVIS validation images with the most queries and separately group the same images by target-box count and query count.
As shown in Fig.~\ref{fig:tradeoff}(b,c), the original LAM degrades substantially as either factor increases, whereas LAM++ GeoSpec remains more robust.

As scene density increases, more decoded boxes amortize the fixed cost of high-resolution image encoding and prefix prefill, allowing GeoSpec to approach or exceed the end-to-end box throughput of LAM AR.
As query count increases, the image-prefix KV states are computed once and reused across independent single-query decoding runs.
This amortizes the additional cost of single-query inference and keeps LAM++ throughput close to LAM AR even in high-query regimes.
These experiments isolate decoding behavior; the full inference cost of each method, including end-to-end latency, peak memory, and estimated FLOPs, is reported in Sec.~\ref{subsubsection:inference_cost}.

\subsection{Data Audit and Additional Analyses}
\label{subsection:additional_analyses}

This section collects a train--test contamination audit, an analysis of pseudo-label quality, the evaluation protocols together with an attribution of the gains of LAM++, detailed RL ablations, and an analysis of box-order mismatch in GeoSpec.

\subsubsection{Train--Test Contamination Audit}
\label{subsubsection:contamination}

\textbf{Data isolation.}
For every public dataset with official splits, we use only its training split.
The silver-label pool (Sec.~\ref{sec:data}) contains images only from LLaVA-OV-85M, Unsplash, and SA-1B, with annotations generated by SAM3.
From LVIS, COCO, SACo-Gold, Objects365, and OpenImages, we borrow only category names as the query vocabulary; no image or annotation from LVIS, COCO, or SACo-Gold is used.
Since LLaVA-OV-85M contains part of SA-1B, we de-duplicate the two sources by SA-1B image IDs.
Since part of SACo-Gold is drawn from SA-1B, we remove all 997 SACo-Gold images from the pool by exact SA-1B ID matching.

\textbf{Image-level audit.}
We de-duplicate all training images, obtaining 24,575,924 unique images, and match their SHA-256 fingerprints against all evaluation images of the other ten benchmarks.
The silver-label pool has no match with any benchmark.
All matches come from the training splits of three public referring datasets built on COCO training images, namely aRefCOCO (2,566 images), RefCOCOm (346), and REIRCOCO (3,738), and correspond to LVIS val images, most of which are drawn from COCO train2017; no other benchmark has any match.
These overlaps are image-level only: the referring datasets provide referring expressions with one or a few target boxes, whereas LVIS evaluates category queries with all instances of each category, and no LVIS annotation is used for training.
As shown in Tab.~\ref{tab:lvis_dedup}, removing all LVIS val images that appear in the training set (15,160 of the 69,993 query cases) does not lower performance.

\input{tabs/lvis_dedup}

\textbf{Category vocabulary.}
Borrowing category names makes the training queries overlap with the categories of LVIS, COCO, and SACo-Gold, but this does not explain the gains of LAM++.
Relative to LAM under its default setting, LAM++ GeoSpec improves mF1 by 11.7 points on average on the six benchmarks whose queries are not category names (Talk2Car, HumanRef, RefCOCOg, RefBench-PRO, ReasonSeg, and ScreenSpot-Pro), comparable to its {12.9-point} average gain on LVIS, COCO, and SACo-Gold.

\subsubsection{Pseudo-Label Quality}
\label{subsubsection:pseudo_label_quality}

\textbf{Silver detection labels.}
The 6.2M silver detection labels are produced by SAM3 in its native mode, with one category name per query.
SAM3 reaches 59.61, 63.67, and 55.50 mF1 on LVIS, COCO, and SACo-Gold (Tab.~\ref{tab:main-results}), which indicates the noise level of these labels.
LAM++, trained with them, surpasses SAM3 on all three benchmarks ({65.51, 67.31, and 65.36} mF1), suggesting that label noise does not cap its performance.

\textbf{Constructed referring labels.}
For the 4M constructed referring examples, whose boxes are predicted by Qwen3.8-27B, the cardinality-consistency filter removes 1.86\% (74,220) of the candidates.
Qwen3.8-27B reaches 78.95 mF1 on RefCOCOg (Tab.~\ref{tab:main-results}).

\textbf{Dense labels.}
Tab.~\ref{tab:dense_merge} evaluates SAM3, RexOmni, and their merged pseudo-labels on Dense200, which provides human dense annotations, for different thresholds of the merging rule in Appendix Sec.~\ref{subsection:Detail of data construction}: the IoU threshold $\tau_{\mathrm{IoU}}$ and the coverage thresholds $\tau_{\mathrm{small}}$ and $\tau_{\mathrm{large}}$ for the smaller and larger box.
RexOmni's 21,190 raw boxes reduce to 6,587 after discarding outputs with more than 100 boxes for a query, so that 16,954 boxes enter merging.
Across the grid, the merged labels reach 61.19--62.35 mF1, 5.9--7.6 points above either model alone, and stricter duplicate criteria trade precision for recall smoothly.
We use $(\tau_{\mathrm{IoU}}, \tau_{\mathrm{small}}, \tau_{\mathrm{large}}) = (0.5, 0.9, 0.6)$, which ties with $(0.5, 0.8, 0.6)$; in a tie, the stricter coverage requirement lowers the risk of merging distinct instances.
On the full 4.01M dense subset, 36.48\% of the merged boxes are predicted by both models (matched IoU $>0.5$), 43.17\% only by SAM3, and 20.35\% only by RexOmni, and matched pairs have a median IoU of 0.744.
The two models therefore agree closely on the instances they both detect while contributing largely complementary instances, which explains the recall gain from merging.

\input{tabs/dense_merge_quality}

\subsubsection{Evaluation Protocol and Attribution of Gains}
\label{subsubsection:protocol}

\textbf{Protocol.}
Open-source VLMs are evaluated under the four input settings of Tab.~\ref{tab:main-results}; the High setting upsamples images whose shorter side is below 1,024 pixels without downsampling larger images.
{For the final LAM++ checkpoint, AR uses greedy decoding with a repetition penalty of 1.1. GeoSpec prefills the first query tag and samples MTP drafts with temperature 0.7, top-$p=0.9$, and the same repetition penalty. The AR verifier decodes greedily without a repetition penalty ($K=2$, $\epsilon=7$).}
Each VLM uses its officially recommended grounding prompt, and boxes are parsed from its text output; closed-source models use their default settings.
SAM3 follows its official inference: each image is resized to $1008\times1008$, and one text prompt, either the category name or the raw referring expression, is given per forward pass.
On each benchmark, we sweep the confidence threshold of SAM3 and report the threshold that maximizes its mF1, which is the setting most favorable to SAM3.
Since SAM3 is designed for short noun phrases, its results on long-query referring, reasoning, and GUI benchmarks are reported for reference only.

\textbf{Sensitivity to the input setting.}
The input setting strongly affects all generative localizers: for example, Qwen3.8-27B varies by 13.6 mF1 on average across the four settings and by up to 36.3 mF1 on RefCOCOg.
When every model uses its best setting on each benchmark, LAM++ GeoSpec still outperforms {both LAM AR and RexOmni on 10 of 11 benchmarks (all except HumanRef)}, and Qwen3.8-27B on {8 of 11 (all except RefCOCOg, RefBench-PRO, and ReasonSeg)}.

\textbf{Attribution of gains.}
Tab.~\ref{tab:attribution} separates the effect of the inference setting from that of training.
Changing only the inference setting improves the original LAM by 5.06 mF1 on average, whereas LAM++ improves over the default setting of LAM by {11.39} mF1 with AR decoding and by {11.18} mF1 with GeoSpec.
Even when LAM uses its best setting on every benchmark, LAM++ GeoSpec {achieves higher mF1 on 10 of 11 benchmarks at its default setting, averaging 6.1 points above LAM AR}.
Conversely, under the default setting of LAM (multi-query inputs at original resolution), on which LAM++ was not trained, LAM++ still outperforms LAM on 8 of 11 benchmarks.

\input{tabs/gain_attribution}

\subsubsection{Detailed RL Ablations}
\label{subsubsection:rl_details}

All variants in Tab.~\ref{tab:rl_credit} start from the same high-resolution single-query SFT checkpoint and run for 500 optimization steps.
The credit-assignment experiments use 26,004 hard examples mined offline with the frozen SFT model.
The separate action-masking experiment and its matched control each use 13,553 examples.
All runs use $G=8$, group-standardized advantages, the sequence-mean loss, and the reward in Eq.~(2).
We evaluate all variants on two fixed sets drawn from LVIS val (Tab.~\ref{tab:lvis_split_statistics}).
For \emph{mini}, we sample 1,000 cases from each of the normal, dense, and small subsets and 75 of the 329 long-tail cases, yielding 3,075 distinct image--query pairs.
For \emph{headroom}, we sample 125 cases from each of the four subsets, for a total of 500 cases.
Some local-credit variants obtain point estimates slightly above the sequence-level control, but the paired-bootstrap confidence intervals generally cover zero, and box-level credit is even 0.19 mF1 below token-level credit on mini.
In a separate controlled run, structured action masking likewise yields no stable gain over its matched sequence-level control.
We attribute this to the non-local dependence of the detection reward on individual tokens: changing one coordinate can alter the IoU matching, the number of predicted boxes, the format validity, and subsequent autoregressive decisions, so local counterfactual credit is not necessarily a low-variance learning signal.
Consistently, the gains of AR-GRPO concentrate on recall in dense and small cases (Tab.~\ref{tab:lvis_full_ablation}): dense mRecall increases from 38.24 to 42.01 and small mRecall from 44.31 to 47.72, whereas normal mRecall increases only from 73.18 to 74.91.
RL thus mainly calibrates set-level decisions, namely how many boxes to output and when to stop, which a sequence-level reward targets directly.
Finally, with the same initialization, data, $G=8$, one epoch, and 8 nodes $\times$ 8 PPUs, AR-GRPO takes 20.79 hours whereas raw-MTP GRPO takes 56.99 hours ($2.74\times$).

\input{tabs/rl_credit_ablation}

\subsubsection{Box-Order Mismatch in GeoSpec}
\label{subsubsection:box_order}

All training boxes are sorted lexicographically by $(x_1, y_1, x_2, y_2)$, so the AR and MTP policies share the same ordering prior; mismatches can still occur for near-ties.
We audit GeoSpec ($K=2$, $\epsilon=7$) on the dense LVIS subset (6,037 image--query cases).
GeoSpec produces 104,269 complete draft boxes, of which 34,400 are rejected: 21,504 first mismatches and 12,896 suffix boxes discarded after a first mismatch.
For each rejected draft box, we search the pure-AR output of the same case for a box at a strictly later position with IoU $\geq 0.9$, using maximum one-to-one matching so that one AR box cannot explain several rejections.
Only 1,902 rejected boxes qualify, i.e., 5.53\% of the rejected and 1.82\% of all draft boxes; even if all such events were recovered, box-level throughput would increase by at most 1.86\%.
Ordering mismatch therefore explains only a small fraction of rejections, most of which stem from genuine coordinate disagreement or from suffixes discarded after an earlier mismatch.

\subsubsection{End-to-End Inference Cost}
\label{subsubsection:inference_cost}

The accuracy--efficiency analysis in Sec.~\ref{subsection:efficiency_details} isolates decoding behavior under fixed weights.
We {use a separate profiling run to measure} the full inference cost of each method on identical hardware.
Tab.~\ref{tab:efficiency} reports visual token counts, prefill, decode, and end-to-end latency, peak memory, estimated TFLOPs per image, and box throughput, on a sparse setting (LVIS) and a dense one (Dense200).

Against the identical LAM++ checkpoint, GeoSpec reduces decode latency by $1.99\times$ on LVIS and $2.38\times$ on Dense200, and end-to-end latency by $1.16\times$ and $2.17\times$ respectively, consistent with the box-throughput gain in Fig.~\ref{fig:tradeoff}(a).
On Dense200, median decoding latency accounts for $96.2\%$ of median end-to-end latency for LAM AR, $93.7\%$ for LAM++ AR, and $85.6\%$ for LAM++ GeoSpec.
LAM++ GeoSpec completes an image in $3350$\,ms versus $5803$\,ms for LAM AR, i.e.\ it is $1.73\times$ faster with $2.04\times$ the end-to-end box throughput.
Peak memory stays within a narrow $7.7$--$9.2$\,GiB band for all methods, and the median footprint of LAM++ GeoSpec matches that of the original LAM despite its much longer visual prefix.

High-resolution input adds a fixed per-image prefill, so its relative weight depends on how much decoding it supports.
On LVIS, a single query yields few boxes. Median decoding latency accounts for $24.5\%$ of median end-to-end latency for LAM++ AR and $14.3\%$ for LAM++ GeoSpec, so the one-time visual cost dominates and LAM++ costs more per image than LAM.
Two mechanisms amortize this cost.
First, scene density: more boxes per image share the same prefill, which is why the Dense200 comparison above reverses.
Second, query count: because image tokens precede query tokens, the visual prefix KV is computed once per image and reused across queries.
Tab.~\ref{tab:multiquery} quantifies this on the 250 most-queried LVIS images, where all 2{,}750 additional queries satisfied the expected cache-length identity, confirming genuine reuse.
An additional query costs $150.96$\,ms and $0.136$ TFLOPs, compared with $625.70$\,ms and $25.20$ TFLOPs for a standalone pass, i.e.\ $4.1\times$ cheaper in latency and $185\times$ in compute.
With a one-time per-image cost of $331$\,ms, the amortized cost is $184$\,ms per query at ten queries per image and $167$\,ms at twenty-one, so beyond roughly seven queries per image LAM++ falls below the $202.71$\,ms that LAM AR needs for a single query.

Two accounting notes.
On Dense200, GeoSpec uses $8.9\%$ more estimated FLOPs than LAM++ AR while being $2.17\times$ faster end-to-end: speculative decoding trades additional parallel computation for fewer sequential steps.
Separately, our native AR implementation materializes LM-head logits over the entire prompt whereas GeoSpec does so only at the last prompt position, so part of the prefill and peak-memory difference between those two rows reflects implementation rather than algorithm; the decode column isolates the algorithmic effect.

\input{tabs/efficiency}
\input{tabs/multiquery_cost}

\end{document}

%% file: tabs/mainpaper-bench-results.tex
\begin{table*}[tbp]
\centering
\captionsetup{skip=5pt}
\caption{
We compare closed-source and open-source models across diverse localization tasks and visual domains.
For each benchmark, we indicate whether it contains multi-query cases and high-resolution images (image shorter side exceeding 1,024 pixels), which determines whether the effects of varying query settings and input resolutions can be evaluated.
All results are reported using a box-based mF1 metric, including ScreenSpot-Pro~\citep{Screenspot-pro}, whose official metric instead measures whether a predicted point falls inside the ground-truth box.
Open-source {VLMs} are evaluated under four settings, combining single- and multi-query inputs (\textbf{S} vs. \textbf{M}) with original and high resolutions (\textbf{Orig.} vs. \textbf{High}).
{Each ScreenSpot-Pro image is already high-resolution and has only one query. For a given model and decoder, all four settings are therefore equivalent to S~/~High and yield identical scores. The same holds for equivalent settings on other benchmarks.}
For each open-source model, the best-performing setting is highlighted in bold, while the best result {within each model group} on each benchmark is highlighted in the corresponding color.
}
\label{tab:main-results}

\scriptsize
\setlength{\tabcolsep}{2.8pt}
\renewcommand{\arraystretch}{1.0}

\begin{adjustbox}{max width=\textwidth}
\begin{tabular}{@{}llccccccccccc@{}}
\toprule

\textbf{Model}
& \textbf{Setting}
& \textbf{LVIS}
& \textbf{SACo-Gold}
& \textbf{COCO}
& \textbf{Dense200}
& \textbf{VisDrone}
& \textbf{Talk2Car}
& \textbf{HumanRef}
& \textbf{RefCOCOg}
& \textbf{RefBench}
& \textbf{ReasonSeg}
& \textbf{ScreenSpot}
\\

\midrule

\textbf{Multi Query}
& --
& \cmark & \cmark & \cmark & \xmark & \cmark
& \xmark & \cmark & \cmark & \cmark & \xmark & \xmark
\\

\textbf{High Resolution}
& --
& \xmark & \cmark & \xmark & \xmark & \cmark
& \xmark & \cmark & \xmark & \cmark & \cmark & \cmark
\\

\midrule

\rowcolor{MTPBest}
\multicolumn{13}{c}{\textbf{Closed-source Models}} \\

\midrule

Gemini-3.7-Flash
& S / Orig.
& --
& --
& \mtpbest{59.34}
& 27.01
& 15.17
& \mtpbest{36.94}
& \mtpbest{81.15}
& \mtpbest{79.05}
& \mtpbest{64.59}
& \mtpbest{57.61}
& 26.46
\\

GPT-5.6-Luna
& S / Orig.
& --
& --
& 41.83
& 23.66
& 12.69
& 25.87
& 66.19
& 61.74
& 52.68
& 39.22
& 29.43
\\

GPT-5.6-Sol
& S / Orig.
& \mtpbest{44.34}
& --
& 49.86
& \mtpbest{40.11}
& \mtpbest{19.83}
& 31.52
& 76.63
& 71.85
& 60.13
& 46.54
& \mtpbest{36.22}
\\

\midrule

\rowcolor{ARBest}
\multicolumn{13}{c}{\textbf{Open-source Models}} \\

\midrule

\multirow[c]{4}{*}[-2.4ex]{Qwen3.8-27B}
& M / Orig.
& 39.58 & 38.76 & 47.92 & 52.00 & 12.38
& 26.73 & 68.56 & 42.63 & 50.06 & 55.67 & \textbf{24.45}
\\
\cmidrule(lr){2-13}
& S / Orig.
& 49.49 & 58.77 & 56.49 & 52.00 & 28.50
& 26.73 & 75.30 & 76.20 & \arbest{61.36} & 55.67 & \textbf{24.45}
\\
\cmidrule(lr){2-13}
& M / High
& 46.56 & 40.53 & 44.40 & \textbf{58.01} & 12.24
& \textbf{27.24} & 68.75 & 53.48 & 50.05 & \arbest{57.53} & \textbf{24.45}
\\
\cmidrule(lr){2-13}
& S / High
& \textbf{62.99} & \textbf{62.87} & \textbf{65.56} & \textbf{58.01} & \textbf{30.35}
& \textbf{27.24} & \textbf{75.63} & \arbest{78.95} & \arbest{61.36} & \arbest{57.53} & \textbf{24.45}
\\

\midrule

\multirow[c]{4}{*}[-2.4ex]{RexOmni}
& M / Orig.
& 50.33 & 52.16 & 58.41 & 54.75 & 24.70
& 17.13 & 79.45 & \textbf{75.48} & 49.85 & \textbf{36.99} & \textbf{12.01}
\\
\cmidrule(lr){2-13}
& S / Orig.
& 50.17 & 47.09 & 58.29 & 54.75 & 24.97
& 17.13 & 79.75 & 74.70 & \textbf{51.46} & \textbf{36.99} & \textbf{12.01}
\\
\cmidrule(lr){2-13}
& M / High
& \textbf{57.26} & \textbf{52.96} & \textbf{62.38} & \textbf{58.05} & 25.79
& \textbf{17.62} & 79.68 & 73.12 & 49.82 & 36.64 & \textbf{12.01}
\\
\cmidrule(lr){2-13}
& S / High
& 57.13 & 47.35 & 62.03 & \textbf{58.05} & \textbf{25.85}
& \textbf{17.62} & \arbest{80.00} & 72.01 & 51.44 & 36.64 & \textbf{12.01}
\\

\midrule

SAM3
& S / Orig.
& 59.61 & 55.50 & 63.67 & 55.34 & \arbest{35.66}
& 4.71 & 22.97 & 34.56 & 22.95 & 6.06 & 0.38
\\

\midrule

\multirow[c]{4}{*}[-2.4ex]{LAM AR}
& M / Orig.
& 50.03 & 50.10 & 59.39 & 61.34 & 30.55
& 23.11 & 69.47 & 64.82 & 39.27 & \textbf{39.15} & \textbf{22.37}
\\
\cmidrule(lr){2-13}
& S / Orig.
& 43.47 & 47.67 & 53.92 & 61.34 & 30.28
& 23.11 & 78.98 & 74.39 & \textbf{51.44} & \textbf{39.15} & \textbf{22.37}
\\
\cmidrule(lr){2-13}
& M / High
& \textbf{57.59} & \textbf{51.96} & \textbf{63.31} & \textbf{69.62} & \textbf{32.04}
& \textbf{23.49} & 69.73 & 65.73 & 39.27 & 39.08 & \textbf{22.37}
\\
\cmidrule(lr){2-13}
& S / High
& 46.75 & 49.08 & 55.04 & \textbf{69.62} & 30.52
& \textbf{23.49} & \textbf{79.21} & \textbf{75.04} & \textbf{51.44} & 39.08 & \textbf{22.37}
\\

\midrule

\multirow[c]{4}{*}[-2.4ex]{LAM Hybrid}
& M / Orig.
& 47.19 & 47.76 & 57.51 & 61.70 & 27.22
& 22.56 & 68.24 & 48.77 & 36.19 & 39.25 & \textbf{22.28}
\\
\cmidrule(lr){2-13}
& S / Orig.
& 42.67 & 48.33 & 53.14 & 61.70 & 28.26
& 22.56 & 78.75 & 74.71 & \textbf{50.88} & 39.25 & \textbf{22.28}
\\
\cmidrule(lr){2-13}
& M / High
& \textbf{54.40} & 49.04 & \textbf{61.40} & \textbf{68.58} & 28.53
& \textbf{23.01} & 68.41 & 50.12 & 36.18 & \textbf{40.42} & \textbf{22.28}
\\
\cmidrule(lr){2-13}
& S / High
& 46.19 & \textbf{49.27} & 54.65 & \textbf{68.58} & \textbf{29.75}
& \textbf{23.01} & \textbf{78.91} & \textbf{76.03} & 50.87 & \textbf{40.42} & \textbf{22.28}
\\

\midrule

\multirow[c]{4}{*}[-2.4ex]{LAM++ AR}
& M / Orig.
& 54.65 & 58.23 & 60.48 & 68.41 & 29.41
& \textbf{35.69} & 69.14 & 57.95 & 43.67 & 54.28 & \textbf{24.72}
\\
\cmidrule(lr){2-13}
& S / Orig.
& 56.27 & 63.75 & 61.88 & 68.41 & 32.19
& \textbf{35.69} & 78.73 & 74.19 & \textbf{56.83} & 54.28 & \textbf{24.72}
\\
\cmidrule(lr){2-13}
& M / High
& 64.49 & 60.12 & 66.21 & \arbest{74.34} & 31.28
& 34.87 & 69.24 & 58.54 & 43.67 & \textbf{55.76} & \textbf{24.72}
\\
\cmidrule(lr){2-13}
& S / High
& \arbest{65.88} & \arbest{65.76} & \arbest{67.56} & \arbest{74.34} & \textbf{33.66}
& 34.87 & \textbf{78.76} & \textbf{76.74} & \textbf{56.83} & \textbf{55.76} & \textbf{24.72}
\\

\midrule

\multirow[c]{4}{*}[-2.5ex]{%
    \shortstack[c]{\textbf{LAM++}\\\textbf{GeoSpec}}%
}
& M / Orig.
& 53.80 & 55.93 & 59.90 & 67.00 & 29.22
& \arbest{35.73} & 69.33 & 58.59 & 44.00 & 53.55 & \arbest{25.16}
\\
\cmidrule(lr){2-13}
& S / Orig.
& 55.95 & 63.18 & 61.67 & 67.00 & 31.94
& \arbest{35.73} & \textbf{78.86} & 73.98 & \textbf{56.78} & 53.55 & \arbest{25.16}
\\
\cmidrule(lr){2-13}
& M / High
& 63.94 & 58.19 & 65.91 & \textbf{72.68} & 30.99
& 34.84 & 69.38 & 59.96 & 44.00 & \textbf{56.12} & \arbest{25.16}
\\
\cmidrule(lr){2-13}
& S / High
& \textbf{65.51} & \textbf{65.36} & \textbf{67.31} & \textbf{72.68} & \textbf{33.41}
& 34.84 & \textbf{78.86} & \textbf{76.56} & \textbf{56.78} & \textbf{56.12} & \arbest{25.16}
\\

\bottomrule
\end{tabular}
\end{adjustbox}

\end{table*}

%% file: tabs/detection_saco_gold.tex
\begin{table*}[htbp]
\centering
\caption{
\textbf{Detailed results on SACo-Gold.}
We report positive-query F1 and recall (\%) at five representative IoU thresholds.
The overall columns report mF1 and mRecall averaged over ten IoU thresholds from 0.50 to 0.95, with a step size of 0.05.
All results are evaluated on 26,185 positive queries using per-query Hungarian matching.
{VLMs} are evaluated under four settings, combining single- and multi-query inputs (\textbf{S} vs. \textbf{M}) with original and high resolutions (\textbf{Orig.} vs. \textbf{High}).
The High setting upsamples images whose shorter side is below 1,024 pixels without downsampling larger images.
For each model, the best result in each metric column is highlighted in bold, while the best result across all models is highlighted in background color.
}
\label{tab:saco_detailed}

\scriptsize
\setlength{\tabcolsep}{3.5pt}
\renewcommand{\arraystretch}{0.95}

\begin{adjustbox}{max width=\textwidth}
\begin{tabular}{@{}ll cc cc cc cc cc cc@{}}
\toprule

\multirow{2}{*}{\textbf{Model}}
& \multirow{2}{*}{\textbf{Setting}}
& \multicolumn{2}{c}{\textbf{IoU 0.50}}
& \multicolumn{2}{c}{\textbf{IoU 0.60}}
& \multicolumn{2}{c}{\textbf{IoU 0.70}}
& \multicolumn{2}{c}{\textbf{IoU 0.80}}
& \multicolumn{2}{c}{\textbf{IoU 0.90}}
& \multicolumn{2}{c}{\textbf{Overall}}
\\

\cmidrule(lr){3-4}
\cmidrule(lr){5-6}
\cmidrule(lr){7-8}
\cmidrule(lr){9-10}
\cmidrule(lr){11-12}
\cmidrule(lr){13-14}

&
& F1 & R
& F1 & R
& F1 & R
& F1 & R
& F1 & R
& mF1 & mR
\\

\midrule

SAM3
& S / Orig.
& 62.74 & 64.88
& 61.28 & 63.37
& 59.16 & 61.21
& 55.44 & 57.42
& 47.12 & 48.82
& 55.50 & 57.44
\\

\midrule

\multirow[c]{4}{*}[-2.4ex]{RexOmni}
& M / Orig.
& 65.05 & 59.76
& 61.49 & 56.59
& 57.12 & 52.73
& 50.67 & 47.02
& 38.77 & 36.45
& 52.16 & 48.29
\\
\cmidrule(lr){2-14}
& S / Orig.
& 59.32 & 56.29
& 55.87 & 53.04
& 51.56 & 49.04
& 45.61 & 43.51
& 34.41 & 33.09
& 47.09 & 44.87
\\
\cmidrule(lr){2-14}
& M / High
& \textbf{65.59} & \textbf{60.51}
& \textbf{62.13} & \textbf{57.39}
& \textbf{57.90} & \textbf{53.60}
& \textbf{51.75} & \textbf{48.10}
& \textbf{39.55} & \textbf{37.23}
& \textbf{52.96} & \textbf{49.18}
\\
\cmidrule(lr){2-14}
& S / High
& 59.12 & 56.18
& 55.81 & 53.03
& 51.71 & 49.19
& 46.01 & 43.87
& 34.98 & 33.59
& 47.35 & 45.12
\\

\midrule

\multirow[c]{4}{*}[-2.4ex]{Qwen-3.8-27B}
& M / Orig.
& 46.88 & 42.39
& 44.74 & 40.55
& 41.78 & 37.98
& 37.60 & 34.39
& 30.35 & 28.03
& 38.76 & 35.35
\\
\cmidrule(lr){2-14}
& S / Orig.
& 72.21 & 70.41
& 68.57 & 66.91
& 63.63 & 62.17
& 56.72 & 55.55
& 44.86 & 44.06
& 58.77 & 57.46
\\
\cmidrule(lr){2-14}
& M / High
& 47.35 & 42.73
& 45.53 & 41.16
& 43.18 & 39.13
& 39.83 & 36.23
& 33.57 & 30.79
& 40.53 & 36.83
\\
\cmidrule(lr){2-14}
& S / High
& \textbf{74.68} & \textbf{72.77}
& \textbf{71.48} & \textbf{69.70}
& \textbf{67.38} & \textbf{65.76}
& \textbf{61.51} & \textbf{60.14}
& \textbf{50.65} & \textbf{49.62}
& \textbf{62.87} & \textbf{61.41}
\\

\midrule

\multirow[c]{4}{*}[-2.4ex]{LAM AR}
& M / Orig.
& 60.76 & 56.10
& 57.25 & 53.05
& 53.46 & 49.70
& 48.38 & 45.16
& 40.03 & 37.60
& 50.10 & 46.63
\\
\cmidrule(lr){2-14}
& S / Orig.
& 58.65 & 54.41
& 54.93 & 51.13
& 50.90 & 47.53
& 45.71 & 42.84
& 37.46 & 35.35
& 47.67 & 44.57
\\
\cmidrule(lr){2-14}
& M / High
& \textbf{62.24} & \textbf{57.47}
& \textbf{58.99} & \textbf{54.63}
& \textbf{55.53} & \textbf{51.58}
& \textbf{50.65} & \textbf{47.19}
& \textbf{42.00} & \textbf{39.37}
& \textbf{51.96} & \textbf{48.32}
\\
\cmidrule(lr){2-14}
& S / High
& 60.36 & 55.74
& 56.76 & 52.57
& 52.83 & 49.06
& 47.51 & 44.28
& 38.05 & 35.74
& 49.08 & 45.64
\\

\midrule

\multirow[c]{4}{*}[-2.4ex]{LAM Hybrid}
& M / Orig.
& 58.38 & 54.32
& 54.99 & 51.34
& 51.12 & 47.90
& 46.14 & 43.43
& 37.47 & 35.52
& 47.76 & 44.81
\\
\cmidrule(lr){2-14}
& S / Orig.
& 59.60 & 55.60
& 55.98 & 52.40
& 51.75 & 48.58
& 46.43 & 43.77
& 37.63 & 35.74
& 48.33 & 45.44
\\
\cmidrule(lr){2-14}
& M / High
& 59.29 & 55.35
& 56.07 & 52.49
& 52.49 & 49.25
& \textbf{47.75} & \textbf{44.98}
& \textbf{38.96} & \textbf{36.93}
& 49.04 & 46.09
\\
\cmidrule(lr){2-14}
& S / High
& \textbf{60.13} & \textbf{56.05}
& \textbf{56.66} & \textbf{52.96}
& \textbf{52.87} & \textbf{49.56}
& 47.62 & 44.82
& 38.83 & 36.82
& \textbf{49.27} & \textbf{46.26}
\\

\midrule

\multirow[c]{4}{*}[-2.4ex]{LAM++ AR}
& M / Orig.
& 68.52 & 65.41
& 65.50 & 62.60
& 61.76 & 59.16
& 56.78 & 54.51
& 47.91 & 46.23
& 58.23 & 55.84
\\
\cmidrule(lr){2-14}
& S / Orig.
& 75.02 & 75.21
& 71.74 & 71.93
& 67.67 & 67.92
& 62.05 & 62.33
& 52.35 & 52.66
& 63.75 & 64.00
\\
\cmidrule(lr){2-14}
& M / High
& 70.09 & 66.88
& 67.17 & 64.18
& 63.76 & 61.03
& 58.97 & 56.56
& 50.09 & 48.24
& 60.12 & 57.61
\\
\cmidrule(lr){2-14}
& S / High
& \arbest{76.58} & \arbest{76.63}
& \arbest{73.52} & \arbest{73.60}
& \arbest{69.72} & \arbest{69.83}
& \arbest{64.40} & \arbest{64.57}
& \arbest{54.63} & \arbest{54.81}
& \arbest{65.76} & \arbest{65.89}
\\

\midrule

\multirow[c]{4}{*}[-2.5ex]{%
    \shortstack[c]{\textbf{LAM++}\\\textbf{GeoSpec}}%
}
& M / Orig.
& 65.89 & 63.28
& 62.95 & 60.54
& 59.31 & 57.16
& 54.48 & 52.64
& 46.03 & 44.70
& 55.93 & 53.97
\\
\cmidrule(lr){2-14}
& S / Orig.
& 74.32 & 74.71
& 71.03 & 71.40
& 67.04 & 67.42
& 61.51 & 61.93
& 51.94 & 52.36
& 63.18 & 63.57
\\
\cmidrule(lr){2-14}
& M / High
& 67.98 & 65.29
& 65.11 & 62.62
& 61.74 & 59.48
& 57.00 & 55.05
& 48.34 & 46.88
& 58.19 & 56.12
\\
\cmidrule(lr){2-14}
& S / High
& \textbf{76.16} & \textbf{76.46}
& \textbf{73.04} & \textbf{73.35}
& \textbf{69.30} & \textbf{69.63}
& \textbf{64.01} & \textbf{64.38}
& \textbf{54.34} & \textbf{54.69}
& \textbf{65.36} & \textbf{65.69}
\\

\bottomrule
\end{tabular}
\end{adjustbox}

\end{table*}

%% file: tabs/detection_coco.tex
\begin{table*}[htbp]
\centering
\caption{
\textbf{Detailed results on COCO.}
We report F1 and recall (\%) at five representative IoU thresholds.
The overall columns report mF1 and mRecall averaged over ten IoU thresholds from 0.50 to 0.95, with a step size of 0.05.
Closed-source models are evaluated using their default settings, while open-source {VLMs} are evaluated under four settings, combining single- and multi-query inputs (\textbf{S} vs. \textbf{M}) with original and high resolutions (\textbf{Orig.} vs. \textbf{High}).
The High setting upsamples images whose shorter side is below 1,024 pixels without downsampling larger images.
For each open-source model, the best result in each metric column is highlighted in bold, while the best result across all models is highlighted with the corresponding background color.
}
\label{tab:coco_detailed}

\scriptsize
\setlength{\tabcolsep}{3.5pt}
\renewcommand{\arraystretch}{0.95}

\begin{adjustbox}{max width=\textwidth}
\begin{tabular}{@{}ll cc cc cc cc cc cc@{}}
\toprule

\multirow{2}{*}{\textbf{Model}}
& \multirow{2}{*}{\textbf{Setting}}
& \multicolumn{2}{c}{\textbf{IoU 0.50}}
& \multicolumn{2}{c}{\textbf{IoU 0.60}}
& \multicolumn{2}{c}{\textbf{IoU 0.70}}
& \multicolumn{2}{c}{\textbf{IoU 0.80}}
& \multicolumn{2}{c}{\textbf{IoU 0.90}}
& \multicolumn{2}{c}{\textbf{Overall}}
\\

\cmidrule(lr){3-4}
\cmidrule(lr){5-6}
\cmidrule(lr){7-8}
\cmidrule(lr){9-10}
\cmidrule(lr){11-12}
\cmidrule(lr){13-14}

&
& F1 & R
& F1 & R
& F1 & R
& F1 & R
& F1 & R
& mF1 & mR
\\

\midrule

\rowcolor{MTPBest}
\multicolumn{14}{c}{\textbf{Closed-source Models}} \\
\midrule

Gemini-3.7-Flash
& Default
& 74.10 & 72.77
& 71.23 & 70.02
& 66.96 & 65.93
& 59.42 & 58.63
& 41.65 & 41.32
& 59.34 & 58.47
\\

GPT-5.6-Luna
& Default
& 62.07 & 61.52
& 55.28 & 54.82
& 47.06 & 46.67
& 37.19 & 36.93
& 22.43 & 22.31
& 41.83 & 41.50
\\

GPT-5.6-Sol
& Default
& 68.93 & 69.69
& 63.30 & 63.84
& 56.27 & 56.64
& 46.38 & 46.62
& 30.22 & 30.37
& 49.86 & 50.23
\\

\midrule

\rowcolor{ARBest}
\multicolumn{14}{c}{\textbf{Open-source Models}} \\
\midrule

SAM3
& Default
& 77.08 & 79.72
& 75.05 & 77.62
& 71.62 & 74.08
& 64.84 & {67.09}
& 46.57 & 48.14
& 63.67 & 65.84
\\

\midrule

\multirow[c]{4}{*}[-2.4ex]{RexOmni}
& M / Orig.
& 77.08 & 75.37
& 72.32 & 70.89
& 65.97 & 64.85
& 56.09 & 55.30
& 37.96 & 37.54
& 58.41 & 57.40
\\
\cmidrule(lr){2-14}
& S / Orig.
& 76.66 & 75.03
& 72.13 & 70.75
& 65.97 & 64.87
& 55.96 & 55.19
& 38.09 & 37.71
& 58.29 & 57.31
\\
\cmidrule(lr){2-14}
& M / High
& \textbf{79.60} & \textbf{78.73}
& \textbf{75.88} & \textbf{75.07}
& \textbf{70.18} & \textbf{69.51}
& \textbf{60.98} & \textbf{60.42}
& \textbf{42.58} & \textbf{42.19}
& \textbf{62.38} & \textbf{61.76}
\\
\cmidrule(lr){2-14}
& S / High
& 79.18 & 78.60
& 75.37 & 74.83
& 69.72 & 69.28
& 60.76 & 60.40
& 42.34 & 42.07
& 62.03 & 61.61
\\

\midrule

\multirow[c]{4}{*}[-2.4ex]{Qwen-3.8-27B}
& M / Orig.
& 63.64 & 62.93
& 59.67 & 59.07
& 54.02 & 53.49
& 45.68 & 45.28
& 30.89 & 30.67
& 47.92 & 47.46
\\
\cmidrule(lr){2-14}
& S / Orig.
& 75.56 & 75.10
& 70.48 & 70.12
& 63.70 & 63.44
& 53.55 & 53.36
& 35.87 & 35.74
& 56.49 & 56.23
\\
\cmidrule(lr){2-14}
& M / High
& 55.55 & 55.44
& 53.08 & 53.00
& 49.63 & 49.59
& 43.81 & 43.76
& 31.54 & 31.47
& 44.40 & 44.33
\\
\cmidrule(lr){2-14}
& S / High
& \textbf{81.82} & \textbf{82.05}
& \textbf{78.21} & \textbf{78.45}
& \textbf{73.17} & \textbf{73.39}
& \textbf{64.72} & \textbf{64.89}
& \textbf{47.22} & \textbf{47.26}
& \textbf{65.56} & \textbf{65.73}
\\

\midrule

\multirow[c]{4}{*}[-2.4ex]{LAM AR}
& M / Orig.
& 75.64 & 73.95
& 71.72 & 70.23
& 66.43 & 65.17
& 57.87 & 56.84
& 41.57 & 40.94
& 59.39 & 58.25
\\
\cmidrule(lr){2-14}
& S / Orig.
& 67.34 & 62.79
& 64.22 & 59.98
& 60.03 & 56.13
& 53.11 & 49.67
& 39.00 & 36.62
& 53.92 & 50.42
\\
\cmidrule(lr){2-14}
& M / High
& \textbf{78.21} & \textbf{76.81}
& \textbf{74.95} & \textbf{73.70}
& \textbf{70.58} & \textbf{69.50}
& \textbf{63.18} & \textbf{62.23}
& \textbf{46.15} & \textbf{45.45}
& \textbf{63.31} & \textbf{62.30}
\\
\cmidrule(lr){2-14}
& S / High
& 66.92 & 62.83
& 64.42 & 60.53
& 61.10 & 57.47
& 55.22 & 51.92
& 41.32 & 38.86
& 55.04 & 51.75
\\

\midrule

\multirow[c]{4}{*}[-2.4ex]{LAM Hybrid}
& M / Orig.
& 74.62 & 73.11
& 70.27 & 69.00
& 64.27 & 63.22
& 55.56 & 54.74
& 39.37 & 38.87
& 57.51 & 56.56
\\
\cmidrule(lr){2-14}
& S / Orig.
& 67.57 & 63.23
& 64.10 & 60.08
& 59.46 & 55.79
& 52.05 & 48.84
& 37.32 & 35.14
& 53.14 & 49.85
\\
\cmidrule(lr){2-14}
& M / High
& \textbf{76.99} & \textbf{75.81}
& \textbf{73.68} & \textbf{72.66}
& \textbf{68.87} & \textbf{68.01}
& \textbf{60.92} & \textbf{60.18}
& \textbf{43.38} & \textbf{42.86}
& \textbf{61.40} & \textbf{60.60}
\\
\cmidrule(lr){2-14}
& S / High
& 67.83 & 63.67
& 65.00 & 61.07
& 61.12 & 57.50
& 54.74 & 51.54
& 39.28 & 37.01
& 54.65 & 51.40
\\

\midrule

\multirow[c]{4}{*}[-2.4ex]{LAM++ AR}
& M / Orig.
& 77.21 & 77.37
& 73.20 & 73.41
& 67.76 & 68.02
& 59.16 & 59.39
& 41.99 & 42.17
& 60.48 & 60.69
\\
\cmidrule(lr){2-14}
& S / Orig.
& 78.64 & 78.55
& 74.71 & 74.68
& 69.24 & 69.22
& 60.51 & 60.54
& 43.38 & 43.39
& 61.88 & 61.87
\\
\cmidrule(lr){2-14}
& M / High
& 81.65 & 82.77
& 78.36 & 79.44
& 73.82 & 74.86
& 66.09 & 67.03
& 48.65 & 49.23
& 66.21 & 67.12
\\
\cmidrule(lr){2-14}
& S / High
& \arbest{82.82} & \arbest{83.12}
& \arbest{79.66} & \arbest{79.98}
& \arbest{75.38} & \arbest{75.68}
& \arbest{67.66} & \arbest{67.97}
& \arbest{49.99} & \arbest{50.17}
& \arbest{67.56} & \arbest{67.83}
\\

\midrule

\multirow[c]{4}{*}[-2.5ex]{%
    \shortstack[c]{\textbf{LAM++}\\\textbf{GeoSpec}}%
}
& M / Orig.
& 76.59 & 76.84
& 72.46 & 72.77
& 67.10 & 67.44
& 58.52 & 58.85
& 41.53 & 41.76
& 59.90 & 60.18
\\
\cmidrule(lr){2-14}
& S / Orig.
& 78.43 & 78.36
& 74.48 & 74.46
& 68.91 & 68.89
& 60.22 & 60.26
& 43.24 & 43.29
& 61.67 & 61.67
\\
\cmidrule(lr){2-14}
& M / High
& 81.29 & 82.50
& 78.01 & 79.19
& 73.43 & 74.56
& 65.79 & 66.79
& 48.42 & 49.05
& 65.91 & 66.88
\\
\cmidrule(lr){2-14}
& S / High
& \textbf{82.66} & \textbf{83.00}
& \textbf{79.40} & \textbf{79.75}
& \textbf{75.02} & \textbf{75.37}
& \textbf{67.44} & \textbf{67.79}
& \textbf{49.58} & \textbf{49.77}
& \textbf{67.31} & \textbf{67.61}
\\

\bottomrule
\end{tabular}
\end{adjustbox}

\end{table*}

%% file: tabs/detection_lvis.tex
\begin{table*}[htbp]
\centering
\caption{
\textbf{Detailed results on LVIS.}
We report F1 and recall (\%) at five representative IoU thresholds.
The overall columns report mF1 and mRecall averaged over ten IoU thresholds from 0.50 to 0.95, with a step size of 0.05.
Closed-source models are evaluated using their default settings, while open-source {VLMs} are evaluated under four settings, combining single- and multi-query inputs (\textbf{S} vs. \textbf{M}) with original and high resolutions (\textbf{Orig.} vs. \textbf{High}).
The High setting upsamples images whose shorter side is below 1,024 pixels without downsampling larger images.
For each open-source model with multiple settings, the best result in each metric column is highlighted in bold, while the best result across all models is highlighted with the corresponding background color.
}
\label{tab:lvis_detailed}

\scriptsize
\setlength{\tabcolsep}{3.5pt}
\renewcommand{\arraystretch}{0.95}

\begin{adjustbox}{width=0.999\textwidth}
\begin{tabular}{@{}ll cc cc cc cc cc cc@{}}
\toprule

\multirow{2}{*}{\textbf{Model}}
& \multirow{2}{*}{\textbf{Setting}}
& \multicolumn{2}{c}{\textbf{IoU 0.50}}
& \multicolumn{2}{c}{\textbf{IoU 0.60}}
& \multicolumn{2}{c}{\textbf{IoU 0.70}}
& \multicolumn{2}{c}{\textbf{IoU 0.80}}
& \multicolumn{2}{c}{\textbf{IoU 0.90}}
& \multicolumn{2}{c}{\textbf{Overall}}
\\

\cmidrule(lr){3-4}
\cmidrule(lr){5-6}
\cmidrule(lr){7-8}
\cmidrule(lr){9-10}
\cmidrule(lr){11-12}
\cmidrule(lr){13-14}

&
& F1 & R
& F1 & R
& F1 & R
& F1 & R
& F1 & R
& mF1 & mR
\\

\midrule

\rowcolor{MTPBest}
\multicolumn{14}{c}{\textbf{Closed-source Models}} \\
\midrule

GPT-5.6-Sol
& Default
& 64.93 & 63.23
& 58.33 & 56.88
& 49.98 & 48.81
& 38.89 & 38.07
& 24.11 & 23.70
& 44.34 & 43.30
\\

\midrule

\rowcolor{ARBest}
\multicolumn{14}{c}{\textbf{Open-source Models}} \\
\midrule

SAM3
& Default
& 70.26 & 69.22
& 68.36 & 67.40
& 65.38 & 64.55
& 59.87 & 59.23
& 46.92 & 46.66
& 59.61 & 58.98
\\

\midrule

\multirow[c]{4}{*}[-2.4ex]{RexOmni}
& M / Orig.
& 68.90 & 64.81
& 63.70 & 60.18
& 56.73 & 53.87
& 46.72 & 44.66
& 30.69 & 29.60
& 50.33 & 47.80
\\
\cmidrule(lr){2-14}
& S / Orig.
& 68.52 & 64.47
& 63.38 & 59.90
& 56.53 & 53.70
& 46.71 & 44.67
& 30.77 & 29.72
& 50.17 & 47.68
\\
\cmidrule(lr){2-14}
& M / High
& \textbf{74.16} & 70.54
& 69.82 & 66.58
& \textbf{63.94} & \textbf{61.12}
& \textbf{55.00} & \textbf{52.76}
& \textbf{38.69} & \textbf{37.29}
& \textbf{57.26} & \textbf{54.76}
\\
\cmidrule(lr){2-14}
& S / High
& \textbf{74.16} & \textbf{70.59}
& \textbf{69.83} & \textbf{66.61}
& \textbf{63.94} & \textbf{61.12}
& 54.89 & 52.64
& 38.29 & 36.90
& 57.13 & 54.65
\\

\midrule

\multirow[c]{4}{*}[-2.4ex]{Qwen-3.8-27B}
& M / Orig.
& 54.77 & 51.85
& 50.32 & 47.77
& 44.42 & 42.34
& 36.11 & 34.59
& 24.06 & 23.23
& 39.58 & 37.75
\\
\cmidrule(lr){2-14}
& S / Orig.
& 69.18 & 65.90
& 63.31 & 60.48
& 55.53 & 53.26
& 45.09 & 43.44
& 29.52 & 28.63
& 49.49 & 47.47
\\
\cmidrule(lr){2-14}
& M / High
& 58.48 & 55.74
& 55.52 & 53.02
& 51.34 & 49.11
& 45.12 & 43.28
& 33.48 & 32.29
& 46.56 & 44.58
\\
\cmidrule(lr){2-14}
& S / High
& \textbf{78.74} & \textbf{75.41}
& \textbf{74.71} & \textbf{71.66}
& \textbf{69.26} & \textbf{66.56}
& \textbf{61.05} & \textbf{58.84}
& \textbf{45.91} & \textbf{44.43}
& \textbf{62.99} & \textbf{60.58}
\\

\midrule

\multirow[c]{4}{*}[-2.4ex]{LAM AR}
& M / Orig.
& 64.62 & 60.46
& 60.51 & 56.82
& 55.11 & 51.94
& 47.51 & 44.98
& 34.92 & 33.28
& 50.03 & 47.17
\\
\cmidrule(lr){2-14}
& S / Orig.
& 55.31 & 50.67
& 51.90 & 47.69
& 47.57 & 43.86
& 41.49 & 38.40
& 31.45 & 29.24
& 43.47 & 40.10
\\
\cmidrule(lr){2-14}
& M / High
& \textbf{70.02} & \textbf{65.74}
& \textbf{66.89} & \textbf{62.94}
& \textbf{62.71} & \textbf{59.14}
& \textbf{56.35} & \textbf{53.28}
& \textbf{44.29} & \textbf{42.08}
& \textbf{57.59} & \textbf{54.35}
\\
\cmidrule(lr){2-14}
& S / High
& 56.76 & 52.22
& 54.01 & 49.80
& 50.60 & 46.76
& 45.83 & 42.43
& 36.45 & 33.86
& 46.75 & 43.22
\\

\midrule

\multirow[c]{4}{*}[-2.4ex]{LAM Hybrid}
& M / Orig.
& 62.12 & 58.51
& 57.76 & 54.61
& 52.25 & 49.60
& 44.53 & 42.43
& 31.83 & 30.55
& 47.19 & 44.80
\\
\cmidrule(lr){2-14}
& S / Orig.
& 55.78 & 51.31
& 51.84 & 47.87
& 47.11 & 43.66
& 40.38 & 37.55
& 29.47 & 27.56
& 42.67 & 39.54
\\
\cmidrule(lr){2-14}
& M / High
& \textbf{67.64} & \textbf{63.86}
& \textbf{64.25} & \textbf{60.81}
& \textbf{59.81} & \textbf{56.76}
& \textbf{53.03} & \textbf{50.48}
& \textbf{40.14} & \textbf{38.40}
& \textbf{54.40} & \textbf{51.65}
\\
\cmidrule(lr){2-14}
& S / High
& 57.98 & 53.51
& 54.76 & 50.68
& 50.73 & 47.07
& 44.92 & 41.77
& 33.77 & 31.53
& 46.19 & 42.85
\\

\midrule

\multirow[c]{4}{*}[-2.4ex]{LAM++ AR}
& M / Orig.
& 70.56 & 67.77
& 66.15 & 63.70
& 60.23 & 58.18
& 51.97 & 50.38
& 38.11 & 37.14
& 54.65 & 52.82
\\
\cmidrule(lr){2-14}
& S / Orig.
& 72.42 & 69.37
& 67.88 & 65.20
& 62.01 & 59.76
& 53.57 & 51.81
& 39.46 & 38.38
& 56.27 & 54.25
\\
\cmidrule(lr){2-14}
& M / High
& 78.14 & 75.48
& 74.70 & 72.28
& 70.22 & 68.06
& 63.35 & 61.54
& 49.70 & 48.44
& 64.49 & 62.54
\\
\cmidrule(lr){2-14}
& S / High
& \arbest{79.68} & \arbest{76.36}
& \arbest{76.25} & \arbest{73.21}
& \arbest{71.67} & \arbest{68.94}
& \arbest{64.72} & \arbest{62.41}
& \arbest{50.92} & \arbest{49.30}
& \arbest{65.88} & \arbest{63.42}
\\

\midrule

\multirow[c]{4}{*}[-2.5ex]{%
    \shortstack[c]{\textbf{LAM++}\\\textbf{GeoSpec}}%
}
& M / Orig.
& 69.54 & 66.95
& 65.14 & 62.89
& 59.29 & 57.42
& 51.07 & 49.62
& 37.48 & 36.61
& 53.80 & 52.12
\\
\cmidrule(lr){2-14}
& S / Orig.
& 72.08 & 69.10
& 67.49 & 64.88
& 61.65 & 59.46
& 53.25 & 51.55
& 39.24 & 38.21
& 55.95 & 53.99
\\
\cmidrule(lr){2-14}
& M / High
& 77.64 & 75.14
& 74.14 & 71.87
& 69.64 & 67.62
& 62.72 & 61.04
& 49.21 & 48.06
& 63.94 & 62.13
\\
\cmidrule(lr){2-14}
& S / High
& \textbf{79.43} & \textbf{76.16}
& \textbf{75.93} & \textbf{72.94}
& \textbf{71.35} & \textbf{68.67}
& \textbf{64.37} & \textbf{62.10}
& \textbf{50.47} & \textbf{48.90}
& \textbf{65.51} & \textbf{63.10}
\\

\bottomrule

\end{tabular}
\end{adjustbox}

\end{table*}

%% file: tabs/refcocog_detailed.tex
\begin{table*}[htbp]
\centering
\caption{
\textbf{Detailed results on RefCOCOg.}
We report F1 and recall (\%) at five representative IoU thresholds.
The overall columns report mF1 and mRecall averaged over ten IoU thresholds from 0.50 to 0.95, with a step size of 0.05.
Closed-source models are evaluated using their default settings, while open-source {VLMs} are evaluated under four settings, combining single- and multi-query inputs (\textbf{S} vs. \textbf{M}) with original and high resolutions (\textbf{Orig.} vs. \textbf{High}).
The High setting upsamples images whose shorter side is below 1,024 pixels without downsampling larger images.
For each open-source model with multiple settings, the best result in each metric column is highlighted in bold, while the best {overall scores in each model group are} highlighted with the corresponding background color.
}
\label{tab:refcocog_detailed}

\scriptsize
\setlength{\tabcolsep}{3.5pt}
\renewcommand{\arraystretch}{0.95}

\begin{adjustbox}{width=0.99\textwidth}
\begin{tabular}{@{}ll cc cc cc cc cc cc@{}}
\toprule

\multirow{2}{*}{\textbf{Model}}
& \multirow{2}{*}{\textbf{Setting}}
& \multicolumn{2}{c}{\textbf{IoU 0.50}}
& \multicolumn{2}{c}{\textbf{IoU 0.60}}
& \multicolumn{2}{c}{\textbf{IoU 0.70}}
& \multicolumn{2}{c}{\textbf{IoU 0.80}}
& \multicolumn{2}{c}{\textbf{IoU 0.90}}
& \multicolumn{2}{c}{\textbf{Overall}}
\\

\cmidrule(lr){3-4}
\cmidrule(lr){5-6}
\cmidrule(lr){7-8}
\cmidrule(lr){9-10}
\cmidrule(lr){11-12}
\cmidrule(lr){13-14}

&
& F1 & R
& F1 & R
& F1 & R
& F1 & R
& F1 & R
& mF1 & mR
\\

\midrule

\rowcolor{MTPBest}
\multicolumn{14}{c}{\textbf{Closed-source Models}} \\
\midrule

Gemini-3.7-Flash
& Default
& {90.83} & {92.00}
& {88.91} & {90.01}
& {85.67} & {86.71}
& {81.14} & {82.07}
& 67.31 & 68.09
& \mtpbest{79.05} & \mtpbest{80.00}
\\

GPT-5.6-Luna
& Default
& 83.34 & 84.08
& 78.26 & 78.89
& 70.69 & 71.21
& 58.81 & 59.20
& 38.05 & 38.27
& 61.74 & 62.21
\\

GPT-5.6-Sol
& Default
& 88.48 & 89.08
& 84.98 & 85.49
& 80.14 & 80.57
& 72.15 & 72.48
& 53.30 & 53.51
& 71.85 & 72.24
\\

\midrule

\rowcolor{ARBest}
\multicolumn{14}{c}{\textbf{Open-source Models}} \\
\midrule

SAM3
& Default
& 39.14 & 46.44
& 38.36 & 45.52
& 37.20 & 44.12
& 35.48 & 42.10
& 30.03 & 35.55
& 34.56 & 40.98
\\

\midrule

\multirow[c]{4}{*}[-2.4ex]{RexOmni}
& M / Orig.
& \textbf{88.06} & \textbf{88.09}
& \textbf{85.74} & \textbf{85.77}
& \textbf{82.17} & \textbf{82.20}
& \textbf{76.66} & \textbf{76.68}
& \textbf{62.75} & \textbf{62.78}
& \textbf{75.48} & \textbf{75.50}
\\
\cmidrule(lr){2-14}
& S / Orig.
& 87.18 & 87.34
& 84.73 & 84.88
& 81.32 & 81.47
& 75.92 & 76.06
& 62.32 & 62.43
& 74.70 & 74.83
\\
\cmidrule(lr){2-14}
& M / High
& 84.86 & 85.68
& 82.65 & 83.43
& 78.98 & 79.68
& 73.81 & 74.42
& 61.51 & 61.99
& 73.12 & 73.76
\\
\cmidrule(lr){2-14}
& S / High
& 83.69 & 85.32
& 81.55 & 83.12
& 77.75 & 79.18
& 72.66 & 73.97
& 60.76 & 61.81
& 72.01 & 73.33
\\

\midrule

\multirow[c]{4}{*}[-2.4ex]{Qwen-3.8-27B}
& M / Orig.
& 50.09 & 50.17
& 48.84 & 48.92
& 46.67 & 46.74
& 43.32 & 43.39
& 34.45 & 34.51
& 42.63 & 42.70
\\
\cmidrule(lr){2-14}
& S / Orig.
& 89.57 & 89.65
& 87.05 & 87.13
& 83.47 & 83.54
& 77.44 & 77.50
& 61.75 & 61.79
& 76.20 & 76.27
\\
\cmidrule(lr){2-14}
& M / High
& 60.60 & 60.72
& 59.19 & 59.30
& 57.48 & 57.58
& 54.36 & 54.45
& 46.71 & 46.78
& 53.48 & 53.58
\\
\cmidrule(lr){2-14}
& S / High
& \textbf{89.67} & \textbf{89.74}
& \textbf{87.55} & \textbf{87.61}
& \textbf{84.68} & \textbf{84.73}
& \textbf{80.35} & \textbf{80.39}
& {\textbf{68.59}} & {\textbf{68.62}}
& \arbest{78.95} & \arbest{79.00}
\\

\midrule

\multirow[c]{4}{*}[-2.4ex]{LAM AR}
& M / Orig.
& 74.37 & 75.03
& 72.53 & 73.16
& 69.84 & 70.43
& 65.68 & 66.21
& 55.20 & 55.61
& 64.82 & 65.36
\\
\cmidrule(lr){2-14}
& S / Orig.
& 85.20 & 86.34
& 83.09 & 84.18
& 80.02 & 81.04
& 75.39 & 76.32
& 63.54 & 64.29
& 74.39 & 75.33
\\
\cmidrule(lr){2-14}
& M / High
& 75.09 & 75.91
& 73.14 & 73.93
& 70.64 & 71.37
& 66.36 & 66.98
& 56.48 & 56.97
& 65.73 & 66.39
\\
\cmidrule(lr){2-14}
& S / High
& \textbf{85.43} & \textbf{86.56}
& \textbf{83.56} & \textbf{84.64}
& \textbf{80.45} & \textbf{81.43}
& \textbf{75.70} & \textbf{76.60}
& \textbf{64.91} & \textbf{65.66}
& \textbf{75.04} & \textbf{75.97}
\\

\midrule

\multirow[c]{4}{*}[-2.4ex]{LAM Hybrid}
& M / Orig.
& 56.05 & 56.92
& 54.60 & 55.43
& 52.51 & 53.28
& 49.68 & 50.38
& 41.61 & 42.17
& 48.77 & 49.48
\\
\cmidrule(lr){2-14}
& S / Orig.
& 85.90 & 87.13
& 83.65 & 84.83
& 80.65 & 81.73
& 75.70 & 76.67
& 63.75 & 64.55
& 74.71 & 75.71
\\
\cmidrule(lr){2-14}
& M / High
& 57.39 & 58.34
& 55.96 & 56.87
& 53.93 & 54.77
& 50.86 & 51.59
& 43.22 & 43.81
& 50.12 & 50.89
\\
\cmidrule(lr){2-14}
& S / High
& \textbf{86.88} & \textbf{88.03}
& \textbf{84.82} & \textbf{85.92}
& \textbf{81.61} & \textbf{82.61}
& \textbf{77.13} & \textbf{78.07}
& \textbf{65.53} & \textbf{66.30}
& \textbf{76.03} & \textbf{76.98}
\\

\midrule

\multirow[c]{4}{*}[-2.4ex]{LAM++ AR}
& M / Orig.
& 66.67 & 68.04
& 64.85 & 66.16
& 62.40 & 63.64
& 58.79 & 59.92
& 49.46 & 50.35
& 57.95 & 59.08
\\
\cmidrule(lr){2-14}
& S / Orig.
& 85.26 & 86.65
& 83.00 & 84.35
& 79.70 & 80.99
& 75.06 & 76.26
& 63.37 & 64.34
& 74.19 & 75.37
\\
\cmidrule(lr){2-14}
& M / High
& 66.93 & 67.99
& 65.44 & 66.45
& 62.91 & 63.88
& 59.12 & 60.03
& 50.35 & 51.03
& 58.54 & 59.42
\\
\cmidrule(lr){2-14}
& S / High
& \textbf{87.31} & \textbf{88.20}
& \textbf{85.21} & \textbf{86.08}
& \textbf{82.25} & \textbf{83.09}
& \textbf{77.43} & \textbf{78.23}
& \textbf{66.77} & \textbf{67.44}
& \textbf{76.74} & \textbf{77.52}
\\

\midrule

\multirow[c]{4}{*}[-2.5ex]{%
    \shortstack[c]{\textbf{LAM++}\\\textbf{GeoSpec}}%
}
& M / Orig.
& 67.45 & 68.81
& 65.64 & 66.96
& 63.08 & 64.33
& 59.34 & 60.49
& 49.98 & 50.88
& 58.59 & 59.73
\\
\cmidrule(lr){2-14}
& S / Orig.
& 85.03 & 86.38
& 82.70 & 84.01
& 79.45 & 80.69
& 74.91 & 76.07
& 63.26 & 64.21
& 73.98 & 75.13
\\
\cmidrule(lr){2-14}
& M / High
& 68.32 & 69.33
& 66.94 & 67.91
& 64.45 & 65.39
& 60.55 & 61.43
& 51.75 & 52.45
& 59.96 & 60.82
\\
\cmidrule(lr){2-14}
& S / High
& \textbf{87.18} & \textbf{88.04}
& \textbf{85.05} & \textbf{85.89}
& \textbf{82.10} & \textbf{82.91}
& \textbf{77.17} & \textbf{77.94}
& \textbf{66.75} & \textbf{67.40}
& \textbf{76.56} & \textbf{77.31}
\\

\bottomrule
\end{tabular}
\end{adjustbox}

\end{table*}

%% file: tabs/visdrone_detailed.tex
\begin{table*}[htbp]
\centering
\caption{
\textbf{Detailed results on VisDrone.}
We report F1 and recall (\%) at five representative IoU thresholds.
The overall columns report mF1 and mRecall averaged over ten IoU thresholds from 0.50 to 0.95, with a step size of 0.05.
Closed-source models are evaluated using their default settings, while open-source {VLMs} are evaluated under four settings, combining single- and multi-query inputs (\textbf{S} vs. \textbf{M}) with original and high resolutions (\textbf{Orig.} vs. \textbf{High}).
The High setting upsamples images whose shorter side is below 1,024 pixels without downsampling larger images.
For each open-source model with multiple settings, the best result in each metric column is highlighted in bold, while the best {overall scores in each model group are} highlighted with the corresponding background color.
}
\label{tab:visdrone_detailed}

\scriptsize
\setlength{\tabcolsep}{3.5pt}
\renewcommand{\arraystretch}{0.95}

\begin{adjustbox}{width=0.999\textwidth}
\begin{tabular}{@{}ll cc cc cc cc cc cc@{}}
\toprule

\multirow{2}{*}{\textbf{Model}}
& \multirow{2}{*}{\textbf{Setting}}
& \multicolumn{2}{c}{\textbf{IoU 0.50}}
& \multicolumn{2}{c}{\textbf{IoU 0.60}}
& \multicolumn{2}{c}{\textbf{IoU 0.70}}
& \multicolumn{2}{c}{\textbf{IoU 0.80}}
& \multicolumn{2}{c}{\textbf{IoU 0.90}}
& \multicolumn{2}{c}{\textbf{Overall}}
\\

\cmidrule(lr){3-4}
\cmidrule(lr){5-6}
\cmidrule(lr){7-8}
\cmidrule(lr){9-10}
\cmidrule(lr){11-12}
\cmidrule(lr){13-14}

&
& F1 & R
& F1 & R
& F1 & R
& F1 & R
& F1 & R
& mF1 & mR
\\

\midrule

\rowcolor{MTPBest}
\multicolumn{14}{c}{\textbf{Closed-source Models}} \\
\midrule

Gemini-3.7-Flash
& Default
& 23.06 & 20.04
& 21.42 & 18.73
& 18.53 & 16.35
& 13.59 & 12.11
& 5.27 & 4.79
& 15.17 & 13.36
\\

\midrule

GPT-5.6-Luna
& Default
& 25.35 & 23.91
& 20.12 & 18.96
& 14.28 & 13.57
& 8.09 & 7.65
& 2.24 & 2.12
& 12.69 & 11.99
\\

\midrule

GPT-5.6-Sol
& Default
& 35.44 & 35.24
& 30.15 & 29.85
& 23.38 & 22.98
& 14.80 & 14.53
& 4.47 & 4.41
& \mtpbest{19.83} & \mtpbest{19.60}
\\

\midrule

\rowcolor{ARBest}
\multicolumn{14}{c}{\textbf{Open-source Models}} \\
\midrule

SAM3
& Default
& {53.45} & 54.15
& {49.36} & {50.23}
& {42.89} & {43.99}
& {32.37} & {33.42}
& {14.14} & 14.71
& \arbest{35.66} & \arbest{36.48}
\\

\midrule

\multirow[c]{4}{*}[-2.4ex]{RexOmni}
& M / Orig.
& 41.09 & 37.46
& 36.17 & 33.08
& 29.51 & 27.07
& 20.34 & 18.75
& 7.20 & 6.67
& 24.70 & 22.65
\\
\cmidrule(lr){2-14}
& S / Orig.
& 41.32 & 40.01
& 36.55 & 35.45
& 30.19 & 29.28
& 20.52 & 19.88
& 7.07 & 6.80
& 24.97 & 24.20
\\
\cmidrule(lr){2-14}
& M / High
& \textbf{42.25} & 38.75
& 37.33 & 34.37
& 30.99 & 28.65
& 21.53 & 19.93
& \textbf{7.92} & 7.36
& 25.79 & 23.79
\\
\cmidrule(lr){2-14}
& S / High
& 42.24 & \textbf{41.33}
& \textbf{37.47} & \textbf{36.69}
& \textbf{31.24} & \textbf{30.59}
& \textbf{21.65} & \textbf{21.17}
& 7.68 & \textbf{7.46}
& \textbf{25.85} & \textbf{25.30}
\\

\midrule

\multirow[c]{4}{*}[-2.4ex]{Qwen-3.8-27B}
& M / Orig.
& 18.92 & 18.94
& 17.13 & 17.06
& 14.75 & 14.62
& 11.04 & 10.88
& 5.12 & 4.98
& 12.38 & 12.28
\\
\cmidrule(lr){2-14}
& S / Orig.
& 43.58 & 46.44
& 39.64 & 41.78
& 33.90 & 35.37
& 25.60 & 26.31
& 11.32 & 11.48
& 28.50 & 29.81
\\
\cmidrule(lr){2-14}
& M / High
& 18.55 & 18.55
& 16.79 & 16.69
& 14.41 & 14.20
& 11.11 & 10.88
& 5.22 & 5.05
& 12.24 & 12.10
\\
\cmidrule(lr){2-14}
& S / High
& \textbf{45.74} & \textbf{48.49}
& \textbf{41.68} & \textbf{43.69}
& \textbf{36.02} & \textbf{37.44}
& \textbf{27.72} & \textbf{28.41}
& \textbf{12.64} & \textbf{12.71}
& \textbf{30.35} & \textbf{31.59}
\\

\midrule

\multirow[c]{4}{*}[-2.4ex]{LAM AR}
& M / Orig.
& 46.51 & 42.89
& 42.07 & 38.82
& 36.00 & 33.26
& 27.36 & 25.27
& 12.82 & 11.78
& 30.55 & 28.19
\\
\cmidrule(lr){2-14}
& S / Orig.
& 45.25 & 42.55
& 41.12 & 38.59
& 35.91 & 33.69
& 27.66 & 25.86
& 13.02 & 12.07
& 30.28 & 28.38
\\
\cmidrule(lr){2-14}
& M / High
& \textbf{48.05} & \textbf{44.34}
& \textbf{43.73} & \textbf{40.36}
& \textbf{37.73} & \textbf{34.77}
& \textbf{29.22} & \textbf{26.85}
& \textbf{13.99} & \textbf{12.81}
& \textbf{32.04} & \textbf{29.52}
\\
\cmidrule(lr){2-14}
& S / High
& 45.89 & 42.91
& 41.60 & 38.79
& 36.15 & 33.64
& 27.97 & 25.92
& 12.94 & 11.91
& 30.52 & 28.40
\\

\midrule

\multirow[c]{4}{*}[-2.4ex]{LAM Hybrid}
& M / Orig.
& 41.90 & 39.01
& 37.67 & 35.05
& 32.26 & 30.05
& 24.21 & 22.58
& 11.05 & 10.28
& 27.22 & 25.35
\\
\cmidrule(lr){2-14}
& S / Orig.
& 42.89 & 41.44
& 38.83 & 37.44
& 33.61 & 32.24
& 25.60 & 24.46
& 11.60 & 11.05
& 28.26 & 27.16
\\
\cmidrule(lr){2-14}
& M / High
& 43.56 & 40.59
& 39.30 & 36.60
& 33.78 & 31.45
& 25.63 & 23.84
& 11.83 & 10.96
& 28.53 & 26.57
\\
\cmidrule(lr){2-14}
& S / High
& \textbf{44.56} & \textbf{42.83}
& \textbf{40.55} & \textbf{38.84}
& \textbf{35.27} & \textbf{33.61}
& \textbf{27.21} & \textbf{25.81}
& \textbf{12.79} & \textbf{12.07}
& \textbf{29.75} & \textbf{28.38}
\\

\midrule

\multirow[c]{4}{*}[-2.4ex]{LAM++ AR}
& M / Orig.
& 44.89 & 42.22
& 40.69 & 38.35
& 34.64 & 32.70
& 26.34 & 24.87
& 12.03 & 11.35
& 29.41 & 27.72
\\
\cmidrule(lr){2-14}
& S / Orig.
& 48.38 & 50.37
& 44.33 & 46.34
& 38.38 & 40.33
& 29.19 & 30.86
& 13.15 & 13.95
& 32.19 & 33.78
\\
\cmidrule(lr){2-14}
& M / High
& 47.13 & 44.43
& 42.84 & 40.48
& 36.92 & 34.92
& 28.44 & 26.84
& 13.31 & 12.52
& 31.28 & 29.53
\\
\cmidrule(lr){2-14}
& S / High
& \textbf{50.36} & \textbf{52.69}
& \textbf{46.20} & \textbf{48.57}
& \textbf{40.00} & \textbf{42.33}
& \textbf{30.64} & \textbf{32.62}
& \textbf{14.17} & \textbf{15.18}
& \textbf{33.66} & \textbf{35.56}
\\

\midrule

\multirow[c]{4}{*}[-2.5ex]{%
    \shortstack[c]{\textbf{LAM++}\\\textbf{GeoSpec}}%
}
& M / Orig.
& 44.55 & 42.06
& 40.41 & 38.27
& 34.53 & 32.70
& 26.19 & 24.76
& 12.17 & 11.51
& 29.22 & 27.64
\\
\cmidrule(lr){2-14}
& S / Orig.
& 48.07 & 49.96
& 44.04 & 46.01
& 38.03 & 39.98
& 28.94 & 30.59
& 13.15 & 13.93
& 31.94 & 33.50
\\
\cmidrule(lr){2-14}
& M / High
& 47.02 & 44.40
& 42.68 & 40.43
& 36.52 & 34.58
& 27.94 & 26.39
& 13.13 & 12.32
& 30.99 & 29.30
\\
\cmidrule(lr){2-14}
& S / High
& \textbf{50.11} & \textbf{52.52}
& \textbf{45.91} & \textbf{48.33}
& \textbf{39.70} & \textbf{42.02}
& \textbf{30.40} & \textbf{32.32}
& \textbf{14.09} & \textbf{15.01}
& \textbf{33.41} & \textbf{35.30}
\\

\bottomrule
\end{tabular}
\end{adjustbox}

\end{table*}

%% file: tabs/dense200_detailed.tex
\begin{table*}[htbp]
\centering
\caption{
\textbf{Detailed results on Dense200.}
We report F1 and recall (\%) at five representative IoU thresholds.
The overall columns report mF1 and mRecall averaged over ten IoU thresholds from 0.50 to 0.95, with a step size of 0.05.
Closed-source models are evaluated using their default settings, while open-source {VLMs} are evaluated under two settings, combining single-query inputs with original and high resolutions (\textbf{Orig.} vs. \textbf{High}).
The High setting upsamples images whose shorter side is below 1,024 pixels without downsampling larger images.
As Dense200 contains only single-query cases, multi-query settings are omitted.
For each open-source model, the best result in each metric column is highlighted in bold, while the best {overall scores in each model group are} highlighted with the corresponding background color.
}
\label{tab:dense200_detailed}

\scriptsize
\setlength{\tabcolsep}{3.5pt}
\renewcommand{\arraystretch}{0.95}

\begin{adjustbox}{width=0.99\textwidth}
\begin{tabular}{@{}ll cc cc cc cc cc cc@{}}
\toprule

\multirow{2}{*}{\textbf{Model}}
& \multirow{2}{*}{\textbf{Setting}}
& \multicolumn{2}{c}{\textbf{IoU 0.50}}
& \multicolumn{2}{c}{\textbf{IoU 0.60}}
& \multicolumn{2}{c}{\textbf{IoU 0.70}}
& \multicolumn{2}{c}{\textbf{IoU 0.80}}
& \multicolumn{2}{c}{\textbf{IoU 0.90}}
& \multicolumn{2}{c}{\textbf{Overall}}
\\

\cmidrule(lr){3-4}
\cmidrule(lr){5-6}
\cmidrule(lr){7-8}
\cmidrule(lr){9-10}
\cmidrule(lr){11-12}
\cmidrule(lr){13-14}

&
& F1 & R
& F1 & R
& F1 & R
& F1 & R
& F1 & R
& mF1 & mR
\\

\midrule

\rowcolor{MTPBest}
\multicolumn{14}{c}{\textbf{Closed-source Models}} \\
\midrule

Gemini-3.7-Flash
& Default
& 34.59 & 22.60
& 33.53 & 21.88
& 31.58 & 20.61
& 27.09 & 17.46
& 17.13 & 10.68
& 27.01 & 17.49
\\

GPT-5.6-Luna
& Default
& 44.49 & 42.01
& 35.49 & 33.18
& 26.42 & 24.51
& 17.27 & 15.93
& 6.46 & 5.93
& 23.66 & 22.07
\\

GPT-5.6-Sol
& Default
& 66.81 & 66.15
& 58.33 & 57.59
& 47.48 & 46.76
& 32.78 & 32.22
& 12.72 & 12.50
& \mtpbest{40.11} & \mtpbest{39.55}
\\

\midrule

\rowcolor{ARBest}
\multicolumn{14}{c}{\textbf{Open-source Models}} \\
\midrule

SAM3
& Default
& 67.64 & 64.87
& 66.15 & 63.40
& 63.51 & 60.83
& 58.07 & 55.54
& 39.50 & 37.95
& 55.34 & 53.04
\\

\midrule

\multirow[c]{2}{*}[-0.8ex]{RexOmni}
& S / Orig.
& 74.43 & 72.82
& 71.24 & 69.68
& 65.55 & 64.13
& 53.13 & 51.88
& 28.95 & 28.03
& 54.75 & 53.49
\\
\cmidrule(lr){2-14}
& S / High
& \textbf{74.96} & \textbf{73.36}
& \textbf{72.24} & \textbf{70.71}
& \textbf{67.66} & \textbf{66.24}
& \textbf{58.32} & \textbf{57.11}
& \textbf{35.96} & \textbf{35.10}
& \textbf{58.05} & \textbf{56.80}
\\

\midrule

\multirow[c]{2}{*}[-0.8ex]{Qwen-3.8-27B}
& S / Orig.
& 68.47 & 67.29
& 65.17 & 63.94
& 60.01 & 58.82
& 51.20 & 50.20
& 32.10 & 31.50
& 52.00 & 51.02
\\
\cmidrule(lr){2-14}
& S / High
& \textbf{70.48} & \textbf{69.24}
& \textbf{68.78} & \textbf{67.55}
& \textbf{65.50} & \textbf{64.30}
& \textbf{59.24} & \textbf{58.22}
& \textbf{42.42} & \textbf{41.70}
& \textbf{58.01} & \textbf{56.99}
\\

\midrule

\multirow[c]{2}{*}[-0.8ex]{LAM AR}
& S / Orig.
& 75.71 & 73.12
& 73.38 & 70.95
& 69.23 & 66.95
& 61.69 & 59.65
& 43.40 & 42.00
& 61.34 & 59.31
\\
\cmidrule(lr){2-14}
& S / High
& \textbf{81.95} & \textbf{79.33}
& \textbf{80.33} & \textbf{77.87}
& \textbf{77.16} & \textbf{74.80}
& \textbf{71.82} & \textbf{69.63}
& \textbf{54.56} & \textbf{53.06}
& \textbf{69.62} & \textbf{67.52}
\\

\midrule

\multirow[c]{2}{*}[-0.8ex]{LAM Hybrid}
& S / Orig.
& 76.71 & 73.34
& 73.84 & 70.59
& 69.44 & 66.38
& 61.62 & 58.96
& 44.00 & 42.29
& 61.70 & 59.03
\\
\cmidrule(lr){2-14}
& S / High
& \textbf{80.60} & \textbf{77.91}
& \textbf{78.83} & \textbf{76.25}
& \textbf{75.80} & \textbf{73.34}
& \textbf{70.23} & \textbf{67.98}
& \textbf{54.65} & \textbf{53.03}
& \textbf{68.58} & \textbf{66.39}
\\

\midrule

\multirow[c]{2}{*}[-0.8ex]{LAM++ AR}
& S / Orig.
& 83.96 & 80.83
& 81.80 & 78.74
& 78.00 & 75.10
& 70.27 & 67.71
& 48.19 & 46.64
& 68.41 & 65.93
\\
\cmidrule(lr){2-14}
& S / High
& \textbf{87.93} & \textbf{85.38}
& \textbf{86.19} & \textbf{83.69}
& \textbf{83.28} & \textbf{80.90}
& \textbf{77.81} & \textbf{75.70}
& \textbf{57.45} & \textbf{56.07}
& \arbest{74.34} & \arbest{72.28}
\\

\midrule

\multirow[c]{2}{*}[-1.2ex]{%
    \shortstack[c]{\textbf{LAM++}\\\textbf{GeoSpec}}%
}
& S / Orig.
& 82.42 & 79.53
& 80.33 & 77.53
& 76.62 & 73.99
& 68.80 & 66.53
& 46.90 & 45.53
& 67.00 & 64.75
\\
\cmidrule(lr){2-14}
& S / High
& \textbf{86.25} & \textbf{83.95}
& \textbf{84.55} & \textbf{82.28}
& \textbf{81.80} & \textbf{79.58}
& \textbf{76.07} & \textbf{74.04}
& \textbf{55.91} & \textbf{54.59}
& \textbf{72.68} & \textbf{70.77}
\\

\bottomrule
\end{tabular}
\end{adjustbox}

\end{table*}

%% file: tabs/reasonseg_detailed.tex
\begin{table*}[htbp]
\centering
\caption{
\textbf{Detailed results on ReasonSeg.}
We report F1 and recall (\%) at five representative IoU thresholds.
The overall columns report mF1 and mRecall averaged over ten IoU thresholds from 0.50 to 0.95, with a step size of 0.05.
Closed-source models are evaluated using their default settings, while open-source {VLMs} are evaluated with single-query inputs at original and high resolutions (\textbf{Orig.} vs. \textbf{High}).
The High setting upsamples images whose shorter side is below 1,024 pixels without downsampling larger images.
As ReasonSeg contains only single-query cases, multi-query settings are omitted.
For each open-source model with multiple settings, the best result in each metric column is highlighted in bold, while the best {overall scores in each model group are} highlighted with the corresponding background color.
}
\label{tab:reasonseg_detailed}

\scriptsize
\setlength{\tabcolsep}{3.5pt}
\renewcommand{\arraystretch}{0.95}

\begin{adjustbox}{width=0.999\textwidth}
\begin{tabular}{@{}ll cc cc cc cc cc cc@{}}
\toprule

\multirow{2}{*}{\textbf{Model}}
& \multirow{2}{*}{\textbf{Setting}}
& \multicolumn{2}{c}{\textbf{IoU 0.50}}
& \multicolumn{2}{c}{\textbf{IoU 0.60}}
& \multicolumn{2}{c}{\textbf{IoU 0.70}}
& \multicolumn{2}{c}{\textbf{IoU 0.80}}
& \multicolumn{2}{c}{\textbf{IoU 0.90}}
& \multicolumn{2}{c}{\textbf{Overall}}
\\

\cmidrule(lr){3-4}
\cmidrule(lr){5-6}
\cmidrule(lr){7-8}
\cmidrule(lr){9-10}
\cmidrule(lr){11-12}
\cmidrule(lr){13-14}

&
& F1 & R
& F1 & R
& F1 & R
& F1 & R
& F1 & R
& mF1 & mR
\\

\midrule

\rowcolor{MTPBest}
\multicolumn{14}{c}{\textbf{Closed-source Models}} \\
\midrule

Gemini-3.7-Flash
& Default
& {67.55} & {70.01}
& {63.89} & {65.64}
& {61.64} & {63.06}
& {56.59} & {57.53}
& 48.66 & {49.29}
& \mtpbest{57.61} & \mtpbest{58.92}
\\

\midrule

GPT-5.6-Luna
& Default
& 58.39 & 59.59
& 52.28 & 53.02
& 42.66 & 43.11
& 33.06 & 33.33
& 22.10 & 22.27
& 39.22 & 39.70
\\

\midrule

GPT-5.6-Sol
& Default
& 63.18 & 64.48
& 58.40 & 59.07
& 51.73 & 51.99
& 42.41 & 42.60
& 30.82 & 30.89
& 46.54 & 46.96
\\

\midrule

\rowcolor{ARBest}
\multicolumn{14}{c}{\textbf{Open-source Models}} \\
\midrule

SAM3
& Default
& 7.74 & 8.62
& 6.80 & 7.59
& 5.87 & 6.56
& 5.87 & 6.56
& 5.21 & 5.79
& 6.06 & 6.76
\\

\midrule

\multirow[c]{2}{*}[-0.8ex]{RexOmni}
& S / Orig.
& \textbf{46.91} & \textbf{48.52}
& \textbf{42.76} & \textbf{44.02}
& \textbf{39.86} & \textbf{40.93}
& \textbf{35.46} & \textbf{36.42}
& 28.55 & 29.21
& \textbf{36.99} & \textbf{38.04}
\\
\cmidrule(lr){2-14}

& S / High
& 46.38 & 48.13
& 41.57 & 42.86
& 38.62 & 39.64
& 35.11 & 36.04
& \textbf{29.16} & \textbf{29.86}
& 36.64 & 37.70
\\

\midrule

\multirow[c]{2}{*}[-0.8ex]{Qwen-3.8-27B}
& S / Orig.
& 67.06 & 67.82
& \textbf{63.79} & \textbf{64.22}
& \textbf{61.03} & \textbf{61.39}
& 54.80 & 55.08
& 43.00 & 43.24
& 55.67 & 56.05
\\
\cmidrule(lr){2-14}

& S / High
& \textbf{67.11} & \textbf{67.95}
& 63.31 & 63.84
& 60.93 & \textbf{61.39}
& \textbf{56.12} & \textbf{56.50}
& {\textbf{48.82}} & \textbf{49.16}
& \arbest{57.53} & \arbest{58.01}
\\

\midrule

\multirow[c]{2}{*}[-0.8ex]{LAM AR}
& S / Orig.
& 46.95 & 48.78
& \textbf{43.70} & \textbf{44.92}
& \textbf{41.42} & \textbf{42.47}
& \textbf{37.92} & \textbf{38.74}
& \textbf{32.82} & \textbf{33.46}
& \textbf{39.15} & 40.19
\\
\cmidrule(lr){2-14}

& S / High
& \textbf{47.08} & \textbf{49.29}
& 43.52 & \textbf{44.92}
& 41.18 & 42.34
& 37.71 & 38.61
& 32.81 & \textbf{33.46}
& 39.08 & \textbf{40.24}
\\

\midrule

\multirow[c]{2}{*}[-0.8ex]{LAM Hybrid}
& S / Orig.
& 47.74 & 49.94
& 44.75 & 46.20
& 42.28 & 43.37
& 37.66 & 38.48
& 30.49 & 31.15
& 39.25 & 40.41
\\
\cmidrule(lr){2-14}

& S / High
& \textbf{48.21} & \textbf{50.06}
& \textbf{45.40} & \textbf{46.72}
& \textbf{43.13} & \textbf{44.14}
& \textbf{38.55} & \textbf{39.25}
& \textbf{33.56} & \textbf{34.11}
& \textbf{40.42} & \textbf{41.45}
\\

\midrule

\multirow[c]{2}{*}[-0.8ex]{LAM++ AR}
& S / Orig.
& 63.66 & 64.61
& 60.10 & 60.88
& 56.69 & 57.40
& 52.78 & 53.41
& 46.32 & 46.85
& 54.28 & 54.98
\\
\cmidrule(lr){2-14}

& S / High
& \textbf{64.48} & \textbf{65.51}
& \textbf{60.86} & \textbf{61.65}
& \textbf{57.78} & \textbf{58.43}
& \textbf{54.23} & \textbf{54.83}
& \textbf{48.50} & \textbf{49.03}
& \textbf{55.76} & \textbf{56.46}
\\

\midrule

\multirow[c]{2}{*}[-0.8ex]{\shortstack[c]{\textbf{LAM++}\\\textbf{GeoSpec}}}
& S / Orig.
& 63.10 & 64.09
& 59.40 & 60.23
& 55.86 & 56.63
& 51.91 & 52.51
& 45.58 & 46.07
& 53.55 & 54.26
\\
\cmidrule(lr){2-14}

& S / High
& \textbf{64.78} & \textbf{65.89}
& \textbf{61.29} & \textbf{62.16}
& \textbf{58.01} & \textbf{58.69}
& \textbf{54.78} & \textbf{55.34}
& \textbf{48.92} & \textbf{49.42}
& \textbf{56.12} & \textbf{56.83}
\\

\bottomrule
\end{tabular}
\end{adjustbox}

\end{table*}

%% file: tabs/ablation-on-lvis.tex
\begin{table*}[htbp]
\centering
\caption{
\textbf{Ablation of the LAM++ post-training recipe on LVIS.}
We report mF1 and mRecall for different LVIS subsets under both autoregressive (AR) and multi-token prediction (MTP) decoding.
Best results under AR and MTP decoding are highlighted in yellow and blue, respectively.
}
\label{tab:lvis_full_ablation}

\setlength{\tabcolsep}{4.0pt}
\renewcommand{\arraystretch}{1.08}
\scriptsize

\begin{adjustbox}{width=0.999\textwidth}
\begin{tabular}{@{}ll cc cc cc cc cc@{}}
\toprule

\multirow{2}{*}{\textbf{Training / CKPT}} &
\multirow{2}{*}{\textbf{Decode}} &
\multicolumn{2}{c}{\textbf{Normal}} &
\multicolumn{2}{c}{\textbf{Dense}} &
\multicolumn{2}{c}{\textbf{Small}} &
\multicolumn{2}{c}{\textbf{Long-Tail}} &
\multicolumn{2}{c}{\textbf{Overall}} \\

\cmidrule(lr){3-4}
\cmidrule(lr){5-6}
\cmidrule(lr){7-8}
\cmidrule(lr){9-10}
\cmidrule(lr){11-12}

&
&
mF1 & mR &
mF1 & mR &
mF1 & mR &
mF1 & mR &
mF1 & mR
\\

\midrule

\textit{SAM3 reference}
& --
& 69.35 & 69.89
& 41.92 & 36.35
& 41.48 & 39.23
& 36.65 & 36.34
& 59.61 & 58.98
\\

\midrule

\multirow{2}{*}{LAM}
& AR
& 61.48 & 58.74
& 18.41 & 14.13
& 24.71 & 22.26
& 36.06 & 34.44
& 48.21 & 45.38
\\
& MTP
& 57.29 & 55.20
& 12.61 & 9.83
& 21.72 & 20.02
& 34.31 & 33.37
& 44.23 & 42.16
\\

\midrule

\multirow{2}{*}{SFT on RSL}
& AR
& 67.35 & 66.47
& 27.14 & 22.62
& 29.97 & 27.78
& 47.42 & 46.77
& 54.13 & 52.60
\\
& MTP
& 63.12 & 62.89
& 20.86 & 17.99
& 27.51 & 26.03
& 39.62 & 39.64
& 50.25 & 49.47
\\

\midrule

\multirow{2}{*}{SFT on SSL}
& AR
& 65.48 & 65.27
& 28.82 & 25.30
& 30.57 & 28.59
& 43.72 & 44.44
& 53.17 & 52.23
\\
& MTP
& 60.36 & 60.90
& 21.87 & 19.81
& 27.78 & 26.61
& 37.62 & 37.87
& 48.61 & 48.49
\\

\midrule

\multirow{2}{*}{Single Query}
& AR
& 66.62 & 66.25
& 29.80 & 25.96
& 31.19 & 29.06
& 45.28 & 45.10
& 54.14 & 53.03
\\
& MTP
& 64.75 & 65.05
& 24.56 & 22.12
& 30.54 & 29.07
& 43.06 & 43.99
& 52.43 & 52.05
\\

\midrule

\multirow{2}{*}{High Resolution}
& AR
& 73.53 & 73.18
& 43.16 & 38.24
& 47.13 & 44.31
& 58.57 & 58.23
& 64.16 & 62.84
\\
& MTP
& 71.91 & 72.35
& 38.36 & 35.27
& 45.89 & 44.17
& 55.94 & 56.17
& 62.48 & 62.11
\\

\midrule

\multirow{2}{*}{AR-GRPO on LVIS}
& AR
& \arbest{75.55} & \arbest{75.01}
& 45.44 & 41.15
& 49.29 & 47.04
& 60.17 & 59.83
& \arbest{66.21} & 64.98
\\
& MTP
& \mtpbest{73.56} & \mtpbest{74.60}
& \mtpbest{40.48} & 37.82
& 46.56 & 45.96
& 57.40 & \mtpbest{58.86}
& \mtpbest{63.85} & 64.24
\\

\midrule

\multirow{2}{*}{AR-GRPO on LVIS-p}
& AR
& 74.88 & 74.91
& \arbest{45.59} & \arbest{42.01}
& \arbest{49.57} & \arbest{47.72}
& 60.07 & \arbest{60.25}
& 65.87 & \arbest{65.18}
\\
& MTP
& 72.57 & 74.56
& 40.33 & \mtpbest{38.39}
& \mtpbest{46.67} & \mtpbest{46.59}
& 57.03 & 58.59
& 63.23 & \mtpbest{64.43}
\\

\midrule

\multirow{2}{*}{MTP-GRPO on LVIS-p}
& AR
& 74.95 & 72.38
& 43.76 & 36.09
& 48.91 & 44.02
& \arbest{60.19} & 57.70
& 65.71 & 62.15
\\
& MTP
& 73.26 & 72.84
& 38.56 & 33.52
& \mtpbest{46.67} & 44.11
& \mtpbest{57.73} & 57.38
& 63.64 & 62.33
\\

\bottomrule
\end{tabular}
\end{adjustbox}

\end{table*}

%% file: tabs/lvis_split_statistics.tex
\begin{table}[htbp]
\centering
\caption{
\textbf{Distribution of diagnostic query subsets in LVIS.}
Dense, small, and long-tail subsets may overlap, while normal contains queries belonging to none of these failure subsets.
}
\label{tab:lvis_split_statistics}

\setlength{\tabcolsep}{5.5pt}
\renewcommand{\arraystretch}{1.10}
\scriptsize

\begin{adjustbox}{width=0.85\linewidth}
\begin{tabular}{@{}llrrrr@{}}
\toprule

\multirow{2}{*}{\textbf{Subset}}
&
\multirow{2}{*}{\textbf{Definition}}
&
\multicolumn{2}{c}{\textbf{Train}}
&
\multicolumn{2}{c}{\textbf{Validation}}
\\

\cmidrule(lr){3-4}
\cmidrule(lr){5-6}

&
&
\textbf{Cases}
&
\textbf{Ratio}
&
\textbf{Cases}
&
\textbf{Ratio}
\\

\midrule

Dense
&
GT boxes/query $\geq 8$
&
31,619
&
8.79\%
&
6,037
&
8.6\%
\\

Small
&
Mean box area / image area $<0.005$
&
46,912
&
13.04\%
&
22,831
&
32.6\%
\\

Long-tail
&
LVIS rare category ($\texttt{frequency}=\texttt{r}$)
&
1,489
&
0.41\%
&
329
&
0.5\%
\\

Normal
&
None of the above
&
280,342
&
77.91\%
&
44,291
&
63.3\%
\\

\bottomrule
\end{tabular}
\end{adjustbox}

\end{table}

%% file: tabs/geospec_epsilon_detailed.tex
\begin{table*}[htbp]
    \centering
    \caption{
    \textbf{Detailed coordinate-tolerance ablation on dense LVIS.}
    We fix $K=1$ to isolate the effect of $\epsilon$.
    Recall and F1 are reported at representative IoU thresholds, while mR and mF1 average over IoU thresholds from 0.50 to 0.95 with a step of 0.05.
    $\epsilon=0$ is the strict exact-coordinate verification baseline.
    Full Accept denotes the fraction of drafted boxes whose complete token sequence is accepted by the AR verifier.
    }
    \label{tab:geospec_epsilon_detailed}
    \scriptsize
    \setlength{\tabcolsep}{3.0pt}
    \begin{adjustbox}{width=\textwidth}
    \begin{tabular}{lcc*{5}{cc}c}
        \toprule
        \multirow{2}{*}{Method}
        & \multicolumn{2}{c}{Overall}
        & \multicolumn{2}{c}{IoU $=0.5$}
        & \multicolumn{2}{c}{IoU $=0.6$}
        & \multicolumn{2}{c}{IoU $=0.7$}
        & \multicolumn{2}{c}{IoU $=0.8$}
        & \multicolumn{2}{c}{IoU $=0.9$}
        & \multirow{2}{*}{Full Accept} \\
        \cmidrule(lr){2-3}
        \cmidrule(lr){4-5}
        \cmidrule(lr){6-7}
        \cmidrule(lr){8-9}
        \cmidrule(lr){10-11}
        \cmidrule(lr){12-13}
        & mR & mF1
        & R & F1
        & R & F1
        & R & F1
        & R & F1
        & R & F1
        & \\
        \midrule
        AR
        & 41.39 & 45.51
        & 57.55 & 63.76
        & 53.25 & 58.79
        & 47.48 & 52.18
        & 38.78 & 42.41
        & 23.60 & 25.58
        & -- \\

        GeoSpec ($\epsilon=0$)
        & 41.36 & 45.46
        & 57.53 & 63.74
        & 53.21 & 58.75
        & 47.39 & 52.08
        & 38.78 & 42.40
        & 23.58 & 25.56
        & 37.94\% \\

        GeoSpec ($\epsilon=1$)
        & 41.32 & 45.46
        & 57.56 & 63.82
        & 53.24 & 58.83
        & 47.37 & 52.10
        & 38.70 & 42.35
        & 23.47 & 25.46
        & 62.82\% \\

        GeoSpec ($\epsilon=3$)
        & 41.26 & 45.40
        & 57.53 & 63.80
        & 53.19 & 58.77
        & 47.29 & 52.03
        & 38.62 & 42.26
        & 23.44 & 25.44
        & 74.06\% \\

        GeoSpec ($\epsilon=5$)
        & 41.23 & 45.35
        & 57.51 & 63.77
        & 53.13 & 58.69
        & 47.24 & 51.96
        & 38.58 & 42.20
        & 23.42 & 25.41
        & 75.68\% \\

        \textbf{GeoSpec ($\epsilon=7$)}
        & 41.20 & 45.31
        & 57.47 & 63.73
        & 53.08 & 58.63
        & 47.20 & 51.92
        & 38.55 & 42.17
        & 23.40 & 25.38
        & \textbf{76.58\%} \\

        GeoSpec ($\epsilon=10$)
        & 41.16 & 45.26
        & 57.40 & 63.64
        & 53.04 & 58.57
        & 47.15 & 51.86
        & 38.52 & 42.13
        & 23.37 & 25.35
        & 77.76\% \\

        GeoSpec ($\epsilon=15$)
        & 41.06 & 45.14
        & 57.27 & 63.48
        & 52.95 & 58.45
        & 47.03 & 51.70
        & 38.41 & 42.00
        & 23.31 & 25.27
        & 78.91\% \\

        GeoSpec ($\epsilon=20$)
        & 40.93 & 44.97
        & 57.08 & 63.24
        & 52.73 & 58.18
        & 46.90 & 51.51
        & 38.28 & 41.83
        & 23.25 & 25.20
        & 79.95\% \\

        GeoSpec ($\epsilon=30$)
        & 40.70 & 44.72
        & 56.83 & 62.96
        & 52.44 & 57.85
        & 46.59 & 51.17
        & 38.03 & 41.56
        & 23.12 & 25.07
        & 81.58\% \\

        GeoSpec ($\epsilon=50$)
        & 40.33 & 44.25
        & 56.42 & 62.39
        & 52.00 & 57.28
        & 46.13 & 50.60
        & 37.64 & 41.09
        & 22.88 & 24.78
        & 84.84\% \\
        \bottomrule
    \end{tabular}
    \end{adjustbox}
\end{table*}

%% file: tabs/geospec_epsilon_size.tex
\begin{table*}[htbp]
    \centering
    \caption{
    \textbf{Effect of coordinate tolerance across ground-truth box sizes.}
    Boxes are grouped by normalized area, defined as ground-truth box area divided by image area.
    Entries report GT-box micro mIoU (\%).
    Matching is one-to-one within each image--query case by maximum total IoU, with unmatched ground-truth boxes assigned IoU zero.
    The $\epsilon$ sweep uses $K=1$.
    }
    \label{tab:geospec_epsilon_size}
    \scriptsize
    \setlength{\tabcolsep}{4.0pt}
    \begin{adjustbox}{width=\textwidth}
    \begin{tabular}{lccccccc}
        \toprule
        \multirow{2}{*}{Method} &
        $<0.01\%$ &
        $0.01$--$0.05\%$ &
        $0.05$--$0.2\%$ &
        $0.2$--$1\%$ &
        $1$--$5\%$ &
        $\geq5\%$ &
        \multirow{2}{*}{All} \\
        &
        $(N=7{,}538)$ &
        $(N=22{,}331)$ &
        $(N=32{,}602)$ &
        $(N=36{,}633)$ &
        $(N=16{,}083)$ &
        $(N=3{,}168)$ &
        \\
        \midrule
        AR & 10.87 & 23.26 & 40.24 & 59.42 & 69.70 & 75.51 & 46.05 \\
        GeoSpec ($\epsilon=0$) & 10.91 & 23.16 & 40.16 & 59.43 & 69.66 & 75.51 & 46.01 \\
        GeoSpec ($\epsilon=1$) & 10.79 & 23.21 & 40.35 & 59.45 & 69.62 & 75.42 & 46.06 \\
        GeoSpec ($\epsilon=3$) & 10.66 & 23.04 & 40.27 & 59.44 & 69.68 & 75.42 & 46.00 \\
        GeoSpec ($\epsilon=5$) & 10.61 & 22.98 & 40.16 & 59.51 & 69.73 & 75.31 & 45.98 \\
        \textbf{GeoSpec ($\epsilon=7$)} & 10.61 & 22.88 & 40.12 & 59.47 & 69.74 & 75.37 & 45.94 \\
        GeoSpec ($\epsilon=10$) & 10.53 & 22.78 & 39.87 & 59.48 & 69.79 & 75.49 & 45.87 \\
        GeoSpec ($\epsilon=15$) & 10.41 & 22.66 & 39.74 & 59.33 & 69.74 & 75.43 & 45.75 \\
        GeoSpec ($\epsilon=20$) & 10.41 & 22.52 & 39.52 & 59.10 & 69.76 & 75.43 & 45.59 \\
        GeoSpec ($\epsilon=30$) & 10.34 & 22.19 & 39.08 & 58.74 & 69.55 & 75.25 & 45.26 \\
        GeoSpec ($\epsilon=50$) & 10.08 & 21.59 & 38.61 & 58.39 & 69.53 & 75.03 & 44.88 \\
        \bottomrule
    \end{tabular}
    \end{adjustbox}
\end{table*}

%% file: tabs/lvis_dedup.tex
\begin{table}[htbp]
\centering
\caption{
\textbf{LAM++ GeoSpec on the full and deduplicated LVIS val {(earlier checkpoint)}.}
The deduplicated split removes all LVIS val images that also appear in the training set.
}
\label{tab:lvis_dedup}
\scriptsize
\setlength{\tabcolsep}{6pt}
\begin{tabular}{@{}lrcccc@{}}
\toprule
Data range & Query cases & mF1 & mRecall & F1@0.5 & Recall@0.5 \\
\midrule
Full LVIS val & 69,993 & 65.56 & 63.11 & 79.24 & 75.97 \\
Deduplicated & 54,833 & 65.96 & 63.64 & 79.61 & 76.50 \\
\bottomrule
\end{tabular}
\end{table}

%% file: tabs/dense_merge_quality.tex
\begin{table}[htbp]
\centering
\caption{
\textbf{Quality of dense pseudo-labels on Dense200.}
SAM3, RexOmni, and their merged labels under different thresholds of the merging rule.
$\tau_{\mathrm{IoU}}$ is the IoU threshold, and $\tau_{\mathrm{small}}$ and $\tau_{\mathrm{large}}$ are the coverage thresholds for the smaller and larger box.
\#Removed counts the boxes removed as duplicates.
The configuration used for LAM++ is shown in bold.
}
\label{tab:dense_merge}
\scriptsize
\setlength{\tabcolsep}{4pt}
\begin{tabular}{@{}lcccrrccc@{}}
\toprule
Source & $\tau_{\mathrm{IoU}}$ & $\tau_{\mathrm{small}}$ & $\tau_{\mathrm{large}}$ & \#Boxes & \#Removed & mRecall & mPrecision & mF1 \\
\midrule
SAM3 & -- & -- & -- & 10,367 & -- & 53.04 & 57.86 & 55.34 \\
RexOmni & -- & -- & -- & 21,190 & -- & 53.49 & 56.08 & 54.75 \\
\midrule
Merge & 0.5 & 0.8 & 0.6 & 12,234 & 4,720 & 61.39 & 63.35 & 62.35 \\
\textbf{Merge (used)} & \textbf{0.5} & \textbf{0.9} & \textbf{0.6} & 12,234 & 4,720 & 61.39 & 63.35 & 62.35 \\
Merge & 0.6 & 0.8 & 0.6 & 12,424 & 4,530 & 61.57 & 62.66 & 62.11 \\
Merge & 0.7 & 0.8 & 0.6 & 12,439 & 4,515 & 61.59 & 62.62 & 62.10 \\
Merge & 0.7 & 0.9 & 0.6 & 12,646 & 4,308 & 61.77 & 61.93 & 61.85 \\
Merge & 0.7 & 0.9 & 0.7 & 12,917 & 4,037 & 61.92 & 61.02 & 61.46 \\
Merge & 0.9 & 0.9 & 0.7 & 13,095 & 3,859 & 62.08 & 60.32 & 61.19 \\
\bottomrule
\end{tabular}
\end{table}

%% file: tabs/gain_attribution.tex
\begin{table}[htbp]
\centering
\caption{
\textbf{Attribution of the gains of LAM++.}
Mean mF1 over the 11 benchmarks in Tab.~\ref{tab:main-results}, with gains relative to LAM AR under its default setting.
The best setting selects, for each benchmark, the best of the four input settings.
}
\label{tab:attribution}
\scriptsize
\setlength{\tabcolsep}{6pt}
\begin{tabular}{@{}lcc@{}}
\toprule
Model / setting & Mean mF1 & $\Delta$ vs.\ LAM default \\
\midrule
LAM AR, default setting (M / Orig.) & 46.33 & -- \\
LAM AR, best setting per benchmark (no training) & 51.38 & +5.06 \\
LAM++ AR, default setting (S / High) & 57.72 & +11.39 \\
LAM++ GeoSpec, default setting (S / High) & 57.51 & +11.18 \\
\bottomrule
\end{tabular}
\end{table}

%% file: tabs/rl_credit_ablation.tex
\begin{table}[htbp]
\centering
\caption{
\textbf{RL credit-assignment and action-space ablations on LVIS.}
We report mF1 on two fixed LVIS validation sets, \emph{mini} (3,075 cases) and \emph{headroom} (500 cases).
Token- and box-level credit correspond to the counterfactual credit assignment in Appendix Sec.~\ref{subsection:More AR GRPO analysis}; box-token marginal, causal-prefix, and GT-privileged gap credit are additional local-credit variants.
Structured action masking is compared with its own matched sequence-level control in a separate run.
}
\label{tab:rl_credit}
\scriptsize
\setlength{\tabcolsep}{6pt}
\begin{tabular}{@{}lcc@{}}
\toprule
Method & mini & headroom \\
\midrule
Sequence-level AR-GRPO (control) & 55.17 & 54.85 \\
Box-token marginal credit & 55.38 & 54.88 \\
Causal-prefix credit & 55.22 & 54.78 \\
GT-privileged gap credit & 55.18 & 55.06 \\
Token-level credit (Perceval-style) & 55.26 & 54.74 \\
Box-level credit (Perceval-style) & 55.07 & 54.77 \\
\midrule
\multicolumn{3}{@{}l}{\textit{Separate controlled run}} \\
Sequence-level AR-GRPO (control) & 55.38 & 54.41 \\
Structured action masking & 55.24 & 54.71 \\
\bottomrule
\end{tabular}
\end{table}

%% file: tabs/efficiency.tex
\begin{table}[htbp]
\centering
\caption{
\textbf{End-to-end inference cost {in a separate profiling experiment}.}
All methods are measured on a single PPU-ZW810E with batch size 1 and BF16, after three warm-up runs; each case is pinned to the same device across methods, and we report medians.
LVIS uses 1{,}000 positive image--query cases (four categories $\times$ 250) and Dense200 uses all 200 images.
LAM keeps its native low-resolution configuration and LAM++ its high-resolution one; GeoSpec uses $\epsilon=7$ and $K=2$.
Peak memory is reported as the median of per-sample peaks and the maximum over the group.
TFLOPs are analytic estimates from the executed forward shapes, counting drafts, rejected proposals, and verification under dense attention.
}
\label{tab:efficiency}

\scriptsize
\setlength{\tabcolsep}{3.8pt}
\renewcommand{\arraystretch}{1.0}

\begin{adjustbox}{max width=\textwidth}
\begin{tabular}{@{}ll ccc c c c cc@{}}
\toprule

\multirow{2}{*}{\textbf{Data}}
& \multirow{2}{*}{\textbf{Method}}
& \multirow{2}{*}{\shortstack[c]{\textbf{Visual}\\\textbf{tokens}}}
& \multicolumn{3}{c}{\textbf{Latency (ms)}}
& \multirow{2}{*}{\shortstack[c]{\textbf{Peak mem.}\\\textbf{med / max (GiB)}}}
& \multirow{2}{*}{\shortstack[c]{\textbf{TFLOPs}\\\textbf{/ image}}}
& \multicolumn{2}{c}{\textbf{Boxes / s}}
\\

\cmidrule(lr){4-6}
\cmidrule(lr){9-10}

&
&
& Prefill & Decode & E2E
&
&
& E2E & Decode
\\

\midrule

\multirow{4}{*}{LVIS}
& LAM AR
& 368 & 75.68 & 113.86 & 202.71 & 7.69 / 7.83 & 4.13 & 5.08 & 8.91 \\
& LAM Hybrid
& 368 & 75.51 & 27.14 & 120.06 & 7.69 / 7.83 & 4.26 & 8.67 & 37.56 \\
& LAM++ AR
& 1{,}813 & 346.16 & 153.26 & 625.70 & 9.00 / 10.85 & 25.20 & 1.93 & 7.12 \\
& \textbf{LAM++ GeoSpec}
& 1{,}813 & 332.98 & \textbf{76.92} & \textbf{538.19} & 7.69 / 8.02 & 24.35 & \textbf{2.16} & \textbf{14.08} \\

\midrule

\multirow{4}{*}{Dense200}
& LAM AR
& 972 & 165.11 & 5583.57 & 5803.46 & 8.23 / 8.28 & 12.79 & 8.96 & 9.27 \\
& LAM Hybrid
& 972 & 164.63 & 1753.42 & 1901.79 & 8.24 / 8.29 & 14.54 & 23.70 & 26.63 \\
& LAM++ AR
& 2{,}035 & 403.57 & 6815.68 & 7270.91 & 9.22 / 10.27 & 30.95 & 8.98 & 9.68 \\
& \textbf{LAM++ GeoSpec}
& 2{,}035 & 394.31 & \textbf{2867.46} & \textbf{3350.29} & 7.86 / 8.16 & 33.70 & \textbf{18.27} & \textbf{21.52} \\

\bottomrule
\end{tabular}
\end{adjustbox}

\end{table}

%% file: tabs/multiquery_cost.tex
\begin{table}[htbp]
\centering
\caption{
\textbf{Marginal cost of an additional query under prefix KV reuse.}
Measured on the 250 LVIS images with the most positive queries (10--21 queries per image, 2{,}750 additional queries in total), under the same protocol as Tab.~\ref{tab:efficiency}.
The visual prefix KV is built once per image and reused; each additional query only prefills its own tail text tokens.
The one-time per-image cost excluded from the second row is 175.19\,ms of visual encoding plus 156.23\,ms of shared-prefix text prefill.
}
\label{tab:multiquery}

\scriptsize
\setlength{\tabcolsep}{5pt}
\renewcommand{\arraystretch}{1.0}

\begin{adjustbox}{max width=\textwidth}
\begin{tabular}{@{}l cc ccc c c c@{}}
\toprule

\multirow{2}{*}{\textbf{Setting}}
& \multicolumn{2}{c}{\textbf{Visual tokens}}
& \multicolumn{3}{c}{\textbf{Latency (ms)}}
& \multirow{2}{*}{\shortstack[c]{\textbf{Peak mem.}\\\textbf{med / max (GiB)}}}
& \multirow{2}{*}{\shortstack[c]{\textbf{TFLOPs}\\\textbf{/ query}}}
& \multirow{2}{*}{\shortstack[c]{\textbf{E2E}\\\textbf{boxes / s}}}
\\

\cmidrule(lr){2-3}
\cmidrule(lr){4-6}

& New & Reused
& Prefill & Decode & E2E
&
&
&
\\

\midrule

LAM++ AR, standalone single query
& 1{,}813 & 0
& 346.16 & 153.26 & 625.70 & 9.00 / 10.85 & 25.20 & 1.93 \\

\textbf{LAM++ AR, additional query with prefix KV reuse}
& \textbf{0} & 1{,}813
& \textbf{22.18} & \textbf{123.25} & \textbf{150.96} & 7.61 / 7.79 & \textbf{0.136} & \textbf{7.52} \\

\bottomrule
\end{tabular}
\end{adjustbox}

\end{table}